\documentclass[10pt]{article}
\PassOptionsToPackage{hyphens}{url}

\usepackage{amsmath}
\usepackage{scicom}
\usepackage[authoryear]{natbib}

\usepackage{hyperref}
\usepackage{bookmark}
\usepackage{url}
\usepackage{nicefrac}
\usepackage{microtype}
\usepackage{tabularx}
\usepackage{multirow}
\usepackage{float}
\usepackage{adjustbox}
\usepackage{array}
\usepackage[section]{placeins}

\newcolumntype{L}[1]{>{\raggedright\arraybackslash}p{#1}}
\input{numbers}

\hypersetup{
pdftitle={Who Spoke When, Over the Phone},
pdfauthor={Tatiana Khaidukova, Husein Zolkepli},
pdfsubject={Audio and Speech Processing},
pdfkeywords={speaker diarization, end-to-end, telephone speech, call centre, Whisper, MOSS-Transcribe-Diarize, Malay},
colorlinks=true,
linkcolor=scLink,
citecolor=scLink,
urlcolor=scLink
}
\title{Who Spoke When, Over the Phone}
\scshorttitle{Who Spoke When, Over the Phone}
\scauthor{Tatiana Khaidukova}{tatiana.khaidukova@scicom.com.my}
\scauthor{Husein Zolkepli}{husein.zolkepli@scicom.com.my}
\scaffiliation{Scicom (MSC) Berhad, Malaysia}
\scdate{December 2026}

\begin{document}

\maketitle

\begin{abstract}
End-to-end models that write speaker turns as text lead open benchmarks on meetings and podcasts, but are untested on telephone calls. We adapt MOSS-Transcribe-Diarize, a 0.9B model with a Whisper-Medium encoder and a Qwen3-0.6B language model, to diarization of call-centre audio. We swap in a Whisper large-v3 encoder by distilling the released model's audio tokens from telephone audio. We label real stereo calls by their channels, measured against hand-marked turns, and simulate telephone conversations of up to sixteen voices. On 58 hand-marked calls from a private call-centre dataset the adapted model has \val{r/gold58/ours/der}\% diarization error rate, against \val{r/gold58/moss_base/der}\% for the released model and \val{r/gold58/diarizen/der}\% for DiariZen. The simulated conversations let it follow sixteen speakers and lower its error on real CallHome calls. Training on calls where every voice has its own channel costs the ability to separate voices that share one, and real meeting and broadcast speech restores most of it. The same data take NVIDIA's Nemotron-3-Diarization from \val{r/gold58/nemotron3/der}\% to \val{r/gold58/nemotron3_ft/der}\% on the hand-marked calls. A larger encoder, a larger language model and longer training each buy less than better data. A second round labels every call by a vote of three detectors and trains on half of CallHome: \val{r2/best/gold/der}\% on the hand-marked calls, and \val{r2/best/gain-lo} to \val{r2/best/gain-hi} points off the held-out half of every CallHome language. A third trains on windows of up to 40 minutes, and checking speakers with speaker embeddings after decoding brings VoxConverse from \val{r/voxconverse/long_soup3/der}\% to \val{r/voxconverse/long_soup3_refine/der}\%, level with DiariZen. A fourth round relabels meetings by their aligned words, as NVIDIA does: our Nemotron-3-Diarization fine-tune reaches \val{r/gold58/nemotron3_t2wise07/der}\% on the calls and gains on every CallHome language. Four hours of annotated podcasts take it on Malaysian meetings from \val{r/meet_gold/nemotron3_t2wise07_ctxbase/der}\% to \val{r/meet_gold/nemotron3_earsoup2p/der}\%. Five models are released at \url{https://huggingface.co/collections/Scicom-intl/speaker-diarization}.

\end{abstract}

\section{Introduction}

\label{sec:intro}

A contact centre records every call. Quality review, talk-time statistics and transcription all need to know who spoke when. Recorders keep the two parties on separate channels, but the audio that reaches an analysis pipeline is often a single channel. Telephone audio is also hard to diarize: 8 kHz sampling, a 3.4 kHz band, low-rate codecs, line noise and turns that overlap.

End-to-end models that write speaker turns as text lead open benchmarks on meetings and podcasts. MOSS-Transcribe-Diarize \citep{moss2026transcribe} reads audio through a Whisper-Medium encoder \citep{radford2023robust} and writes \texttt{[start][Sxx]text[end]} segments with a Qwen3-0.6B language model \citep{yang2025qwen3}. It was not tested on telephone calls. On 58 hand-marked calls from a private call-centre dataset the released model misses \val{gold/base/miss}\% of the speech and has a diarization error rate (DER) of \val{gold/base/der}\%.

We adapt it to telephone diarization. We want the turns and their timestamps, not the words, so our model writes \texttt{[start][Sxx][end]} and nothing else. Our contributions are as follows.

\begin{itemize}
\item We label real stereo calls from their channels, and measure each candidate label against hand-marked turns before training on it (Section~\ref{sec:labels}).
\item We simulate telephone conversations of up to sixteen voices, each voice through its own line. They teach the model to count, and they lower its error on real calls (Sections~\ref{sec:sim} and~\ref{sec:resablation}).
\item We swap in a Whisper large-v3 encoder by distilling the released model's audio tokens, clean audio for the teacher and telephone audio for the student (Section~\ref{sec:distill}).
\item We compare with the open diarizers on the hand-marked calls, CallHome in five languages, meetings, broadcasts and simulated conversations of 1 to 20 speakers (Section~\ref{sec:results}).
\item We show what training on calls costs. Every voice has a line of its own, so the model learns to tell speakers apart by their line. Real speech that shares a channel repairs it (Section~\ref{sec:reschannel}).
\item We measure what pays: better labels and averaged checkpoints do, a larger encoder, a larger language model and longer training do not. The same data also improve another architecture (Sections~\ref{sec:resfull} to~\ref{sec:resllm}).
\item A second round, six weeks later, adds newer baselines, a voted label on every call and half of CallHome in training (Section~\ref{sec:round2}). A third trains on long recordings and checks each speaker after decoding (Sections~\ref{sec:round3} and~\ref{sec:refine}).
\item We show that AMI's two references rank systems in opposite orders, and train on meetings labelled by their words (Section~\ref{sec:round4}).
\item We show that four hours of podcasts annotated in-house lower the error on Malaysian meetings more than hundreds of hours pseudo-labelled by diarizers (Section~\ref{sec:podcast}).
\end{itemize}

The models are released.\footnote{\url{https://huggingface.co/collections/Scicom-intl/speaker-diarization}} Nothing from the private call-centre dataset is.

\section{Background}

\label{sec:background}

\textbf{Diarization systems.} A cascade segments the audio, embeds each segment and clusters the embeddings. pyannote \citep{bredin2023pyannote} joins a local segmentation model with clustering across windows \citep{plaquet2023powerset}. 3D-Speaker \citep{chen2024threed} clusters CAM++ embeddings \citep{wang2023campp}. End-to-end neural diarization predicts every speaker's activity frame by frame \citep{fujita2019end,horiguchi2020end}. DiariZen \citep{han2025leveraging} puts a WavLM encoder under such a model inside a pyannote-style pipeline. Sortformer \citep{park2024sortformer} orders speakers by arrival time, its streaming form keeps a cache of each speaker's frames \citep{medennikov2025streaming}, and NVIDIA's Nemotron-3-Diarization \citep{nvidia2026nemotron,medennikov2026nemotron} follows it for up to eight speakers. eDIAR \citep{jung2026ediar} lifts that limit by clustering embeddings within each slot.

\textbf{Diarization as text.} Serialized output training writes several speakers' words into one sequence \citep{kanda2020serialized}. DiarizationLM corrects a cascade's speaker labels with a language model \citep{wang2024diarizationlm}. In MOSS-Transcribe-Diarize the speaker labels and timestamps are ordinary output tokens, so diarization is next-token prediction \citep{moss2026transcribe}. VibeVoice-ASR \citep{peng2026vibevoice} writes speaker, timestamps and words for up to an hour of audio with a 7B language model. Nemotron-3.5-Transcribe \citep{nvidia2026nemotron35} writes speaker-tagged transcripts with a 30B one.

\textbf{Simulated conversations.} Real audio with accurate turns is scarce, so diarizers train on simulated mixtures. Simulators that model turn-taking and pauses are closer to real talk than random overlaps \citep{landini2022simulated,park2023property}. MOSS-Transcribe-Diarize trains on one with 2 to 12 speakers \citep{moss2026transcribe}.

\section{Data}

\label{sec:data}

\begin{figure}[H]
\centering
\includegraphics[width=\linewidth]{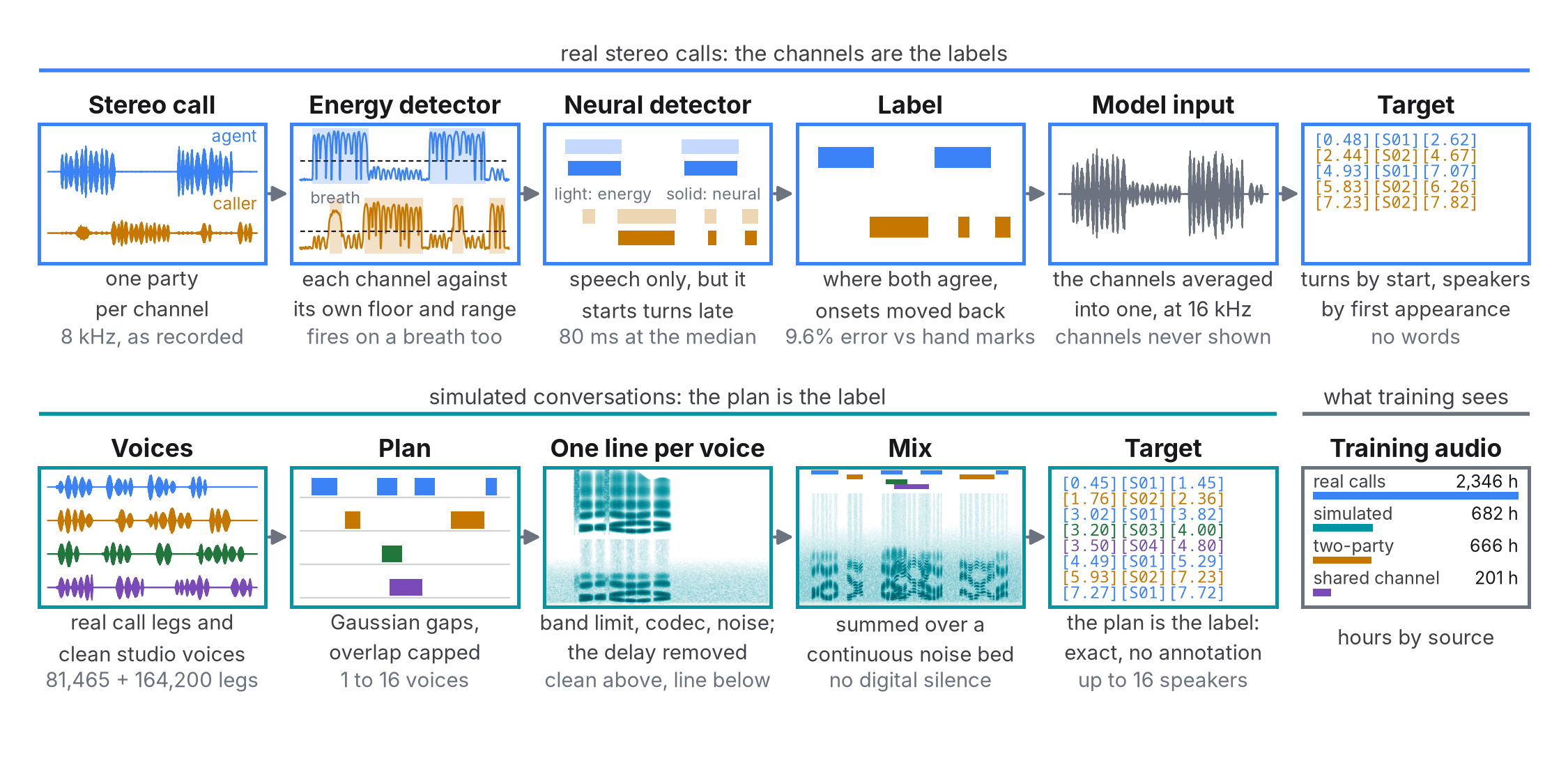}
\caption{From audio to a training example, one tile per stage. Top: a stereo call. Two detectors run on each channel, the label is where they agree, and the model hears only the average of the channels. Bottom: a simulated conversation. Voices are placed on a plan, each goes through its own telephone line, and the plan is the label. The audio in the tiles is synthesised for the picture. The detector, the planner and the target format are our code run on it.}
\label{fig:pipeline}
\end{figure}

Figure~\ref{fig:pipeline} shows the two main routes to labelled audio. A real call is recorded one party per channel, so the channels give the labels. A simulated conversation is built from single voices, so the plan gives them. Both end in the same form: a mono 16 kHz window and its turns as \texttt{[start][Sxx][end]}, speakers numbered by first appearance.

\subsection{Real calls}

\label{sec:labels}

\textbf{The calls.} The private call-centre dataset has \val{data/calls/calls} stereo recordings, \val{data/calls/hours} hours from \val{data/calls/agents} agents over eleven months. They are 8 kHz MP3, the agent on one channel and the caller on the other. Callers speak Malay, English and Mandarin, often within one sentence. Two agents and all their calls are held out (\val{data/calls/heldout-calls} calls, \val{data/calls/heldout-hours} hours).

\textbf{The channels are the labels.} Each channel holds one party. Where a channel carries speech, that party is speaking, and where both do, they overlap. A speech detector on each channel gives a diarization reference with no annotation. The model never sees the channels. Its input is their average, up-sampled to 16 kHz and not restored.

\textbf{Two detectors.} An energy detector sets each channel's threshold from that channel's own noise floor and dynamic range, because the two legs of a call often differ by 10 dB. It finds nearly all the speech but also fires on breaths and line noise. Silero VAD \citep{silero2024vad} rejects those, but it starts turns late, a median \val{lab/silero/lag-ms} ms after the energy onset on \val{lab/silero/lag-segments} segments of training calls. We move Silero's onsets \val{lab/silero/lag-ms} ms earlier and keep the frames both detectors call speech. Section~\ref{app:labels} has the settings.

\begin{figure}[H]
\centering
\includegraphics[width=0.85\linewidth]{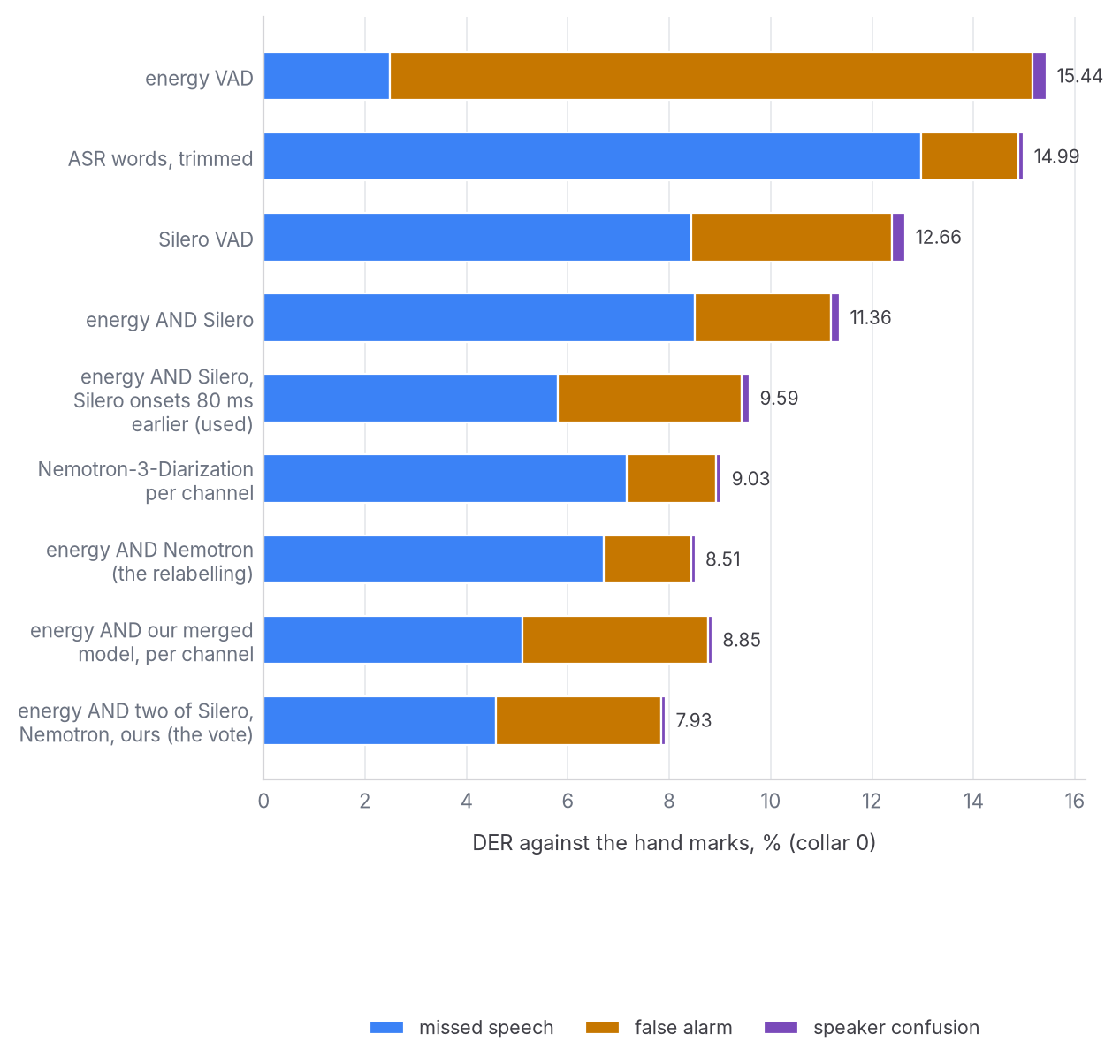}
\caption{Each label source against the 58 hand-marked clips: missed speech, false alarm and speaker confusion. The four bottom rows are the later relabellings (Sections~\ref{sec:resfull} and~\ref{sec:resvote}). Confusion is near zero for every channel label, because a channel is one speaker.}
\label{fig:labelder}
\end{figure}

\textbf{Measuring the labels.} We measured each candidate label before training on it. Fifty-eight clips of up to 30 s, from calls outside the training data, were marked by hand against the stereo channels: 576 turns and 1{,}212.5 s of speech. Table~\ref{tab:labels} and Figure~\ref{fig:labelder} score each labelling as if it were a diarization system.

\begin{table}[H]
\centering
\caption{Channel labels scored as if they were a diarization system, against the 58 hand-marked clips (collar 0). Each call leg is one speaker, so a speech detector per channel with leakage rejection is the label. \emph{Seg-F1}: segments matched at IoU $\geq 0.5$. The energy rows keep a head start on the boundaries the annotator left untouched: the annotation started from an energy detector's segments.}
\label{tab:labels}
\footnotesize
\begin{adjustbox}{max width=\linewidth}
\begin{tabular}{lrrrrrr}
\toprule
\schead \scth{label source} & \scth{DER} & \scth{miss} & \scth{FA} & \scth{conf.} & \scth{DER@0.25} & \scth{Seg-F1} \\
\midrule
energy VAD, tuned thresholds & 15.44 & 2.49 & 12.68 & 0.28 & 9.07 & 83.7 \\
ASR words, aligned, VAD-trimmed & 14.99 & 12.97 & 1.93 & 0.10 & 7.77 & 80.8 \\
Silero VAD, $p \geq 0.5$ & 13.65 & 10.89 & 2.57 & 0.20 & 5.34 & 80.3 \\
Silero VAD, $p \geq 0.3$ & 12.66 & 8.43 & 3.97 & 0.26 & 4.62 & 84.2 \\
energy $\wedge$ Silero, $p \geq 0.5$ & 12.98 & 10.83 & 2.01 & 0.14 & 5.45 & 83.4 \\
energy $\wedge$ Silero, $p \geq 0.3$ & 11.36 & 8.50 & 2.69 & 0.17 & 4.35 & 86.7 \\
energy $\wedge$ Silero, $p \geq 0.3$, onsets $-80$ ms (used) & 9.59 & 5.80 & 3.62 & 0.16 & 3.81 & 87.7 \\
Nemotron-3-Diarization & 9.03 & 7.17 & 1.76 & 0.11 & 4.83 & 84.5 \\
energy $\wedge$ Nemotron-3-Diarization (relabelling) & 8.51 & 6.71 & 1.71 & 0.09 & 4.78 & 85.2 \\
energy $\wedge$ our merged model, each channel alone & 8.85 & 5.10 & 3.66 & 0.09 & 3.64 & 89.0 \\
energy $\wedge$ two of Silero, Nemotron, ours (the vote) & \textbf{7.93} & 4.58 & 3.25 & 0.09 & 3.31 & 90.1 \\
\bottomrule
\end{tabular}
\end{adjustbox}
\end{table}

The energy detector alone raises \val{lab/energy/fa}\% false alarm. Aligned ASR words \citep{zolkepli2026where} remove it but miss short backchannels. The intersection with Silero beats both, and moving Silero's onsets takes it from \val{lab/nolead/der}\% to \val{lab/used/der}\% DER.

\textbf{The labelled calls.} Speech covers a median \val{data/calls/speech-pct}\% of a call and overlap \val{data/calls/overlap-pct}\% of the speech. A channel that never rises \val{data/calls/dead-db} dB above its own floor is not labelled, which leaves out \val{data/calls/dead-pct}\% of calls. Each call is cut at pauses into windows of 15 to 600 s. This gives \val{data/calls/windows} windows and \val{data/calls/train-hours} hours.

\textbf{A stronger detector, later.} After the main experiments we ran Nemotron-3-Diarization on each channel alone, as a speech detector. Intersected with the energy detector it is a better label at collar 0, \val{lab/nemo/der}\% against \val{lab/used/der}\%, and a worse one with a 0.25 s collar, \val{lab/nemo/c025}\% against \val{lab/used/c025}\%. The relabelled calls hold \val{relabel/turns-pct}\% more turns over the same speech. Later still, a vote of Silero, Nemotron and our own model on each channel beat both labels at both collars, \val{lab/vote/der}\% and \val{lab/vote/c025}\% (Section~\ref{sec:resvote}). These choices, like Silero's threshold, were made on the hand-marked clips.

\subsection{Simulated conversations}

\label{sec:sim}

Real calls have two parties. A model that hears only two learns that exactly two people exist. So we simulate more, following the recipe MOSS-Transcribe-Diarize trained on \citep{park2023property,moss2026transcribe}, with changes for the telephone. Section~\ref{app:sim} lists every parameter.

\textbf{Voices.} A leg is one channel of a stereo recording: one voice and its speech segments. One pool is the real calls, \val{data/sim/call-legs} legs. The other is clean studio speech in more than thirty languages, \val{data/sim/synth-legs} legs. No speaker appears twice in a conversation.

\textbf{The plan.} A conversation has 1 to 16 voices, two with probability 0.35. The planner places one turn at a time. The next voice is drawn by weight, never the one that just spoke. The turn starts a Gaussian gap after the floor ends, mean 0.25 s and deviation 0.55 s. A negative gap is an overlap, capped at 80\% of the shorter turn. Each turn is a real segment of its leg, in the leg's own order, so a voice keeps its rate and pauses.

\textbf{One telephone line per voice.} Every clean voice's whole track goes through CallEnhancer's call-centre degrader\footnote{\url{https://huggingface.co/Scicom-intl/CallEnhancer}} as a line of its own: band limit, GSM or $\mu$-law coding, MP3, line noise and packet loss, at levels fitted to real call legs. Real legs pass unchanged. The codecs add delay, so each degraded track is aligned back to its clean input before mixing. Otherwise every turn would trail its label.

\textbf{No digital silence.} Our first render cut each line to its own turns. Between turns the mix was exactly zero, and a model could find boundaries from the step in the noise floor alone. Now each line runs over the whole track and a continuous noise bed runs under every conversation. Pauses sit \val{fig/gap/sim} dB below speech at the median, against \val{fig/gap/real} dB in real calls.

\begin{figure}[H]
\centering
\includegraphics[width=0.8\linewidth]{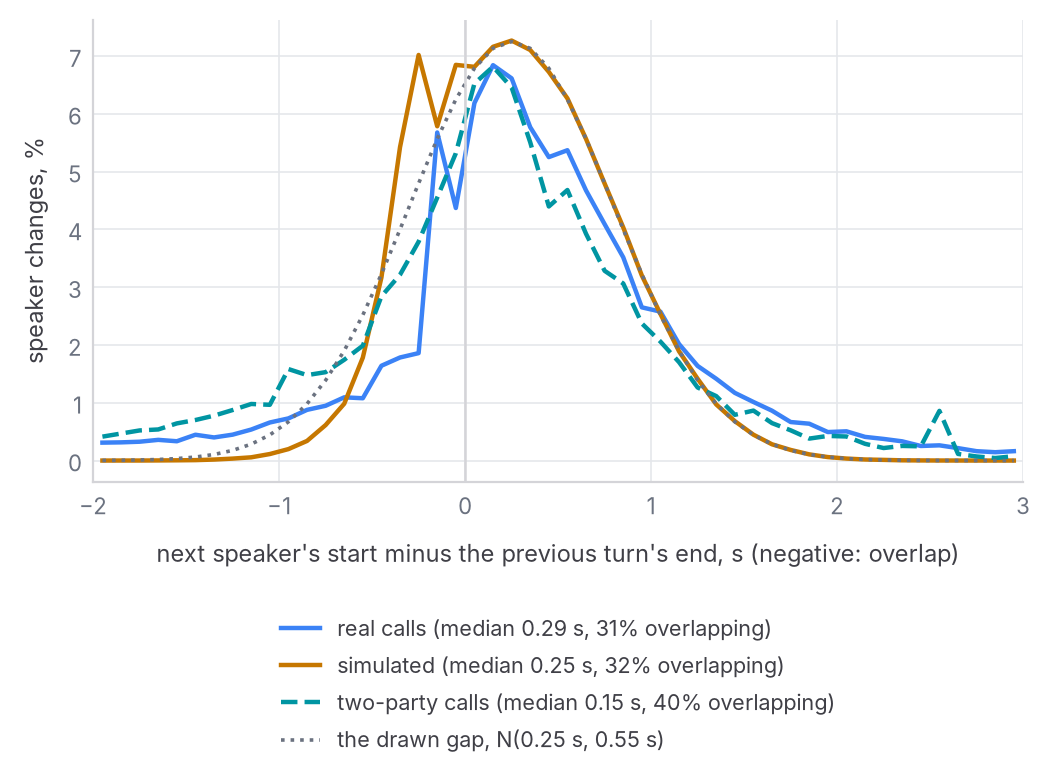}
\caption{The offset from the end of a turn to the start of the next speaker's turn (negative: they overlap), as a share of all speaker changes. Real call windows, simulated conversations, synthetic two-party calls, and the gap the planner draws.}
\label{fig:simfto}
\end{figure}

\textbf{Against the real calls.} Figure~\ref{fig:simfto} compares turn-taking. The offset from the end of one turn to the start of the next speaker's has a median of \val{simfig/fto/sim/median} s simulated and \val{simfig/fto/real/median} s real. \val{simfig/fto/sim/overlap-pct}\% of simulated speaker changes overlap, against \val{simfig/fto/real/overlap-pct}\%. The simulator is narrower: it never places a short acknowledgement deep inside another turn, and almost never a silence over 3 s. Section~\ref{app:sim} has the other comparisons.

\textbf{The rendered sets.} The training set has \val{data/sim/train-convs} conversations, \val{data/sim/train-hours} hours from \val{data/sim/voices} voices. The test set uses only voices that never occur in training: 40 conversations for every count from 1 to 20 speakers, 800 in all, and a clean twin with the same plans and no telephone lines.

\subsection{Other sources}

\label{sec:pairs}

\textbf{Synthetic two-party calls.} CallEnhancer's training calls are built from clean studio speech, two speakers on two channels, with every segment recorded at build time. Each channel goes through its own line and the two are summed. This gives \val{data/pairs/windows} windows, \val{data/pairs/hours} hours. Their clean and telephone versions are also the pairs for the encoder distillation (Section~\ref{sec:distill}).

\textbf{Speech that shares a channel.}\label{sec:shareddata} In every source above each voice has a line of its own. Section~\ref{sec:reschannel} shows what that costs. The remedy is real speech where voices share one microphone: \val{pub/hours} hours of AMI's training meetings \citep{carletta2005ami} and VoxConverse's development broadcasts \citep{chung2020spot}, half of them squeezed into a telephone band. Later runs use \val{pubmore/hours} hours, adding the ICSI meetings \citep{janin2003icsi}, NOTSOFAR-1 \citep{vinnikov2024notsofar}, DiPCo \citep{vansegbroeck2019dipco} and Simsamu \citep{medkit2023simsamu}.

\begin{figure}[H]
\centering
\includegraphics[width=0.85\linewidth]{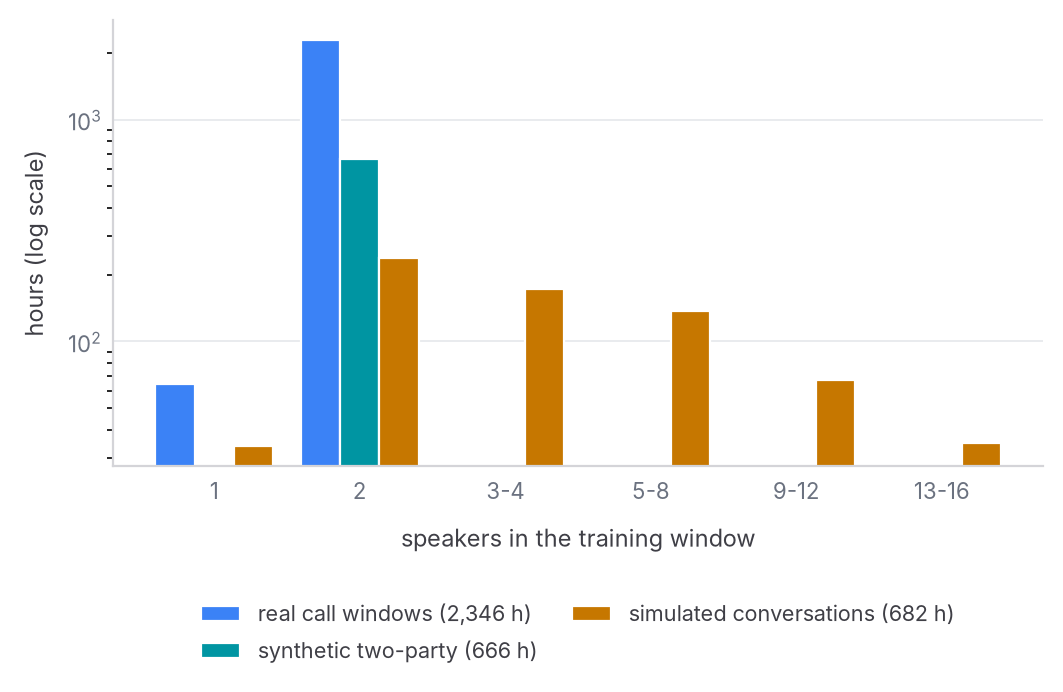}
\caption{Hours of training audio by source and by the number of speakers in the window (log scale).}
\label{fig:composition}
\end{figure}

Figure~\ref{fig:composition} shows the main run's audio by source and by speakers per window. The real calls supply the bulk, nearly all with two speakers. The simulated conversations supply every window with more than two.

\section{Model}

\label{sec:model}

\begin{figure}[H]
\centering
\includegraphics[width=\linewidth]{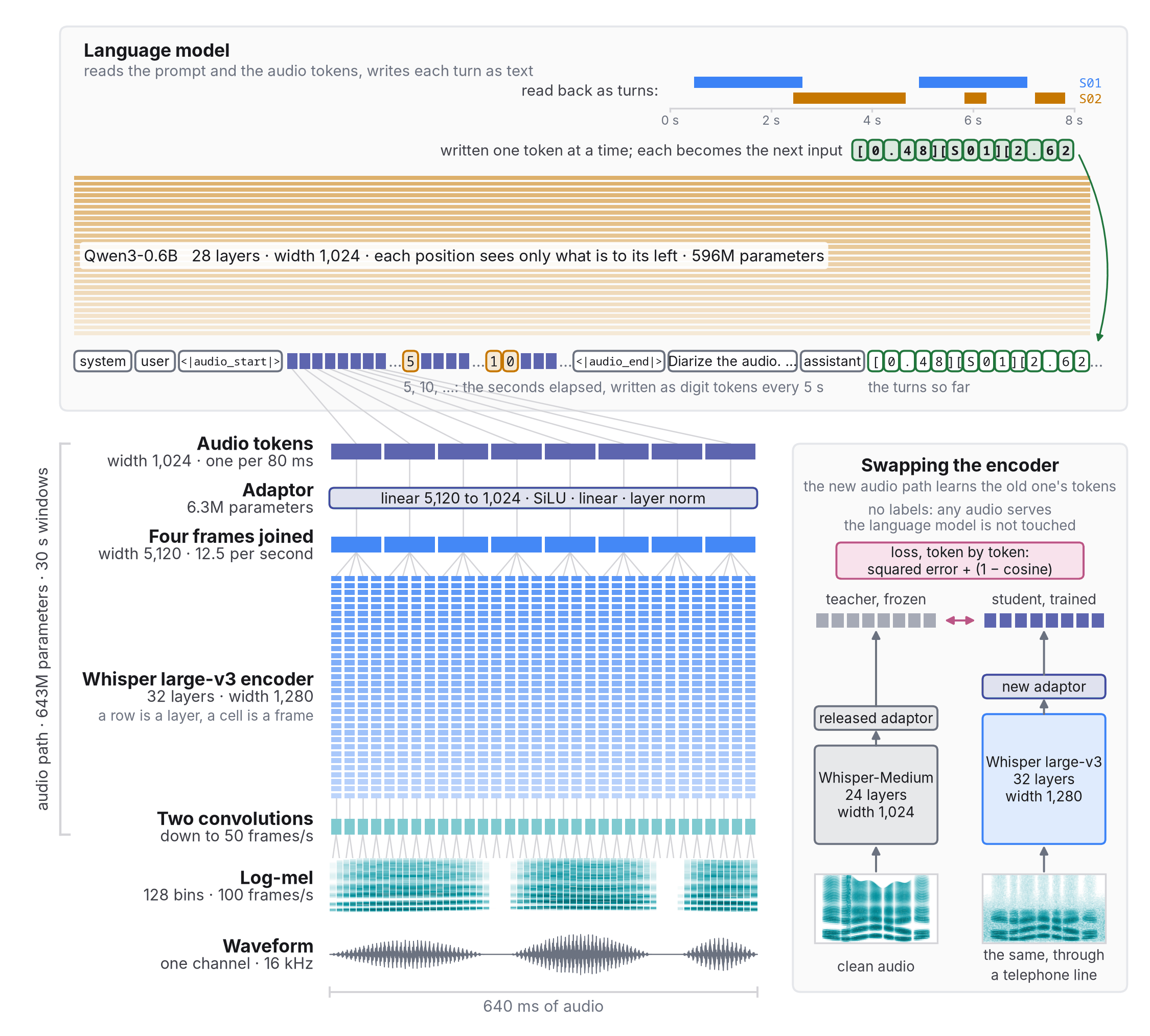}
\caption{The model, drawn as its frames and tokens. Bottom left: 640 ms of audio through the encoder. A cell is a frame and a row is a layer. Four encoder frames join into one audio token. Top: the sequence the language model reads, with the elapsed seconds written as digit tokens between the audio tokens, and the turns it writes one token at a time. Right: how the larger encoder was swapped in. The token counts and sizes are the model's own, and the audio is synthesised for the picture.}
\label{fig:model}
\end{figure}

Figure~\ref{fig:model} shows the model. An encoder turns audio into one token per 80 ms. A language model reads those tokens after a prompt and writes the turns as text.

\subsection{No speaker limit in the format}

\label{sec:capacity}

A speaker is the text \texttt{[S01]}, \texttt{[S02]} and so on. The tokenizer spells it from ordinary pieces: a bracket, \texttt{S} and one token per digit. There are no speaker tokens to run out of. Timestamps are spelled the same way, so a turn without its words costs 14 to 18 tokens. The limit is what the model learnt. Its simulator drew 2 to 12 speakers and its public tests reach 11 \citep{moss2026transcribe}. We measure the limit on simulated conversations of 1 to 20 speakers (Section~\ref{sec:rescapacity}).

\subsection{Swapping the encoder}

\label{sec:distill}

The released audio path is a Whisper-Medium encoder, a merge of four frames into one vector, and an adaptor that maps it to the language model's embeddings. Whisper large-v3 is wider, so swapping it in needs a new adaptor, 5{,}120 wide at its input. Everything after the adaptor stays as released. The model grows from \val{model/base/params} to \val{model/large/params} parameters.

We do not learn the new adaptor from diarization labels. The language model reads one embedding space, and narrow labels would pull it wherever the new encoder happens to point. We teach the new encoder and adaptor to produce the released model's audio tokens instead \citep{romero2015fitnets}. The teacher is the released audio path, frozen. Both read the same 30 s window, and the loss is a squared error plus one minus the cosine, token by token. No labels are needed. The teacher hears clean audio and the student hears the same audio through a telephone line. The pairs are the synthetic two-party calls and clean Malaysian and Singaporean podcast speech, \val{distill/hours} hours.

\begin{figure}[H]
\centering
\includegraphics[width=0.8\linewidth]{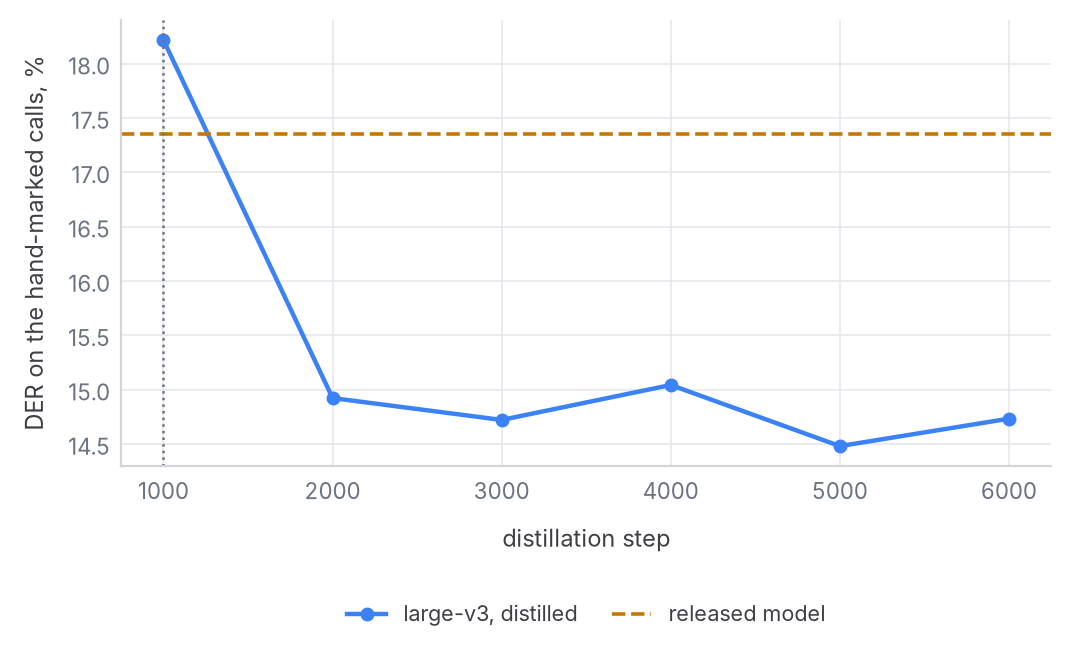}
\caption{DER on the 58 hand-marked calls of the released language model reading each distilled checkpoint's tokens, before any diarization training, against the released model.}
\label{fig:distillder}
\end{figure}

The test is whether the released language model can read the new tokens. We decode the hand-marked calls with each distilled checkpoint and the released language model, unchanged (Figure~\ref{fig:distillder}). After 1{,}000 steps, with only the adaptor trained, the swapped model has \val{gold/distill_s1000/der}\% DER against the released model's \val{gold/moss_base/der}\%. After 3{,}000 steps it has \val{gold/distill_s3000/der}\%, with less than half the speaker confusion and no diarization label seen. The student learnt to deliver from telephone audio the tokens the language model knows from clean audio.

\subsection{Training}

\label{sec:training}

The main model starts from the distilled encoder and adaptor and the released language model. Every parameter trains. The prompt asks for start, speaker and end without a transcript. The target is the window's turns by start time, and the loss is cross-entropy on the target tokens. Windows are drawn by hours: real calls \val{train/mix/calls}, simulated conversations \val{train/mix/synth}, synthetic two-party calls \val{train/mix/pairs}. A batch holds windows of one duration range, up to 600 s. Training runs \val{train/steps} steps with AdamW, at \val{train/lr-llm} for the language model, \val{train/lr-enc} for the encoder and \val{train/lr-ad} for the adaptor.

Later models change one thing at a time. Table~\ref{tab:runs} lists them, and Section~\ref{sec:analysis} gives each one's reason.

\begin{table}[H]
\centering
\caption{The models of this report. \emph{distilled}: the large-v3 encoder and adaptor of Section~\ref{sec:distill} with the released language model. \emph{(2)}: two models, the second a control (the 1.7B model with a random adaptor; the Nemotron fine-tune on the original labels). \emph{Budget}: the audio seen in training, as a share of the main run's 15{,}000 steps of up to 1{,}440 s. \emph{LoRA}: rank-32 adapters on the language model, merged afterwards; the adaptor always trains in full. The merged model averages the general model, the final recipe's three large-v3 models and the relabelled-calls model.}
\label{tab:runs}
\footnotesize
\begin{tabularx}{\linewidth}{>{\raggedright\arraybackslash}p{36mm}>{\raggedright\arraybackslash}p{22mm}>{\raggedright\arraybackslash}X>{\raggedleft\arraybackslash}p{15mm}>{\raggedright\arraybackslash}p{20mm}}
\toprule
\schead \scth{model} & \scth{starts from} & \scth{training data} & \scth{budget} & \scth{trains} \\
\midrule
main model & distilled & calls, simulated, two-party & 100\% & everything \\
+ shared lines & main model & calls, two-party, simulated with shared lines (half) & $+8$\% & everything \\
general model (released) & main model & calls, simulated, two-party, AMI and VoxConverse (a quarter) & $+8$\% & everything \\
final recipe, large-v3, LoRA (2 seeds) & distilled & the same, AMI and VoxConverse a fifth & 40\% & encoder, LoRA \\
final recipe, Medium, LoRA & released MOSS & as above & 40\% & encoder, LoRA \\
final recipe, large-v3, full & distilled & as above & 40\% & everything \\
final recipe, Qwen3-1.7B, LoRA (2) & distilled encoder, Qwen3-1.7B & as above & 40\% & encoder, LoRA \\
full budget & distilled & as above & 100\% & encoder, LoRA \\
relabelled calls & distilled & calls relabelled; the 201 h pool for AMI and VoxConverse & 100\% & encoder, LoRA \\
merged, version 1 & five of the above & none & none & weights averaged \\
second round, voted labels & merged & calls with the voted label, simulated again from it, two-party, the 201 h pool & $+13$\% & everything \\
second round, and half of CallHome (2 seeds) & merged & the same, and CallHome's adaptation half as 12\% of the audio & $+13$\% & everything \\
the same, 8{,}000 and 12{,}000 steps & the row above & the same & $+13$\% each & everything \\
Nemotron-3-Diarization, fine-tuned (2) & Nemotron-3-Diarization & as the relabelled model, $\leq 8$ speakers & 4{,}000 steps & everything \\
\bottomrule
\end{tabularx}
\end{table}

\subsection{Decoding}

\label{sec:decoding}

Every MOSS-format model decodes a whole recording in one greedy pass with vLLM \citep{kwon2023efficient}. On the hand-marked calls vLLM gives \val{r/gold58/ours/der}\% DER for our model and the reference implementation \val{hf/gold58/ours/der}\%. The output budget is 24 tokens per second of audio for our text-free models and 60 for models that also write the words.

Training windows end at ten minutes, and longer recordings can break a single pass. Such a recording is cut into ten-minute windows that overlap by a minute. Each window numbers its speakers afresh, so we link them, first where windows overlap and then by WeSpeaker embeddings \citep{wang2023wespeaker}. The fallback decodes in one pass and switches to windows only where the pass visibly fails: the budget is hit, or a timestamp passes the end of the audio.

\section{Experimental setup}

\label{sec:setup}

\textbf{Test sets.} Table~\ref{tab:sets} lists them. The hand-marked calls are the primary test. CallHome \citep{canavan1997callhome} is real telephone speech in five languages. AMI and VoxConverse test whether a model still works away from the telephone. The simulated conversations measure the number of speakers, and their clean twins what the telephone costs.

\begin{table}[H]
\centering
\caption{The test sets. Every input is mono 16 kHz; 8 kHz sources are up-sampled, not restored.}
\label{tab:sets}
\footnotesize
\begin{tabularx}{\linewidth}{>{\raggedright\arraybackslash}p{36mm}rrr>{\raggedright\arraybackslash}X}
\toprule
\schead \scth{set} & \scth{recordings} & \scth{hours} & \scth{turns} & \scth{what it is} \\
\midrule
hand-marked calls & 58 & 0.4 & 576 & the primary test: 58 clips of the private calls, turns marked by ear \\
CallHome English & 140 & 20.3 & 33{,}446 & two-party telephone calls between family members, 8 kHz \\
CallHome Mandarin & 140 & 20.3 & 36{,}892 & the same \\
CallHome Japanese & 120 & 18.7 & 37{,}629 & the same \\
CallHome German & 120 & 18.4 & 27{,}906 & the same \\
CallHome Spanish & 124 & 19.2 & 24{,}488 & the same; 16 recordings of noise left out \\
AMI, single distant mic. & 16 & 9.1 & 7{,}493 & four-person meetings of 25 to 50 minutes \\
VoxConverse test & 232 & 43.5 & 19{,}479 & broadcasts with up to 21 speakers \\
simulated & 800 & 17.4 & 30{,}939 & 1 to 20 voices through telephone lines, 40 per count \\
simulated, clean twin & 800 & 17.4 & 30{,}939 & the same conversations without telephone lines \\
CallHome, test halves & 318 & 48.3 & 79{,}809 & the second round: half of each language's recordings, by a hash of the name \\
simulated, second rendering & 800 & 17.4 & 31{,}796 & the second round: the same recipe drawn again \\
AMI, word-aligned & 16 & 9.1 & 17{,}441 & the same meetings against the forced alignment of their words \\
AISHELL-4 test & 20 & 12.7 & 10{,}541 & Mandarin meetings, the array's first channel; held out \\
AliMeeting test & 20 & 10.8 & 25{,}045 & Mandarin meetings, far field, word-aligned; held out \\
MagicData-RAMC test & 43 & 20.6 & 23{,}012 & two-party Mandarin conversations recorded on phones; held out, except for DiariZen \\
\bottomrule
\end{tabularx}
\end{table}

\textbf{Baselines.} The released MOSS-Transcribe-Diarize 0.9B with its own prompt, its words ignored. pyannote's community-1 pipeline \citep{bredin2023pyannote,plaquet2023powerset}. DiariZen \citep{han2025leveraging} with its multi-domain WavLM-large model. NVIDIA's Nemotron-3-Diarization \citep{nvidia2026nemotron} at the offline-style settings NVIDIA recommends. Microsoft's VibeVoice-ASR \citep{peng2026vibevoice}, its words ignored. Alibaba's 3D-Speaker pipeline \citep{chen2024threed}, which our run reproduces within a point of its authors' numbers. A second round, six weeks later, adds three newer systems. DiariZen's second release \citep{but2025diarizenv2}. eDIAR \citep{jung2026ediar}, which clusters speaker embeddings inside Nemotron-3-Diarization's slots and needs no training. NVIDIA's Nemotron-3.5-Transcribe \citep{nvidia2026nemotron35}, a 30B speech language model that transcribes with speaker tags; we score the speaker segments it returns beside the transcript, as its card instructs, and ignore the words. All run on our own hardware at their defaults, and none is told the number of speakers. Nemotron-3-Diarization trained on VoxConverse's test set and on CALLHOME conversations from the 2000 NIST evaluation. Its VoxConverse result is not held out, and its CallHome results may not be.

\textbf{Metrics.} DER sums missed speech, false alarm and speaker confusion over the reference speech time, after the best one-to-one mapping of speakers \citep{fiscus2006rich}. We report it at collar 0 with overlap scored, as the MOSS benchmark does, and with a 0.25 s collar, the telephone convention. We also report segment F1: a predicted turn matches a reference turn of the mapped speaker at IoU $\geq 0.5$. Differences between systems come with a paired bootstrap over recordings, 2{,}000 draws, and its 95\% interval.

\section{Results}

\label{sec:results}

\subsection{The hand-marked calls}

\label{sec:resgold}

\begin{figure}[H]
\centering
\includegraphics[width=0.85\linewidth]{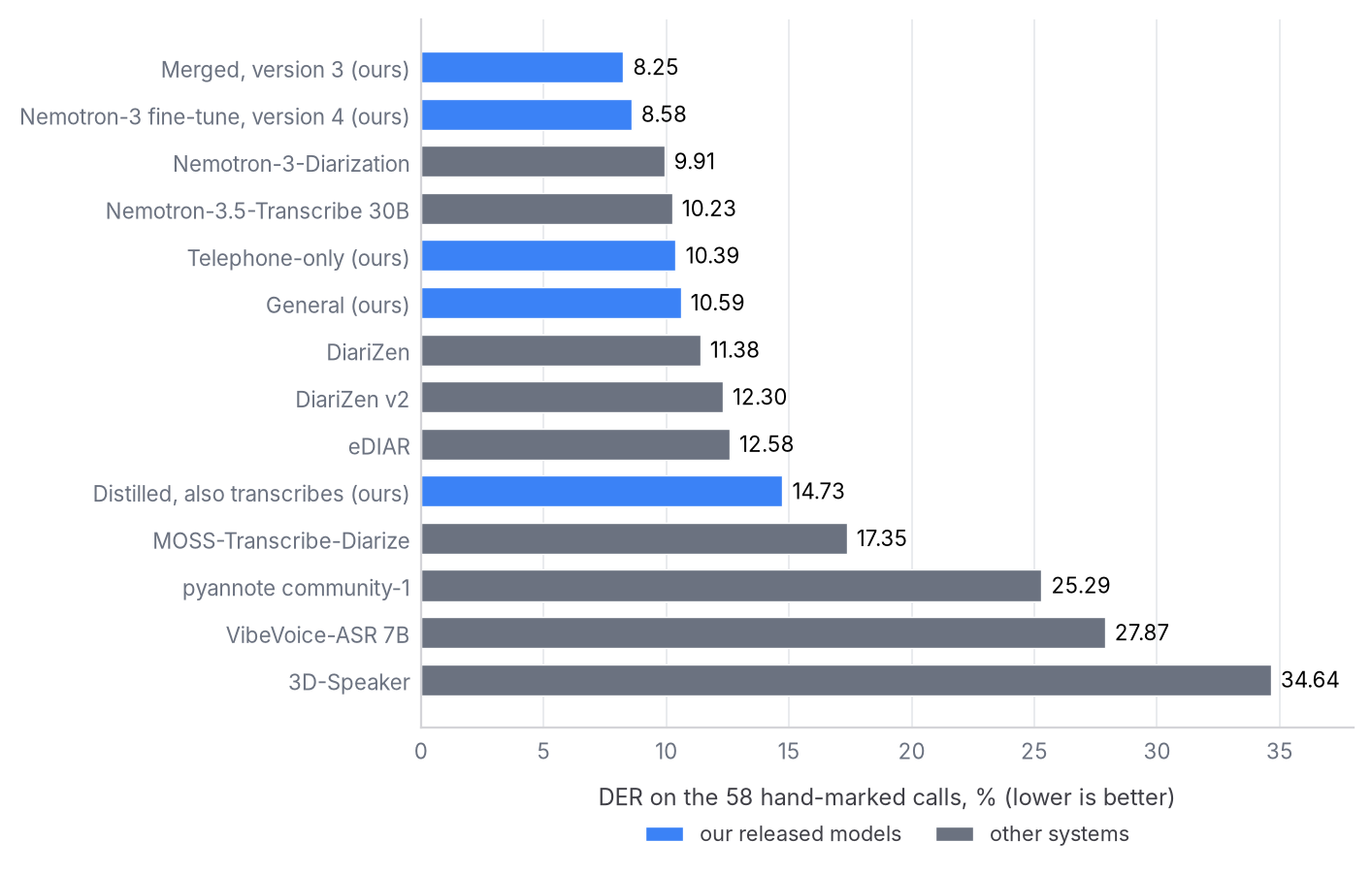}
\caption{DER on the 58 hand-marked calls at collar 0, best first: the other systems (grey) and the current version of each model we release (blue). Differences of a point or less are within the noise of 58 clips.}
\label{fig:goldbars}
\end{figure}

Table~\ref{tab:gold} and Figure~\ref{fig:goldbars} compare the systems on the 58 hand-marked calls. Our main model has \val{r/gold58/ours/der}\% DER, against \val{r/gold58/moss_base/der}\% for the released model it starts from. It misses half as much speech and almost never confuses the two parties.

\begin{table}[H]
\centering
\caption{The 58 hand-marked calls (576 turns, 1{,}212.5 s of speech): diarization error rate at collar 0 and its parts, DER with a 0.25 s collar, segment F1 at IoU $\geq 0.5$, the share of matched turns whose start and end lie within 0.25 s of the marked ones, and the share of clips with the right number of speakers. Mono 16 kHz input for every system; no system is told the number of speakers. Our rows: the main model; its two later stages (+ shared lines; + AMI/VoxConverse train, the released general model); the model trained on relabelled calls (Section~\ref{sec:resfull}); the first merged model, an average of five, and an average that gives the relabelled model half the weight (Section~\ref{sec:resmerge}); Nemotron-3-Diarization fine-tuned on our data (Section~\ref{sec:resnemoft}). The last three rows are later releases: version 3 of the merged model (Section~\ref{sec:round3}), version 4 of the Nemotron-3 fine-tune (Section~\ref{sec:podcast}) and the distilled model (Section~\ref{sec:distill}).}
\label{tab:gold}
\footnotesize
\begin{adjustbox}{max width=\linewidth}
\begin{tabular}{lrrrrrrrrr}
\toprule
\schead & & \multicolumn{3}{c}{\scth{DER parts}} & & & \multicolumn{2}{c}{\scth{within 0.25 s, \%}} & \\
\cmidrule(lr){3-5}\cmidrule(lr){8-9}
\schead \scth{system} & \scth{DER} & \scth{miss} & \scth{FA} & \scth{conf.} & \scth{DER@0.25} & \scth{Seg-F1} & \scth{start} & \scth{end} & \scth{spk.} \\
\midrule
pyannote community-1 & 25.29 & 9.20 & 4.21 & 11.88 & 18.00 & 56.4 & 73.0 & 77.6 & 84.5 \\
3D-Speaker, CAM++ (Alibaba) & 34.64 & 4.75 & 18.39 & 11.50 & 21.14 & 49.4 & 60.2 & 60.5 & 55.2 \\
DiariZen (WavLM-large, pruned) & 11.38 & 7.87 & \textbf{2.14} & 1.37 & 7.44 & 77.8 & 86.7 & 85.9 & 96.6 \\
DiariZen v2 (WavLM-large, pruned) & 12.30 & 8.19 & 2.24 & 1.87 & 8.22 & 75.8 & 85.3 & 85.1 & 96.6 \\
Nemotron-3-Diarization (NVIDIA) & 9.91 & 7.19 & 2.40 & 0.32 & 5.60 & 79.7 & 88.9 & 87.9 & 98.3 \\
eDIAR (Nemotron-3 slots, e-means) & 12.58 & 7.12 & 2.33 & 3.13 & 7.71 & 78.7 & 87.8 & 88.4 & 91.4 \\
Nemotron-3.5-Transcribe 30B (NVIDIA) & 10.23 & 6.97 & 2.93 & 0.33 & 5.94 & 79.2 & 88.9 & 87.7 & 98.3 \\
VibeVoice-ASR 7B (Microsoft) & 27.87 & 9.42 & 15.46 & 3.00 & 13.47 & 65.2 & 45.8 & 64.5 & 87.9 \\
MOSS-Transcribe-Diarize 0.9B, released & 17.35 & 12.47 & 2.85 & 2.04 & 8.48 & 70.8 & 86.7 & 79.2 & 94.8 \\
ours (large-v3) & 10.39 & 6.79 & 3.46 & 0.14 & 4.17 & 87.5 & 91.3 & 90.6 & 96.6 \\
ours (large-v3), + shared lines & 10.42 & 6.42 & 3.84 & 0.16 & 4.31 & 87.7 & 90.6 & 90.6 & 94.8 \\
ours (large-v3), + AMI/VoxConverse train & 10.59 & 6.75 & 3.71 & 0.12 & 4.33 & 86.1 & 90.7 & 90.2 & 94.8 \\
ours (large-v3), relabelled calls & 9.02 & 6.76 & 2.14 & \textbf{0.12} & 5.17 & 84.8 & 90.8 & 87.9 & 98.3 \\
ours (large-v3), merged, version 1 & 8.74 & 5.25 & 3.36 & 0.14 & 3.70 & 88.9 & 92.8 & 91.1 & 96.6 \\
ours (large-v3), merged, relabelled at half & \textbf{8.24} & 5.24 & 2.86 & 0.14 & 4.00 & 88.6 & 92.0 & 90.9 & 98.3 \\
Nemotron-3-Diarization, fine-tuned on our data & 8.38 & 6.08 & 2.18 & 0.12 & 4.58 & 84.9 & 91.4 & 89.1 & \textbf{100.0} \\
ours (large-v3), merged, version 3 & 8.25 & 4.59 & 3.52 & 0.14 & \textbf{3.36} & \textbf{89.8} & \textbf{93.6} & 91.3 & 96.6 \\
Nemotron-3-Diarization, fine-tuned, version 4 & 8.58 & \textbf{4.17} & 3.56 & 0.84 & 4.00 & 87.2 & 92.1 & \textbf{92.1} & \textbf{100.0} \\
ours (distilled), also transcribes & 14.73 & 10.95 & 2.85 & 0.93 & 6.38 & 75.2 & 88.1 & 81.6 & 94.8 \\
\bottomrule
\end{tabular}
\end{adjustbox}
\end{table}

At collar 0 its lead over DiariZen is within the noise of 58 clips, an interval of \val{bs/gold58/ours-diarizen/c0/lo} to \val{bs/gold58/ours-diarizen/c0/hi} points. With the collar the lead is \val{bs/gold58/ours-diarizen/c25/absdiff} points (\val{bs/gold58/ours-diarizen/c25/lo} to \val{bs/gold58/ours-diarizen/c25/hi}). The difference is in the turns: \val{r/gold58/ours/seg_f1}\% of ours match a marked turn, against \val{r/gold58/diarizen/seg_f1}\% of DiariZen's. The model's error is within a point of its own labels' \val{lab/used/der}\%. It has learnt about as much as those labels can teach.

Better labels and merging made better models (Sections~\ref{sec:resfull} to~\ref{sec:resmerge}). The first merged model has \val{r/gold58/merge_soup5/der}\%, or \val{r/gold58/merge_soup5/der_c025}\% with the collar. Its current release, version 3, has \val{r/gold58/long_soup3/der}\% and \val{r/gold58/long_soup3/der_c025}\%. Nemotron-3-Diarization fine-tuned on our data has \val{r/gold58/nemotron3_ft/der}\%. 3D-Speaker and VibeVoice-ASR are far behind, and most of VibeVoice-ASR's error is false alarm.

The second round's systems do not change the order. DiariZen v2 has \val{r/gold58/diarizen_v2/der}\%, eDIAR \val{r/gold58/ediar/der}\% and Nemotron-3.5-Transcribe \val{r/gold58/nemotron35/der}\%. The 30B model is no better here than the diarizer NVIDIA released before it.

\subsection{CallHome}

\label{sec:rescallhome}

\begin{figure}[H]
\centering
\includegraphics[width=0.85\linewidth]{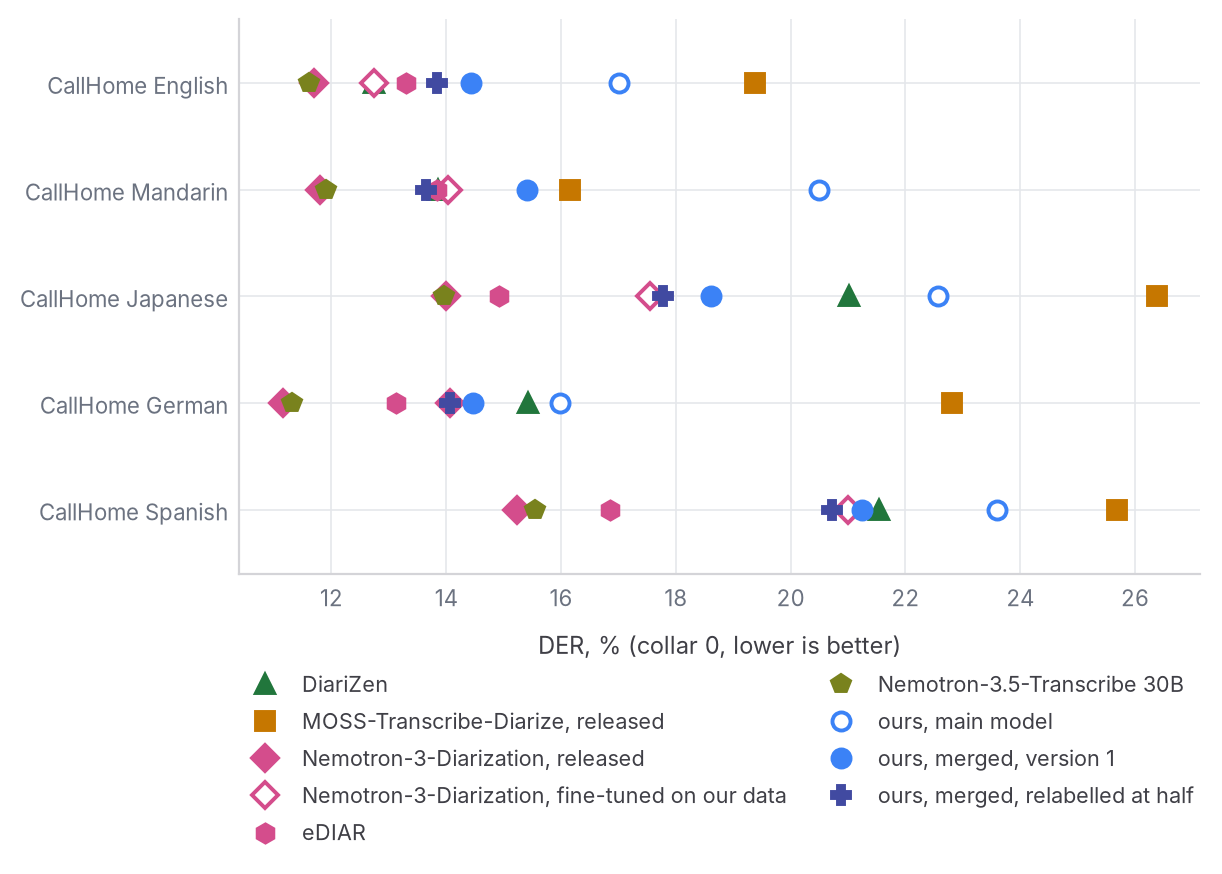}
\caption{CallHome in five languages, DER at collar 0: the baselines, our main model and our merged models.}
\label{fig:callhomedots}
\end{figure}

CallHome is harder for every system (Table~\ref{tab:public}, Figure~\ref{fig:callhomedots}). Nemotron-3-Diarization leads on all five languages, but it trained on CALLHOME conversations, so its results may not be held out. DiariZen is the strongest of the others. Our main model trails it on English by \val{bs/callhome_eng/ours-diarizen/c0/absdiff} points at collar 0 and by \val{bs/callhome_eng/ours-diarizen/c25/absdiff} with the collar (Table~\ref{tab:public25}), an interval that includes zero.

Nemotron-3.5-Transcribe is within \val{n35/maxdiff} points of Nemotron-3-Diarization on every CallHome language: its speaker segments behave like that model's. eDIAR trades confusion on two-party calls for the best VoxConverse result, \val{r/voxconverse/ediar/der}\%. DiariZen v2 is level with the first release.

\begin{table}[H]
\centering
\caption{Diarization error rate (\%, collar 0) on every evaluation set. The best system per set is in bold; -- marks a run not completed.}
\label{tab:public}
\footnotesize
\begin{adjustbox}{max width=\linewidth}
\begin{tabular}{lrrrrrrrrr}
\toprule
\schead \scth{system} & \scth{hand-marked calls} & \scth{CallHome eng} & \scth{zho} & \scth{jpn} & \scth{deu} & \scth{spa} & \scth{AMI SDM} & \scth{VoxConverse} & \scth{simulated} \\
\midrule
pyannote community-1 & 25.29 & 19.38 & 20.37 & 29.12 & 20.58 & 27.01 & 19.91 & 11.14 & 57.36 \\
3D-Speaker, CAM++ (Alibaba) & 34.64 & 25.48 & 25.17 & 30.75 & 22.62 & 28.87 & 22.52 & 12.40 & 53.94 \\
DiariZen (WavLM-large, pruned) & 11.38 & 12.74 & 13.86 & 21.01 & 15.42 & 21.54 & 13.98 & 9.19 & 51.19 \\
DiariZen v2 (WavLM-large, pruned) & 12.30 & 12.90 & 14.08 & 21.23 & 15.69 & 21.84 & 13.91 & 9.16 & -- \\
Nemotron-3-Diarization (NVIDIA) & 9.91 & 11.69 & \textbf{11.80} & 13.99 & \textbf{11.16} & \textbf{15.24} & 27.66 & 8.23 & 41.84 \\
eDIAR (Nemotron-3 slots, e-means) & 12.58 & 13.30 & 13.84 & 14.92 & 13.12 & 16.85 & 27.15 & \textbf{6.63} & -- \\
Nemotron-3.5-Transcribe 30B (NVIDIA) & 10.23 & \textbf{11.62} & 11.90 & \textbf{13.97} & 11.31 & 15.54 & 27.73 & 8.63 & -- \\
VibeVoice-ASR 7B (Microsoft) & 27.87 & 42.69 & 32.85 & 33.08 & 23.81 & 28.84 & 35.09 & 14.80 & 63.12 \\
MOSS-Transcribe-Diarize 0.9B, released & 17.35 & 19.38 & 16.15 & 26.38 & 22.81 & 25.68 & 27.99 & 15.67 & 47.56 \\
ours (large-v3) & 10.39 & 17.02 & 20.49 & 22.57 & 15.98 & 23.59 & 60.81 & 39.14 & 12.67 \\
ours (large-v3), + shared lines & 10.42 & 16.47 & 20.41 & 20.81 & 15.01 & 24.41 & 68.11 & 40.28 & \textbf{12.40} \\
ours (large-v3), + AMI/VoxConverse train & 10.59 & 16.11 & 16.51 & 21.23 & 15.13 & 21.97 & 29.72 & 20.20 & 12.89 \\
ours (large-v3), relabelled calls & 9.02 & 15.30 & 14.48 & 17.33 & 14.83 & 20.20 & 23.93 & 19.39 & 13.26 \\
ours (large-v3), merged, version 1 & 8.74 & 14.42 & 15.40 & 18.61 & 14.47 & 21.24 & 22.01 & 15.65 & 13.45 \\
ours (large-v3), merged, relabelled at half & \textbf{8.24} & 13.85 & 13.64 & 17.77 & 14.07 & 20.71 & 22.35 & 15.67 & 13.15 \\
Nemotron-3-Diarization, fine-tuned on our data & 8.38 & 12.74 & 14.03 & 17.54 & 14.06 & 21.01 & \textbf{13.05} & 9.16 & 27.34 \\
\bottomrule
\end{tabular}
\end{adjustbox}
\end{table}

\begin{table}[H]
\centering
\caption{Diarization error rate (\%, collar 0.25 s) on every evaluation set. The best system per set is in bold; -- marks a run not completed.}
\label{tab:public25}
\footnotesize
\begin{adjustbox}{max width=\linewidth}
\begin{tabular}{lrrrrrrrrr}
\toprule
\schead \scth{system} & \scth{hand-marked calls} & \scth{CallHome eng} & \scth{zho} & \scth{jpn} & \scth{deu} & \scth{spa} & \scth{AMI SDM} & \scth{VoxConverse} & \scth{simulated} \\
\midrule
pyannote community-1 & 18.00 & 12.49 & 13.77 & 22.94 & 14.51 & 21.96 & 13.21 & 6.82 & 46.84 \\
3D-Speaker, CAM++ (Alibaba) & 21.14 & 12.27 & 11.99 & 21.77 & 12.38 & 21.32 & 14.54 & 6.98 & 32.21 \\
DiariZen (WavLM-large, pruned) & 7.44 & 8.05 & 9.34 & 15.53 & 11.04 & 17.38 & 9.00 & 5.74 & 42.52 \\
DiariZen v2 (WavLM-large, pruned) & 8.22 & 8.12 & 9.57 & 15.71 & 11.25 & 17.66 & 9.06 & 5.73 & -- \\
Nemotron-3-Diarization (NVIDIA) & 5.60 & 7.23 & \textbf{6.75} & \textbf{9.10} & \textbf{6.07} & \textbf{10.53} & 25.34 & 5.56 & 34.18 \\
eDIAR (Nemotron-3 slots, e-means) & 7.71 & 7.89 & 8.02 & 9.51 & 7.69 & 11.91 & 24.33 & \textbf{3.43} & -- \\
Nemotron-3.5-Transcribe 30B (NVIDIA) & 5.94 & 7.12 & 6.83 & 9.13 & 6.22 & 10.87 & 25.54 & 5.91 & -- \\
VibeVoice-ASR 7B (Microsoft) & 13.47 & 29.60 & 16.18 & 22.15 & 12.49 & 19.79 & 26.53 & 9.16 & 44.52 \\
MOSS-Transcribe-Diarize 0.9B, released & 8.48 & 9.11 & 7.59 & 17.62 & 12.22 & 18.34 & 23.43 & 10.58 & 35.70 \\
ours (large-v3) & 4.17 & 8.72 & 13.32 & 16.51 & 10.25 & 18.77 & 59.40 & 36.31 & 6.84 \\
ours (large-v3), + shared lines & 4.31 & 8.42 & 13.50 & 15.48 & 9.40 & 19.71 & 68.99 & 37.62 & \textbf{6.78} \\
ours (large-v3), + AMI/VoxConverse train & 4.33 & 8.16 & 9.73 & 14.55 & 9.30 & 16.81 & 26.09 & 17.04 & 7.07 \\
ours (large-v3), relabelled calls & 5.17 & 10.06 & 8.38 & 12.87 & 10.33 & 16.15 & 20.19 & 16.17 & 7.15 \\
ours (large-v3), merged, version 1 & \textbf{3.70} & 7.25 & 9.54 & 13.43 & 9.16 & 16.64 & 18.54 & 12.50 & 7.42 \\
ours (large-v3), merged, relabelled at half & 4.00 & 7.46 & 8.29 & 12.94 & 9.14 & 16.35 & 19.01 & 12.53 & 7.14 \\
Nemotron-3-Diarization, fine-tuned on our data & 4.58 & \textbf{5.76} & 7.97 & 11.85 & 8.01 & 16.42 & \textbf{8.55} & 6.10 & 20.16 \\
\bottomrule
\end{tabular}
\end{adjustbox}
\end{table}

\begin{figure}[H]
\centering
\includegraphics[width=0.8\linewidth]{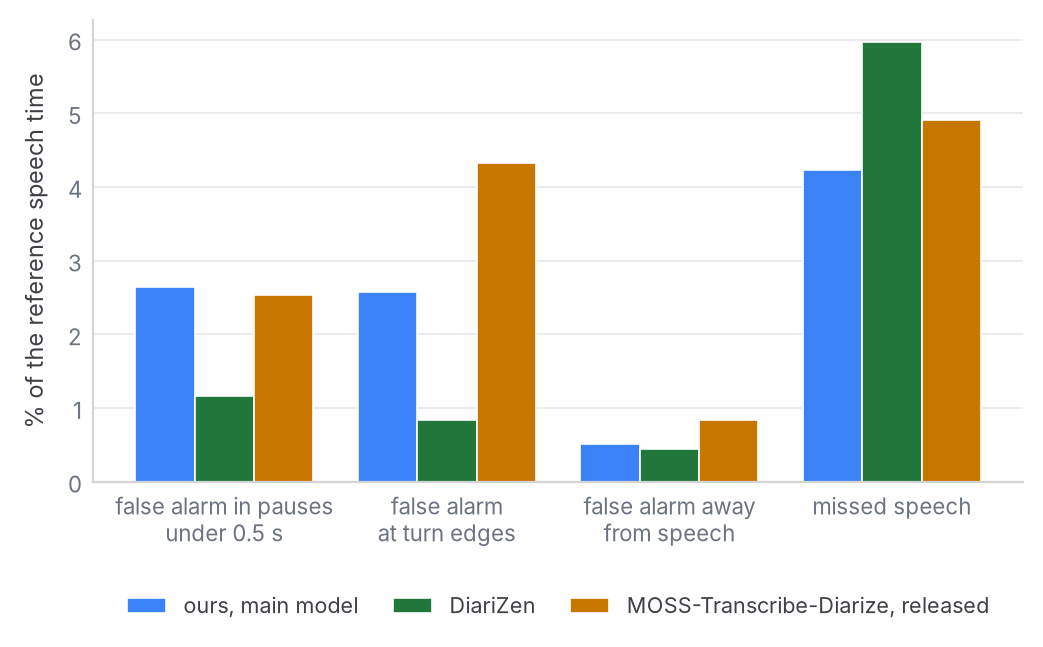}
\caption{CallHome English: false alarm by where it falls, regardless of speaker, and missed speech.}
\label{fig:fawhere}
\end{figure}

Two things explain most of the gap, and neither is the telephone. The first is where a turn ends. CallHome's reference splits a speaker's talk at short pauses. Our labels bridge pauses under 0.25 s, as the hand-marked calls do. Our extra false alarm sits exactly there, in short pauses and at turn edges (Figure~\ref{fig:fawhere}). Away from speech our model and DiariZen are level, and ours misses less.

The second is the number of speakers. A third voice on CallHome is usually someone handed the phone, and our main model rarely finds one (Table~\ref{tab:spkcount}). Of the \val{spk/zho/three} Mandarin calls with three speakers it reports two for \val{spk/zho/ours/three-as-two}. Section~\ref{sec:reschannel} finds the cause. With the remedy, the relabelled calls and merging, our models are ahead of DiariZen on four of the five languages.

\begin{table}[H]
\centering
\caption{Speaker counting on CallHome, all five languages pooled: the share of calls for which each system finds exactly the reference number of speakers, for calls with two speakers and for calls with three or more, and how often a call with three or more comes out as two.}
\label{tab:spkcount}
\footnotesize
\begin{adjustbox}{max width=\linewidth}
\begin{tabular}{lrrrr}
\toprule
\schead & \multicolumn{1}{c}{\scth{2 speakers}} & \multicolumn{2}{c}{\scth{3 or more speakers}} & \\
\cmidrule(lr){2-2}\cmidrule(lr){3-4}
\schead \scth{system} & \scth{exact, \%} & \scth{exact, \%} & \scth{found 2, \%} & \scth{calls} \\
\midrule
pyannote community-1 & 98.2 & 55.6 & 27.2 & 644 \\
3D-Speaker, CAM++ (Alibaba) & 60.2 & 49.0 & 21.2 & 644 \\
DiariZen (WavLM-large, pruned) & 83.4 & 68.9 & 9.9 & 644 \\
Nemotron-3-Diarization (NVIDIA) & 89.5 & 78.1 & 4.0 & 644 \\
VibeVoice-ASR 7B (Microsoft) & 98.6 & 60.3 & 23.2 & 644 \\
MOSS-Transcribe-Diarize 0.9B, released & 99.8 & 59.6 & 21.9 & 644 \\
ours (large-v3) & 99.2 & 11.3 & 81.5 & 644 \\
ours (large-v3), + shared lines & 95.1 & 21.2 & 63.6 & 644 \\
ours (large-v3), + AMI/VoxConverse train & 82.4 & 45.0 & 26.5 & 644 \\
ours (large-v3), relabelled calls & 56.2 & 51.0 & 15.2 & 644 \\
ours (large-v3), merged, version 1 & 89.9 & 41.7 & 37.7 & 644 \\
ours (large-v3), merged, relabelled at half & 85.0 & 53.6 & 27.2 & 644 \\
Nemotron-3-Diarization, fine-tuned on our data & 97.0 & 53.0 & 32.5 & 644 \\
\bottomrule
\end{tabular}
\end{adjustbox}
\end{table}

\subsection{Meetings and broadcasts}

\label{sec:resfar}

\begin{figure}[H]
\centering
\includegraphics[width=0.85\linewidth]{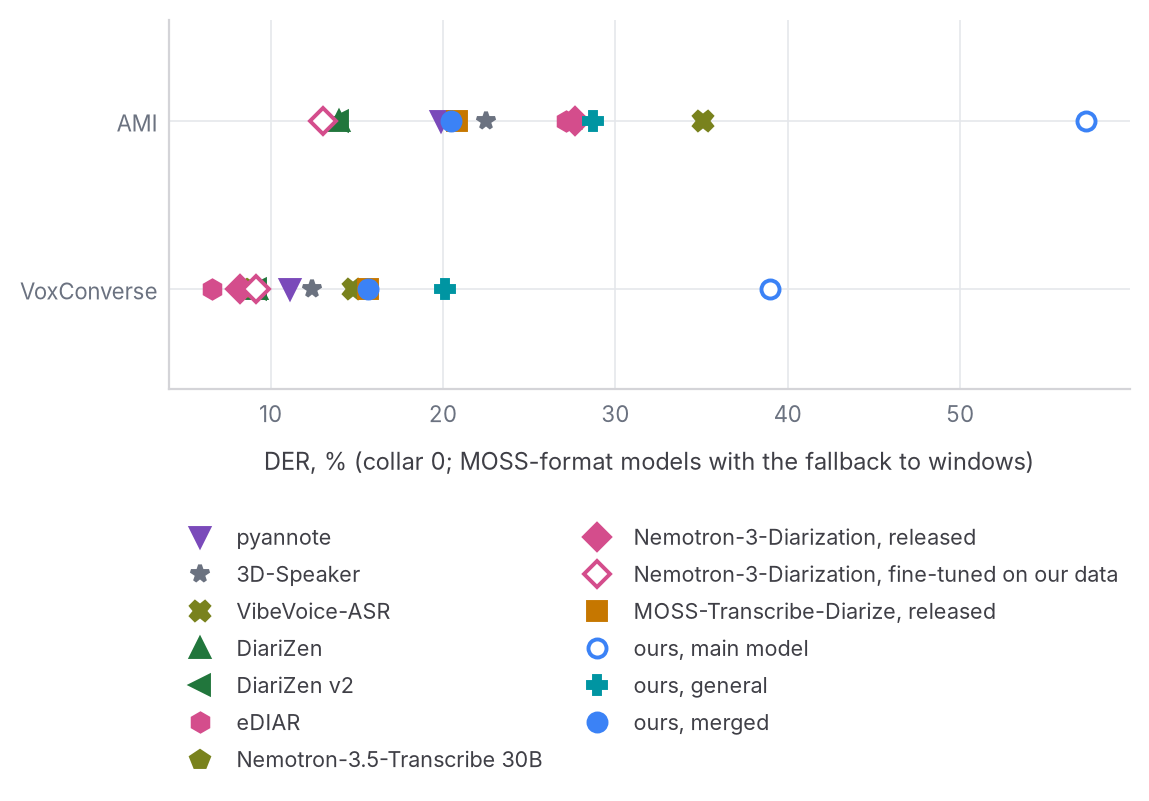}
\caption{AMI and VoxConverse, DER at collar 0. The MOSS-format models decode with the fallback to windows.}
\label{fig:longdots}
\end{figure}

AMI and VoxConverse are far from a telephone call: wideband audio, several speakers on one microphone, recordings of up to fifty minutes (Figure~\ref{fig:longdots}). Our main model fails on both, with \val{r/ami_sdm/ours/der}\% on AMI, mostly by confusing speakers. It fails on broadcasts with one or two speakers too, so length is not the reason. Training on these corpora's training splits brings AMI to \val{r/ami_sdm/ours2d/der}\%.

Long recordings also break single-pass decoding. On AMI \val{df/ami_sdm/final_v3_lora/failed} of the 16 one-pass decodes of one of our models loop or run past the audio. Ten-minute windows with linked speakers remove the failures, and the fallback keeps the single pass where it is sound (Table~\ref{tab:window}).

\begin{table}[H]
\centering
\caption{Long recordings decoded in one pass, in ten-minute windows overlapping by at least a minute with speakers linked across windows, and in one pass with a fallback to windows where the one pass visibly fails (its token budget hit or its timestamps past the end of the audio). DER at collar 0; \emph{failed}: one-pass decodes that failed, of 16 AMI meetings and 232 VoxConverse recordings.}
\label{tab:window}
\footnotesize
\begin{adjustbox}{max width=\linewidth}
\begin{tabular}{lrrrrrrrr}
\toprule
\schead & \multicolumn{4}{c}{\scth{AMI}} & \multicolumn{4}{c}{\scth{VoxConverse}} \\
\cmidrule(lr){2-5}\cmidrule(lr){6-9}
\schead \scth{model} & \scth{one pass} & \scth{windows} & \scth{fallback} & \scth{failed} & \scth{one pass} & \scth{windows} & \scth{fallback} & \scth{failed} \\
\midrule
main model & 60.81 & \textbf{56.33} & 57.31 & 3 & 39.14 & 41.03 & \textbf{38.99} & 1 \\
released general & 29.72 & 31.40 & \textbf{28.72} & 3 & 20.20 & \textbf{19.99} & 20.13 & 2 \\
large-v3, LoRA & 70.39 & 29.14 & \textbf{27.41} & 6 & 17.24 & \textbf{16.44} & 17.24 & 0 \\
Medium, LoRA & 35.40 & \textbf{23.78} & 25.42 & 3 & 14.85 & \textbf{14.20} & 14.41 & 2 \\
large-v3, full & 51.26 & \textbf{28.60} & 36.59 & 3 & 22.81 & \textbf{17.77} & 18.70 & 1 \\
released MOSS & 27.99 & 24.14 & \textbf{20.81} & 1 & 15.67 & \textbf{15.04} & 15.67 & 0 \\
\bottomrule
\end{tabular}
\end{adjustbox}
\end{table}

\subsection{How many speakers}

\label{sec:rescapacity}

\begin{figure}[H]
\centering
\includegraphics[width=0.85\linewidth]{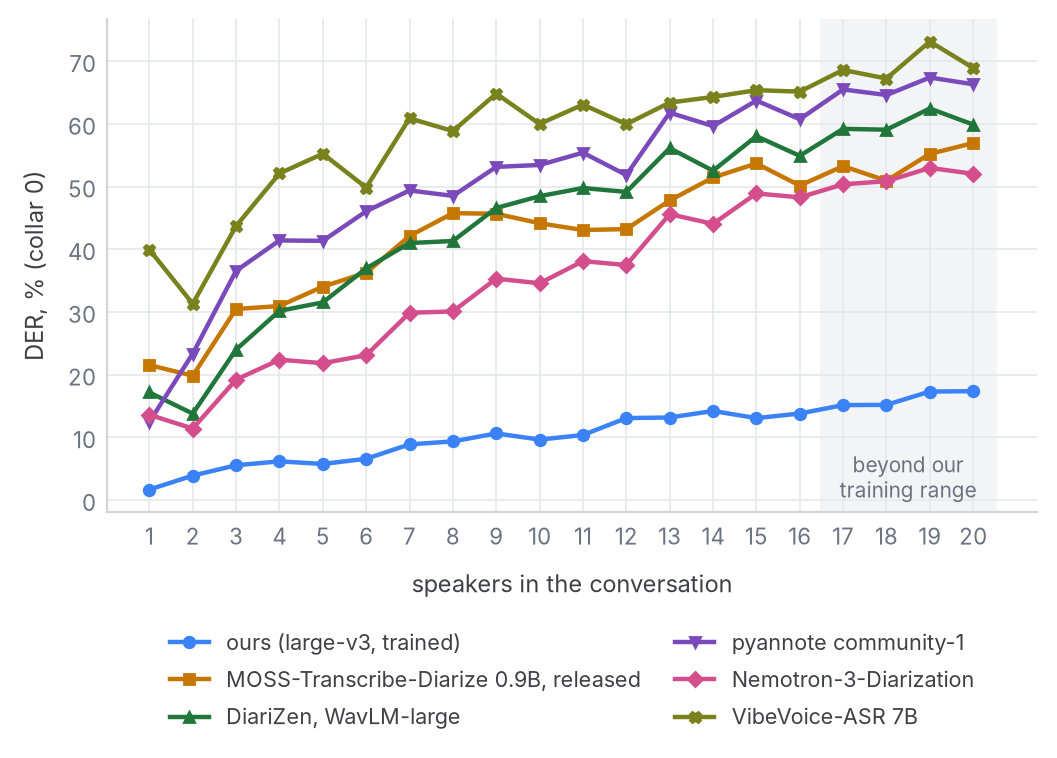}
\caption{DER on the held-out simulated telephone conversations by the number of speakers, 40 conversations each. The shaded counts lie beyond the 16 speakers of our training mixtures.}
\label{fig:capacity}
\end{figure}

The simulated test measures how many speakers each system can follow (Table~\ref{tab:capacity}, Figure~\ref{fig:capacity}). Our model's error grows slowly, from \val{cap/synth/ours/2/der}\% with two voices to \val{cap/synth/ours/13-16/der}\% with thirteen to sixteen. pyannote and the released model pass 30\% at three speakers, DiariZen at four and Nemotron-3-Diarization at eight, the most it can name.

\begin{table}[H]
\centering
\caption{Held-out simulated telephone conversations by number of speakers (40 per count; voices never seen in training). Left: DER at collar 0, pooled over the conversations of each bucket. Right: the share of conversations with exactly the right number of speakers.}
\label{tab:capacity}
\footnotesize
\begin{adjustbox}{max width=\linewidth}
\begin{tabular}{lrrrrrrrrrrrrrr}
\toprule
\schead & \multicolumn{7}{c}{\scth{DER, \%}} & \multicolumn{7}{c}{\scth{speaker count exact, \%}} \\
\cmidrule(lr){2-8}\cmidrule(lr){9-15}
\schead \scth{system} & \scth{1} & \scth{2} & \scth{3–4} & \scth{5–8} & \scth{9–12} & \scth{13–16} & \scth{17–20} & \scth{1} & \scth{2} & \scth{3–4} & \scth{5–8} & \scth{9–12} & \scth{13–16} & \scth{17–20} \\
\midrule
pyannote community-1 & 12.5 & 23.4 & 39.0 & 46.3 & 53.5 & 61.5 & 66.0 & 68 & 90 & 6 & 1 & 0 & 0 & 0 \\
3D-Speaker, CAM++ (Alibaba) & 32.1 & 40.6 & 51.4 & 53.2 & 53.3 & 53.9 & 56.5 & 80 & 68 & 26 & 14 & 2 & 1 & 0 \\
DiariZen (WavLM-large, pruned) & 17.2 & 13.8 & 27.1 & 37.7 & 48.5 & 55.4 & 60.2 & 45 & 92 & 40 & 0 & 0 & 0 & 0 \\
Nemotron-3-Diarization (NVIDIA) & 13.6 & 11.4 & 20.8 & 26.2 & 36.4 & 46.7 & 51.6 & 72 & 90 & 55 & 13 & 0 & 0 & 0 \\
VibeVoice-ASR 7B (Microsoft) & 39.9 & 31.3 & 47.9 & 56.2 & 62.0 & 64.6 & 69.5 & 72 & 98 & 16 & 2 & 0 & 1 & 0 \\
MOSS-Transcribe-Diarize 0.9B, released & 21.5 & 19.8 & 30.7 & 39.6 & 44.0 & 50.8 & 54.1 & 50 & 75 & 32 & 6 & 2 & 1 & 1 \\
ours (large-v3) & 1.7 & 3.9 & 5.9 & 7.7 & 10.9 & 13.6 & 16.3 & 100 & 100 & 79 & 59 & 31 & 23 & 2 \\
ours (large-v3), + shared lines & 1.7 & 3.8 & 5.5 & 7.6 & 10.7 & 13.5 & 15.8 & 100 & 100 & 86 & 64 & 38 & 22 & 8 \\
ours (large-v3), + AMI/VoxConverse train & 1.7 & 3.6 & 6.0 & 7.9 & 11.3 & 14.2 & 16.1 & 100 & 100 & 80 & 62 & 36 & 26 & 8 \\
ours (large-v3), relabelled calls & 1.8 & 3.6 & 6.1 & 9.2 & 11.1 & 14.4 & 16.7 & 100 & 98 & 79 & 55 & 34 & 24 & 4 \\
ours (large-v3), merged, version 1 & 2.0 & 4.7 & 6.5 & 8.8 & 12.1 & 14.3 & 16.7 & 100 & 98 & 75 & 54 & 32 & 24 & 6 \\
ours (large-v3), merged, relabelled at half & 1.9 & 4.5 & 6.1 & 9.2 & 11.9 & 13.9 & 16.2 & 100 & 98 & 78 & 54 & 37 & 25 & 4 \\
Nemotron-3-Diarization, fine-tuned on our data & 6.2 & 5.4 & 10.7 & 12.8 & 20.3 & 29.3 & 38.6 & 85 & 98 & 64 & 40 & 0 & 0 & 0 \\
\bottomrule
\end{tabular}
\end{adjustbox}
\end{table}

\begin{figure}[H]
\centering
\includegraphics[width=0.85\linewidth]{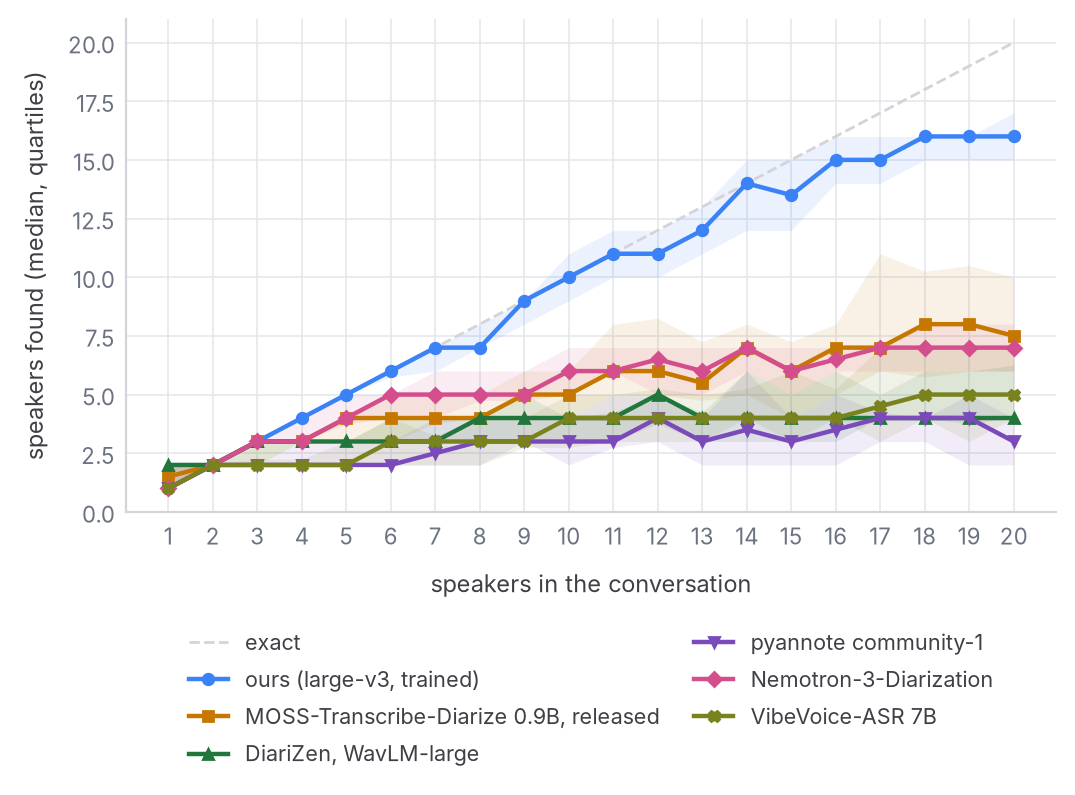}
\caption{The number of speakers each system finds against the number in the conversation: the median over 40 conversations, with the band between the quartiles.}
\label{fig:spkcount}
\end{figure}

The speaker counts agree (Figure~\ref{fig:spkcount}). DiariZen and pyannote stop adding speakers past four voices. Our model tracks the true count to about twelve and piles up at sixteen, the most it heard in training. \val{cap/synth/ours/beyond-at16} of the \val{cap/synth/ours/beyond-n} conversations with 17 to 20 speakers come out with exactly sixteen. The format sets no limit. The training conversations do.

\subsection{What the telephone costs}

\label{sec:resrobust}

\begin{figure}[H]
\centering
\includegraphics[width=0.85\linewidth]{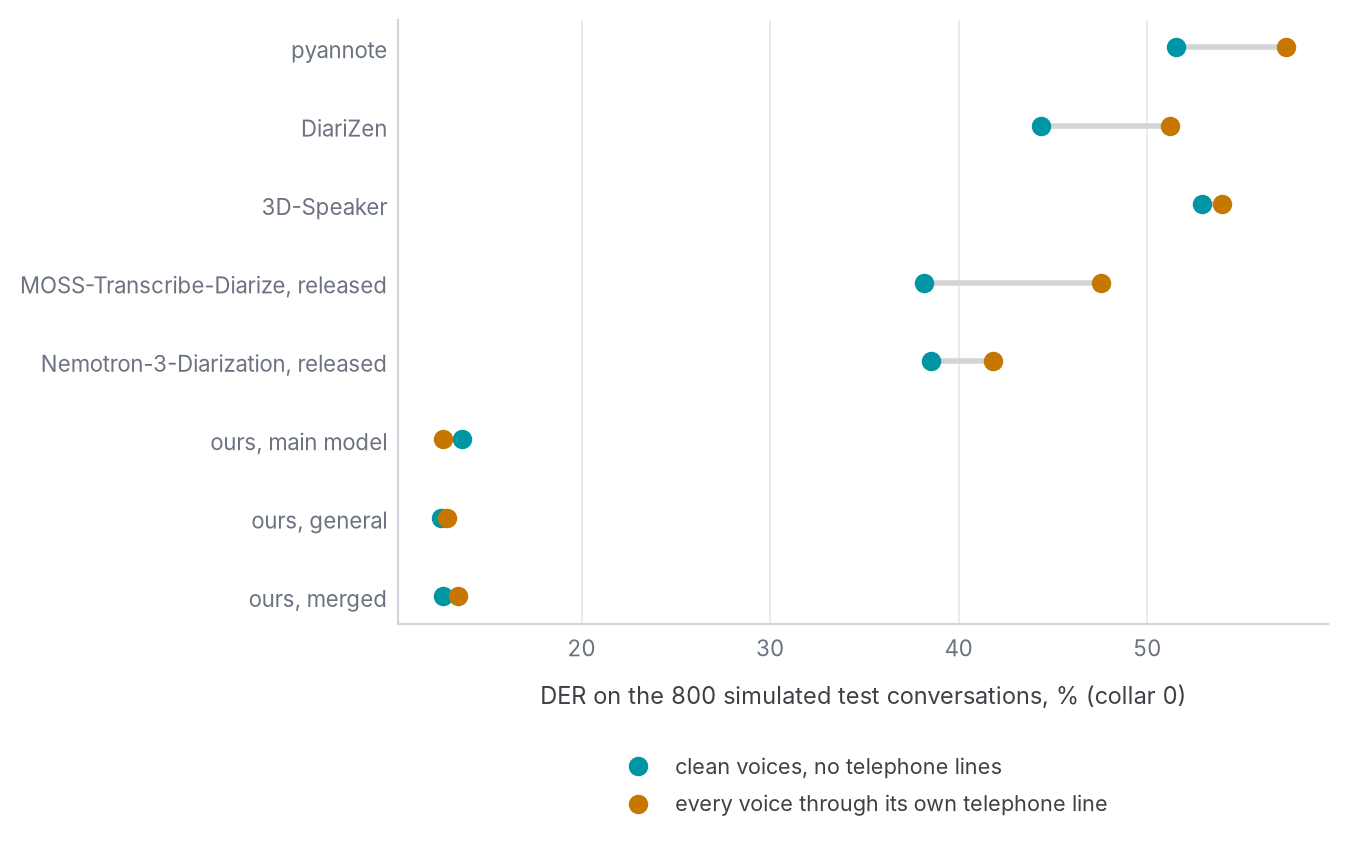}
\caption{The simulated test conversations with and without telephone lines: each system's DER on both renderings.}
\label{fig:robust}
\end{figure}

Figure~\ref{fig:robust} scores the 800 test conversations rendered twice, with a telephone line per voice and with none. Every baseline pays for the telephone. Our model does better with the lines, \val{rob/ours/tel}\% against \val{rob/ours/clean}\%. Each line has its own band, codec and noise, so the line alone tells the voices apart, and our model has learnt to use it. On real calls the cue is usually right. It fails when several people share a handset.

\section{What made the difference}

\label{sec:analysis}

\subsection{Voices on one channel}

\label{sec:reschannel}

\begin{figure}[H]
\centering
\includegraphics[width=0.85\linewidth]{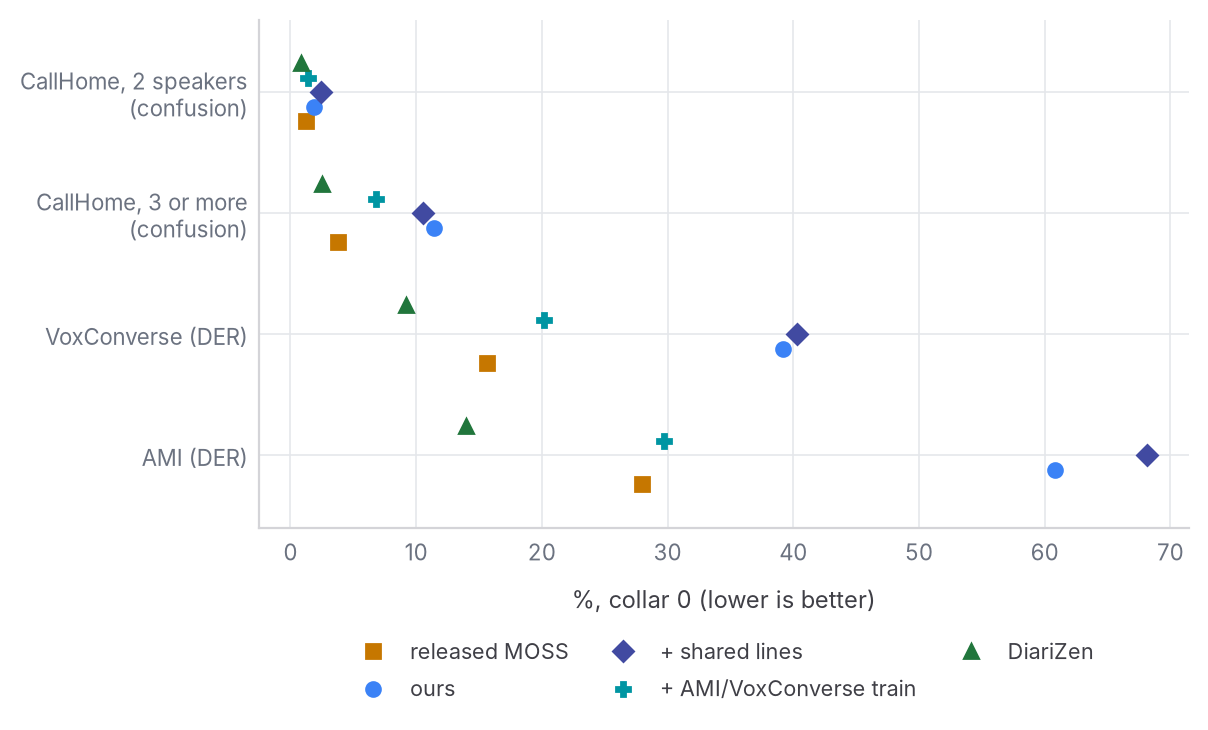}
\caption{Speaker confusion on CallHome calls with two speakers and with three or more, where a third voice shares a handset (five languages pooled), and DER on VoxConverse and AMI, where every speaker shares the channel. The two remedies each add 5{,}000 steps to our main model.}
\label{fig:channel}
\end{figure}

Figure~\ref{fig:channel} puts the failures side by side. Where each speaker has a line of their own, our main model is as good as the released one. Where speakers share a channel it is far behind. Our fine-tuning took that ability away, because every real voice in our training data has its own channel.

We tried two remedies. Simulated voices on a shared line change nothing on real speech: studio voices on one line still differ in microphone, room and style. Real shared-channel speech as a quarter of the audio recovers most of the loss. Confusion on CallHome calls with three or more speakers falls from \val{ch/ours/conf3}\% to \val{ch/ours2d/conf3}\%, and the hand-marked calls do not move.

\subsection{Data, budget and what trains}

\label{sec:resablation}

\begin{figure}[H]
\centering
\includegraphics[width=0.85\linewidth]{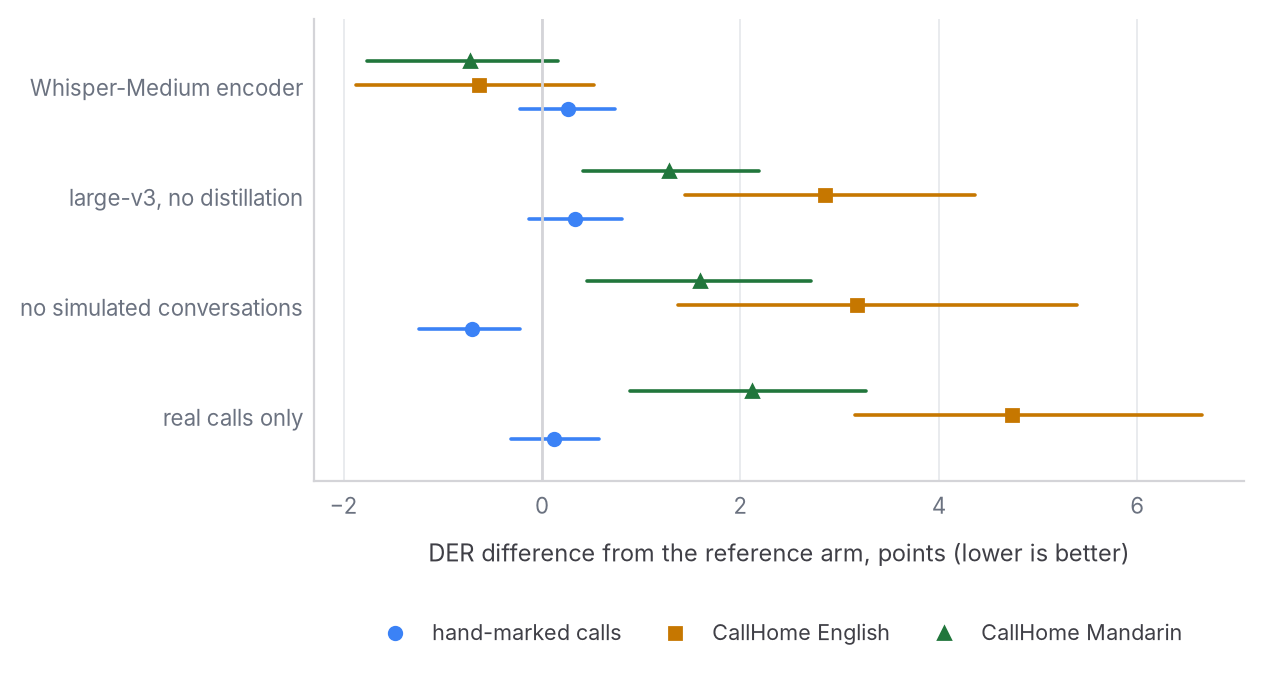}
\caption{Each ablation against the reference arm on the real calls: the difference in DER (collar 0) and its paired bootstrap 95\% interval.}
\label{fig:ablation}
\end{figure}

Table~\ref{tab:ablation} changes one thing at a time against a reference arm, the main recipe at a tenth of its audio. Figure~\ref{fig:ablation} shows the differences on the real calls.

\begin{table}[H]
\centering
\caption{One change at a time against the reference recipe. Every arm trains on a tenth of the main run's audio, from the same starting point except the encoder arms. DER at collar 0; $^{*}$: the paired bootstrap interval of the difference from the reference arm excludes zero. \emph{3+ spk.}: simulated conversations with three speakers or more.}
\label{tab:ablation}
\footnotesize
\begin{adjustbox}{max width=\linewidth}
\begin{tabular}{lrrrrr}
\toprule
\schead \scth{arm} & \scth{hand-marked} & \scth{CallHome eng} & \scth{CallHome zho} & \scth{simulated} & \scth{3+ spk.} \\
\midrule
reference: large-v3, distilled, all three sources & 9.73 & 15.52 & 21.09 & 17.30 & 15.68 \\
Whisper-Medium encoder (the released model's) & 9.99 & 14.89 & 20.36 & 14.94$^{*}$ & 13.60 \\
large-v3, new adaptor without distillation & 10.06 & 18.37$^{*}$ & 22.37$^{*}$ & 22.48$^{*}$ & 20.25 \\
no simulated conversations & 9.02$^{*}$ & 18.70$^{*}$ & 22.68$^{*}$ & 64.10$^{*}$ & 60.13 \\
real calls only & 9.84 & 20.26$^{*}$ & 23.20$^{*}$ & 64.87$^{*}$ & 61.09 \\
\bottomrule
\end{tabular}
\end{adjustbox}
\end{table}

\textbf{Distillation pays.} Without it the model is worse on every public set.

\begin{figure}[H]
\centering
\includegraphics[width=0.85\linewidth]{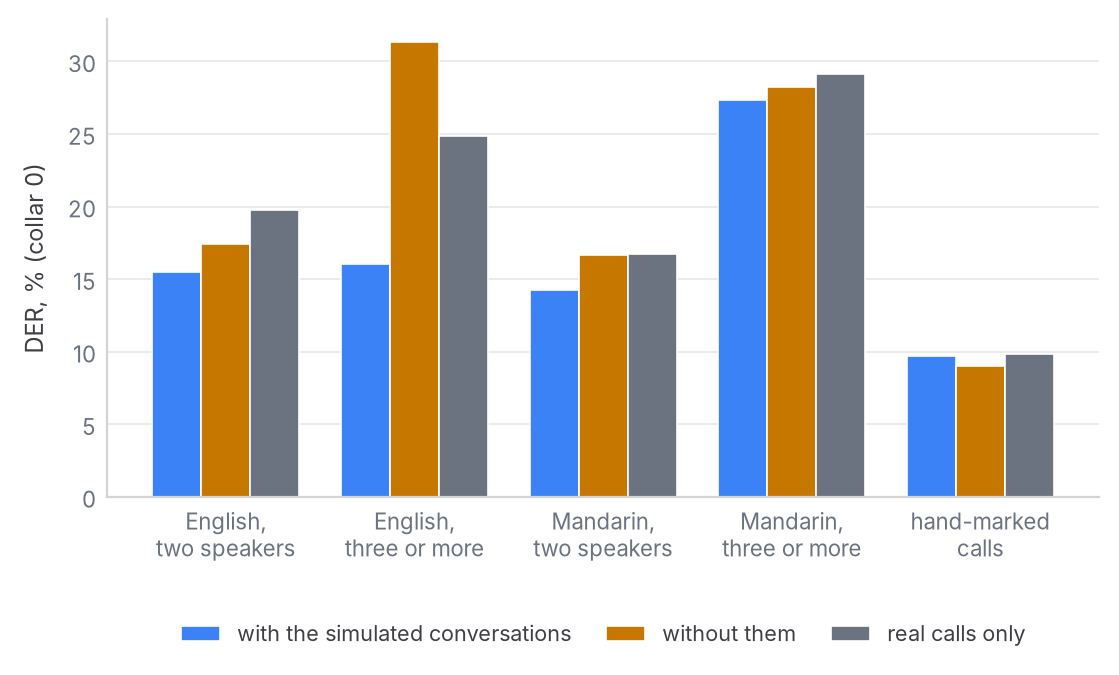}
\caption{CallHome calls split by the number of speakers, and the hand-marked calls, for the reference arm, the same arm without the simulated conversations, and real calls alone (DER, collar 0).}
\label{fig:simablation}
\end{figure}

\textbf{The simulated conversations pay on real calls.} The arm without them hears the same amount of audio (Figure~\ref{fig:simablation}). On the simulated test it goes from \val{r/synth/abl_ref/der}\% to \val{r/synth/abl_nosynth/der}\%: it cannot count past two. CallHome English is worse by \val{bs/callhome_eng/abl_nosynth-abl_ref/c0/diff} points (\val{bs/callhome_eng/abl_nosynth-abl_ref/c0/lo} to \val{bs/callhome_eng/abl_nosynth-abl_ref/c0/hi}) and Mandarin by \val{bs/callhome_zho/abl_nosynth-abl_ref/c0/diff}. Only the short two-party hand-marked calls do better without them, by \val{bs/gold58/abl_nosynth-abl_ref/c0/absdiff} points.

\begin{figure}[H]
\centering
\includegraphics[width=0.85\linewidth]{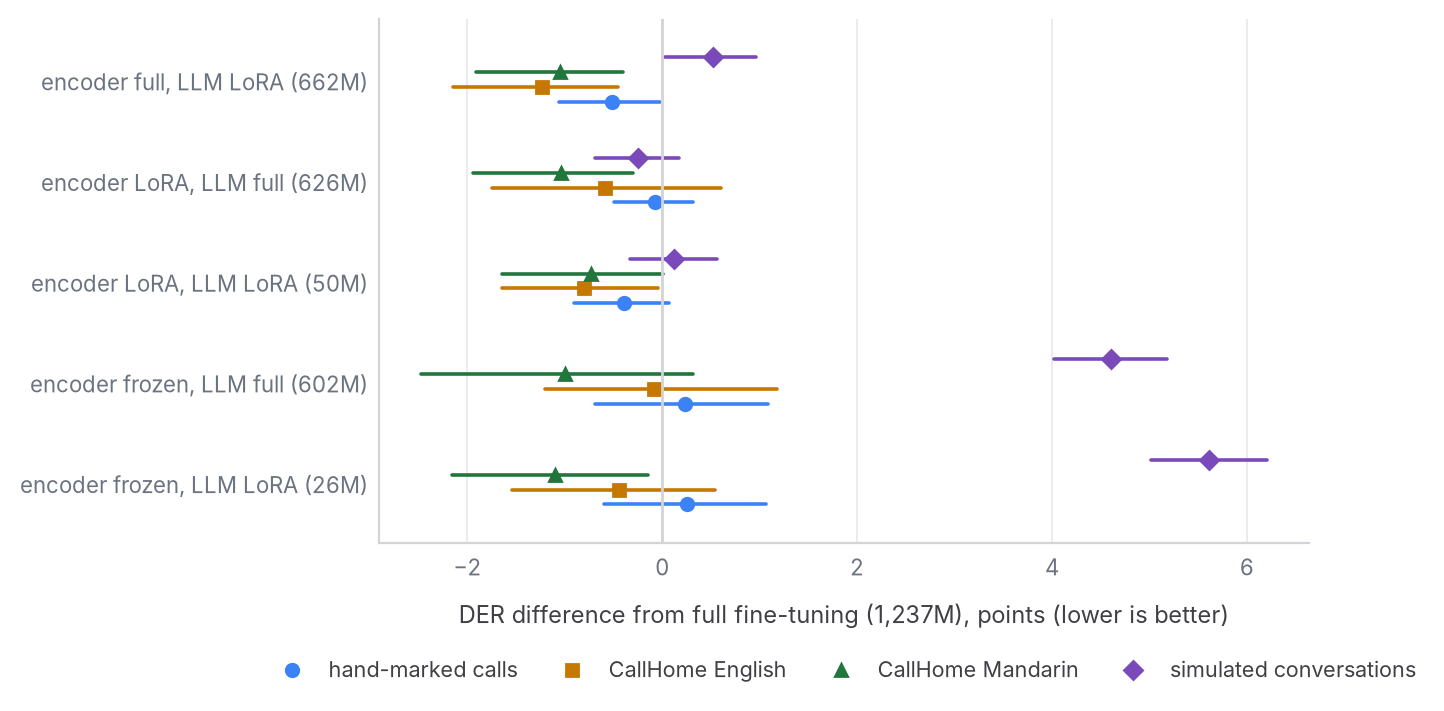}
\caption{What trains: each arm against full fine-tuning, DER difference with its 95\% interval, trainable parameters in brackets. LoRA has rank 32. The adaptor always trains in full.}
\label{fig:sweep}
\end{figure}

\textbf{The encoder carries the task.} Figure~\ref{fig:sweep} varies what trains. LoRA \citep{hu2022lora} on the language model is never worse on the real calls. A frozen encoder costs \val{bs/synth/abl_ez_lf-abl_ref/c0/absdiff} to \val{bs/synth/abl_ez_ll-abl_ref/c0/absdiff} points on the simulated conversations. At this budget Whisper-Medium is level with large-v3 on the real calls.

\begin{figure}[H]
\centering
\includegraphics[width=0.8\linewidth]{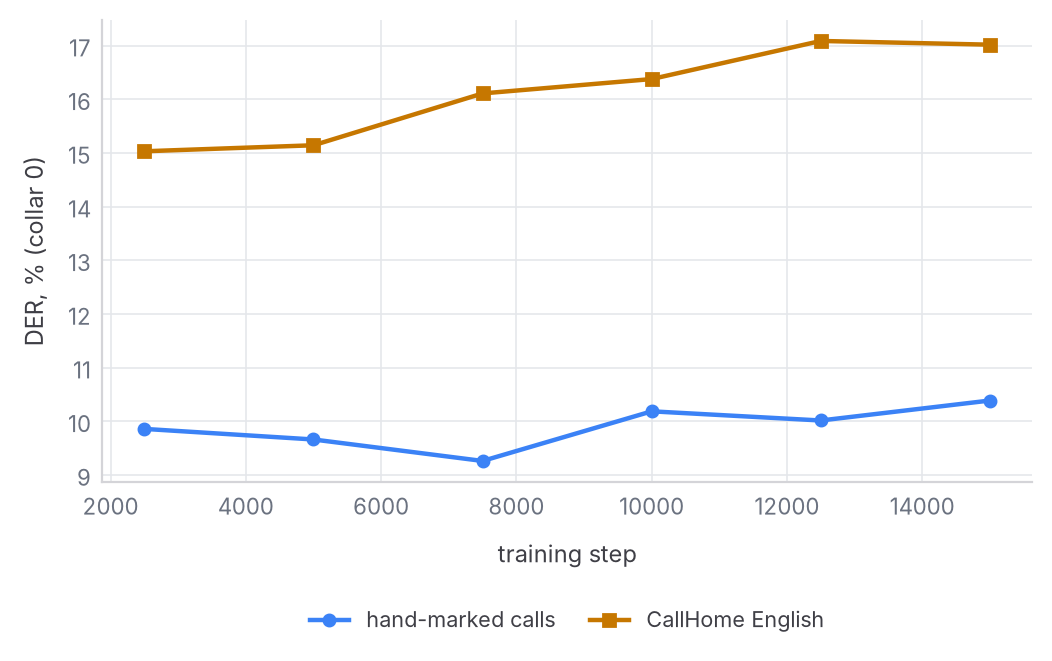}
\caption{DER of the main run's checkpoints, every 2{,}500 steps, on the hand-marked calls and on CallHome English.}
\label{fig:progress}
\end{figure}

\textbf{Training longer does not help real calls.}\label{sec:resprogress} The main run's checkpoints are level on the hand-marked calls from step 2{,}500 on, and CallHome English grows worse, from \val{r/callhome_eng/main_step2500/der}\% to \val{r/callhome_eng/ours/der}\% (Figure~\ref{fig:progress}). Longer training fits our labels' turn convention more closely. What it buys is the simulated conversations.

\textbf{The final recipe.}\label{sec:resfinal} These point to one recipe: shared-channel speech in the mix from the start, LoRA on the language model, the encoder trained in full. We train it on large-v3 and on Whisper-Medium, and large-v3 in full, at 40\% of the main run's audio (Table~\ref{tab:final}). No arm beats the general model everywhere. The two encoders split CallHome.

\begin{table}[H]
\centering
\caption{The final recipe (real speech that shares a channel in the mix from the start, the encoder trained in full, 40\% of the main run's audio) against the released general model (the main model and its AMI/VoxConverse stage, 1{,}237M parameters trained). \emph{LoRA}: on the language model (662M trained with large-v3, 331M with Medium); \emph{full}: every parameter. DER at collar 0 on the hand-marked calls, CallHome, AMI, VoxConverse and the simulated conversations; $^{*}$: the paired bootstrap interval of the difference from the released model excludes zero. \emph{AMI fail}: meetings, of 16, whose single-pass decode hit the token budget or ran its timestamps past the end of the audio.}
\label{tab:final}
\footnotesize
\begin{adjustbox}{max width=\linewidth}
\begin{tabular}{lrrrrrrrrrr}
\toprule
\schead \scth{model} & \scth{calls} & \scth{eng} & \scth{zho} & \scth{jpn} & \scth{deu} & \scth{spa} & \scth{AMI} & \scth{Vox.} & \scth{sim.} & \scth{AMI fail} \\
\midrule
released general & 10.59 & 16.11 & 16.51 & 21.23 & 15.13 & 21.97 & 29.72 & 20.20 & 12.89 & 3 \\
large-v3, LoRA & 9.70 & 15.29$^{*}$ & 18.30$^{*}$ & 20.93 & 15.18 & 22.53 & 70.39$^{*}$ & 17.24$^{*}$ & 15.44$^{*}$ & 6 \\
Medium, LoRA & 9.70$^{*}$ & 14.99$^{*}$ & 18.42$^{*}$ & 22.89$^{*}$ & 15.98$^{*}$ & 24.04$^{*}$ & 35.40 & 14.85$^{*}$ & 13.49$^{*}$ & 3 \\
large-v3, full & 9.67$^{*}$ & 15.58 & 18.79$^{*}$ & 21.03 & 15.21 & 23.47$^{*}$ & 51.26$^{*}$ & 22.81 & 14.76$^{*}$ & 3 \\
\bottomrule
\end{tabular}
\end{adjustbox}
\end{table}

\subsection{Better labels}

\label{sec:resfull}

At the main run's budget the final recipe improves the simulated conversations, \val{r/synth/full_v3_lora/der}\% against \val{r/synth/final_v3_lora/der}\%, and nothing on real speech (Table~\ref{tab:full}).

\begin{table}[H]
\centering
\caption{The final recipe (large-v3, encoder in full, LoRA on the language model) at 40\% of the main run's budget and at all of it, and at all of it with two changes: the real calls relabelled by Nemotron-3-Diarization per channel, and the 201 h pool of speech in which voices share a channel (ICSI, NOTSOFAR-1, DiPCo and Simsamu next to AMI and VoxConverse, at the same share of the audio). Below, the released Nemotron-3-Diarization and the same model fine-tuned on that data (at most eight speakers), on the original labels and on the relabelled calls. DER at collar 0; AMI and VoxConverse of the MOSS models with the fallback to windows; bold: the best of each column; $^{*}$: the paired bootstrap interval of the difference from the released general model excludes zero.}
\label{tab:full}
\footnotesize
\begin{adjustbox}{max width=\linewidth}
\begin{tabular}{lrrrrrrrrr}
\toprule
\schead \scth{model} & \scth{calls} & \scth{eng} & \scth{zho} & \scth{jpn} & \scth{deu} & \scth{spa} & \scth{AMI} & \scth{Vox.} & \scth{sim.} \\
\midrule
released general model & 10.59 & 16.11 & 16.51 & 21.23 & 15.13 & 21.97 & 28.72 & 20.13 & \textbf{12.89} \\
final recipe, 40\% of the main run's audio & 9.70 & 15.29$^{*}$ & 18.30$^{*}$ & 20.93 & 15.18 & 22.53 & 27.41 & 17.24 & 15.44$^{*}$ \\
final recipe, the main run's full budget & 9.86$^{*}$ & 15.61 & 18.07$^{*}$ & 21.84 & 15.14 & 22.01 & 27.62 & 17.96 & 14.12$^{*}$ \\
the same, calls relabelled, the 201 h pool & 9.02$^{*}$ & 15.30 & 14.48$^{*}$ & 17.33$^{*}$ & 14.83 & 20.20$^{*}$ & 24.43 & 19.39 & 13.26 \\
Nemotron-3-Diarization, released & 9.91 & \textbf{11.69}$^{*}$ & \textbf{11.80}$^{*}$ & \textbf{13.99}$^{*}$ & \textbf{11.16}$^{*}$ & \textbf{15.24}$^{*}$ & 27.66 & \textbf{8.23} & 41.84$^{*}$ \\
Nemotron-3-Diarization, fine-tuned, original labels & 9.93 & 14.14$^{*}$ & 15.58 & 25.86$^{*}$ & 16.74$^{*}$ & 23.79$^{*}$ & 13.55 & 9.39 & 28.34$^{*}$ \\
Nemotron-3-Diarization, fine-tuned on our data & \textbf{8.38}$^{*}$ & 12.74$^{*}$ & 14.03$^{*}$ & 17.54$^{*}$ & 14.06$^{*}$ & 21.01 & \textbf{13.05} & 9.16 & 27.34$^{*}$ \\
\bottomrule
\end{tabular}
\end{adjustbox}
\end{table}

\begin{figure}[H]
\centering
\includegraphics[width=0.85\linewidth]{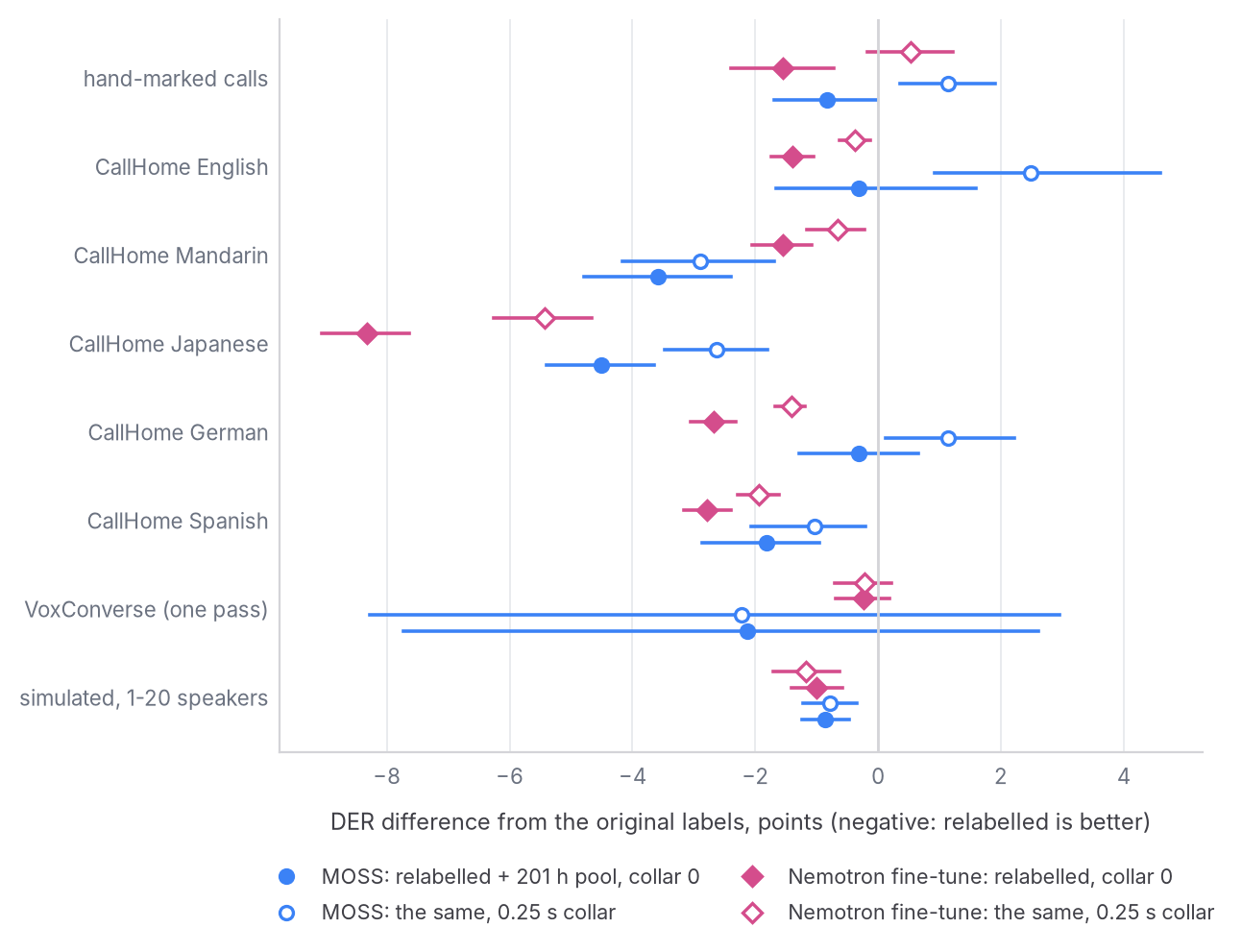}
\caption{The relabelled calls against the original labels, DER difference with its 95\% interval at collar 0 (filled) and with a 0.25 s collar (open). Our model also gets the larger pool. For the Nemotron fine-tune only the labels change.}
\label{fig:labelcollar}
\end{figure}

A second run at that budget uses the calls relabelled with Nemotron-3-Diarization and the larger shared-channel pool. At collar 0 it is better nearly everywhere: \val{r/gold58/full_v3_lora_nemo/der}\% on the hand-marked calls against \val{r/gold58/full_v3_lora/der}\% (\val{bs/gold58/full_v3_lora_nemo-full_v3_lora/c0/lo} to \val{bs/gold58/full_v3_lora_nemo-full_v3_lora/c0/hi} points). Most of the gain is less missed speech, as the new labels hold more, shorter turns. With the collar the order turns, just as it does for the labels themselves (Figure~\ref{fig:labelcollar}). A label's convention passes into the model.

\subsection{The same data on another model}

\label{sec:resnemoft}

How much of the result is the data, and how much the model that writes turns as text? We fine-tuned Nemotron-3-Diarization on the relabelled run's mix with NVIDIA's own second-stage recipe \citep{medennikov2025streaming}, 4{,}000 steps from the released checkpoint. Windows with more than eight speakers, its limit, are left out. A control repeats the run on the original labels.

\begin{figure}[H]
\centering
\includegraphics[width=0.85\linewidth]{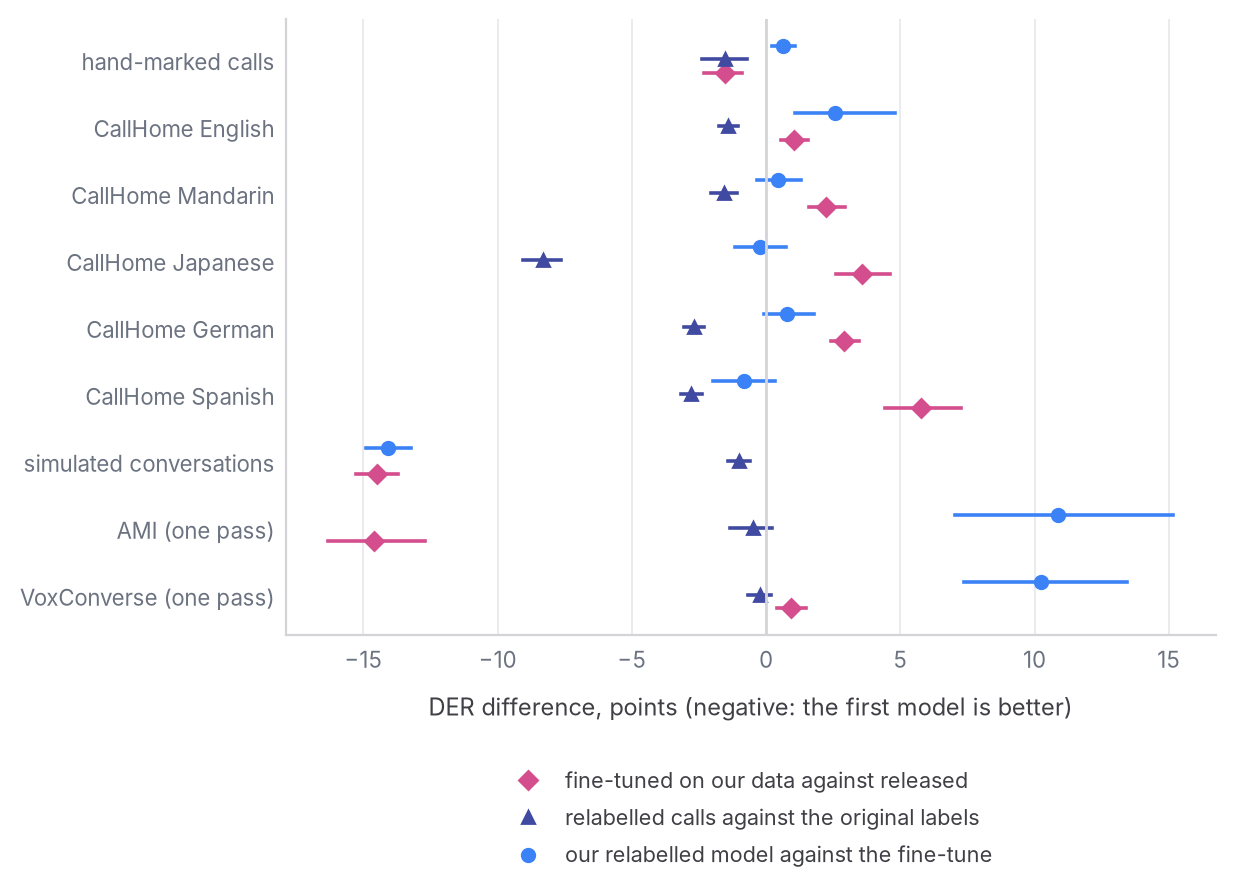}
\caption{Nemotron-3-Diarization fine-tuned on our data against the released model and against the same fine-tune on the original labels, and our relabelled model against the fine-tune: DER difference (collar 0) with its 95\% interval.}
\label{fig:nemoft}
\end{figure}

Our data take it from \val{r/gold58/nemotron3/der}\% to \val{r/gold58/nemotron3_ft/der}\% on the hand-marked calls (\val{bs/gold58/nemotron3_ft-nemotron3/c0/lo} to \val{bs/gold58/nemotron3_ft-nemotron3/c0/hi} points) and from \val{r/ami_sdm/nemotron3/der}\% to \val{r/ami_sdm/nemotron3_ft/der}\% on AMI (Figure~\ref{fig:nemoft}). It loses ground on CallHome and VoxConverse, which its released training saw or may have seen.

On the same data the frame-level model is the better diarizer of real speech at collar 0. Ours keeps the many-speaker conversations and the collar on the calls. Most of what separates systems on telephone calls is the data, and it transfers to an architecture it was not built for.

\subsection{Merging checkpoints}

\label{sec:resmerge}

All our large-v3 models start from the distilled model, so their weights can be averaged with no further training \citep{wortsman2022soups}. Table~\ref{tab:merge} compares uniform averages with TIES-merging \citep{yadav2023ties} and WiSE-FT \citep{wortsman2022robust}.

\begin{table}[H]
\centering
\caption{Weight-space merges of our large-v3 checkpoints, all fine-tuned from the distilled model: uniform averages (model soups), TIES-merging of their changes from the distilled model, and the distilled model moved part of the way to one fine-tuned checkpoint (WiSE-FT). DER at collar 0; AMI and VoxConverse with the fallback to windows; bold: the best of each column; $^{*}$: the paired bootstrap interval of the difference from the released general model excludes zero.}
\label{tab:merge}
\footnotesize
\begin{adjustbox}{max width=\linewidth}
\begin{tabular}{lrrrrrrrrr}
\toprule
\schead \scth{model} & \scth{calls} & \scth{eng} & \scth{zho} & \scth{jpn} & \scth{deu} & \scth{spa} & \scth{AMI} & \scth{Vox.} & \scth{sim.} \\
\midrule
released general model & 10.59 & 16.11 & 16.51 & 21.23 & 15.13 & 21.97 & 28.72 & 20.13 & \textbf{12.89} \\
final recipe, LoRA, seed 0 & 9.70 & 15.29$^{*}$ & 18.30$^{*}$ & 20.93 & 15.18 & 22.53 & 27.41 & 17.24 & 15.44$^{*}$ \\
final recipe, LoRA, seed 1 & 9.49 & 15.08 & 18.14 & 20.94 & 15.07 & 22.12 & 27.29 & 16.88 & 15.40 \\
final recipe, full & 9.67$^{*}$ & 15.58 & 18.79$^{*}$ & 21.03 & 15.21 & 23.47$^{*}$ & 36.59 & 18.70 & 14.76$^{*}$ \\
\midrule
average: the two LoRA seeds & 9.46$^{*}$ & 15.30$^{*}$ & 17.46 & 20.54 & 15.54 & 21.87 & 24.75 & 16.08 & 14.76$^{*}$ \\
average: general and LoRA & 10.10 & 14.97$^{*}$ & 16.39 & 19.59$^{*}$ & 14.68 & 21.31 & 27.81 & 17.31 & 13.28$^{*}$ \\
average: all four & 9.48$^{*}$ & 14.98$^{*}$ & 16.50 & 19.88$^{*}$ & 14.99 & 21.54 & 23.38 & 16.42 & 13.70$^{*}$ \\
TIES: all four & 11.44$^{*}$ & 16.37 & 19.57$^{*}$ & 21.26 & 16.71$^{*}$ & 23.81$^{*}$ & 39.49 & 21.17 & 15.64$^{*}$ \\
general, 75\% of its change & 9.52$^{*}$ & 15.58 & 15.03$^{*}$ & 22.18$^{*}$ & 15.84 & 21.80 & 30.64 & 17.73 & 13.86$^{*}$ \\
general, 50\% of its change & 12.79 & 18.08$^{*}$ & 16.16 & 30.80$^{*}$ & 23.28$^{*}$ & 24.79$^{*}$ & 38.74 & 26.96 & 31.64$^{*}$ \\
LoRA seed 0, 50\% of its change & 10.56 & 24.04$^{*}$ & 20.64$^{*}$ & 50.49$^{*}$ & 37.93$^{*}$ & 36.79$^{*}$ & 34.43 & 21.45 & 39.91$^{*}$ \\
\midrule
relabelled calls, full budget & 9.02$^{*}$ & 15.30 & 14.48$^{*}$ & \textbf{17.33}$^{*}$ & 14.83 & \textbf{20.20}$^{*}$ & 24.43 & 19.39 & 13.26 \\
average: all four and the relabelled model & 8.74$^{*}$ & 14.42$^{*}$ & 15.40$^{*}$ & 18.61$^{*}$ & 14.47 & 21.24 & \textbf{20.46} & \textbf{15.65} & 13.45$^{*}$ \\
average: the four-way average and the relabelled model & \textbf{8.24}$^{*}$ & \textbf{13.85}$^{*}$ & \textbf{13.64}$^{*}$ & 17.77$^{*}$ & \textbf{14.07}$^{*}$ & 20.71$^{*}$ & 22.07 & 15.67 & 13.15 \\
\bottomrule
\end{tabular}
\end{adjustbox}
\end{table}

\begin{figure}[H]
\centering
\includegraphics[width=0.85\linewidth]{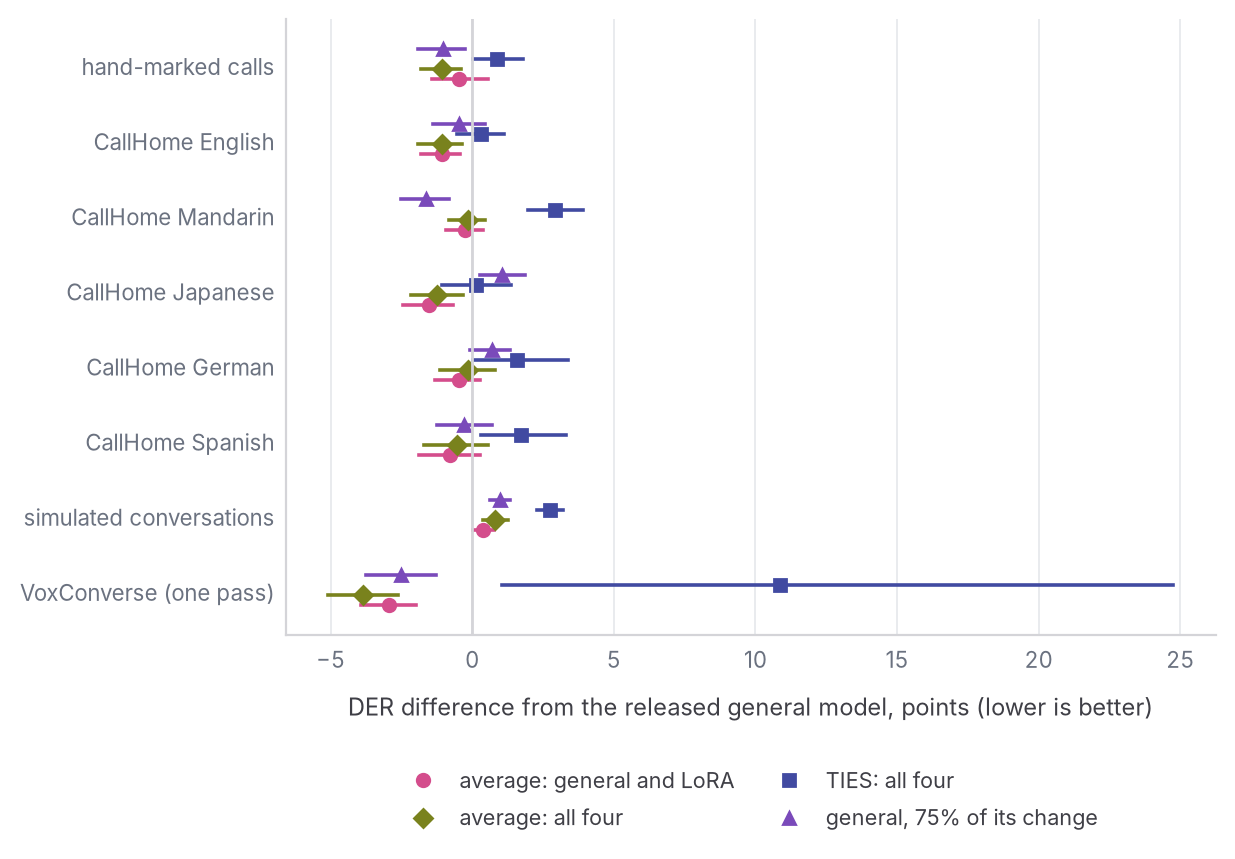}
\caption{Merged models against the general model: DER difference (collar 0) with its 95\% interval, per test set.}
\label{fig:merge}
\end{figure}

Uniform averages help (Figure~\ref{fig:merge}). TIES is worse than its ingredients everywhere, and moving a model back towards the distilled start costs more than it gains.

\begin{figure}[H]
\centering
\includegraphics[width=0.85\linewidth]{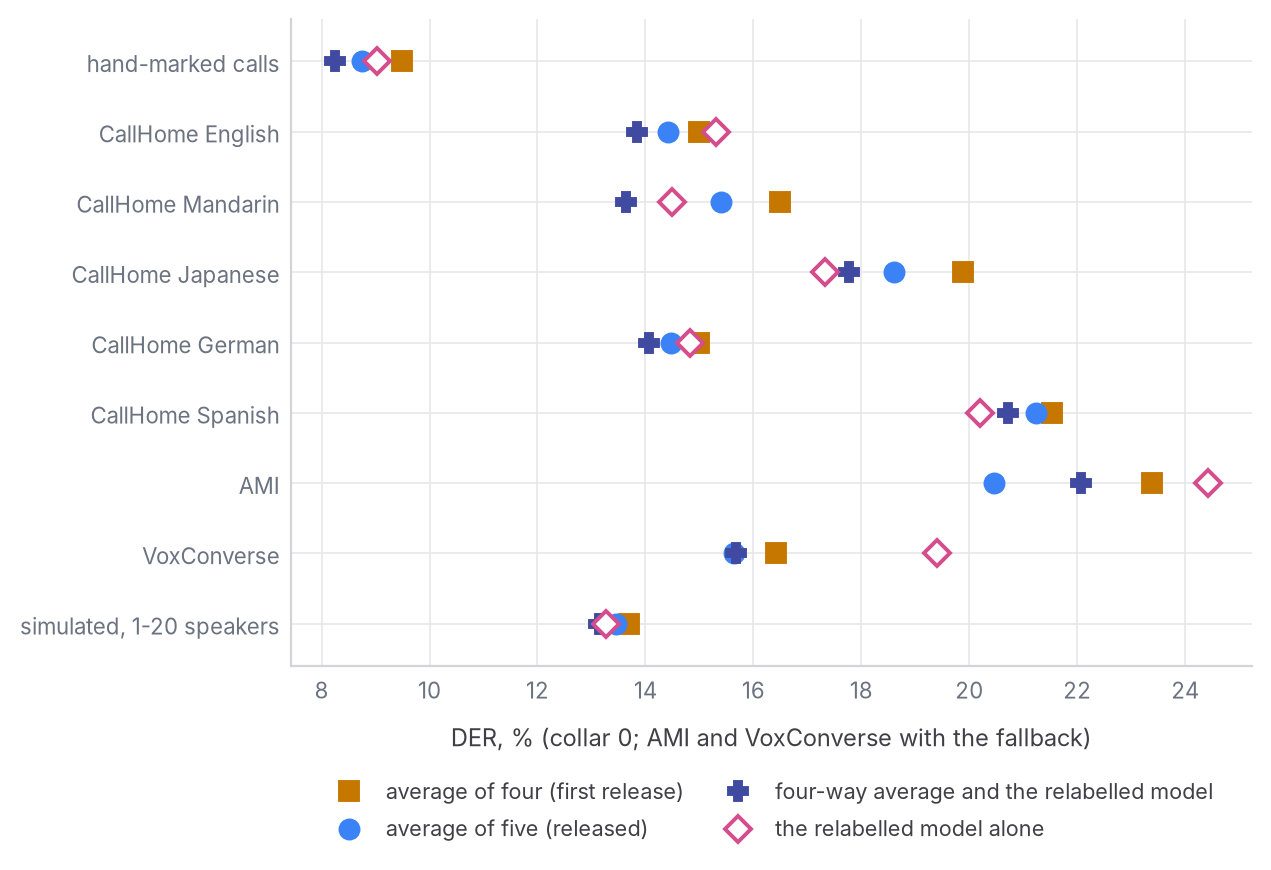}
\caption{The first and the released merge, the half-weight average, and the relabelled model alone, on every test set (DER, collar 0). AMI and VoxConverse with the fallback.}
\label{fig:mergelater}
\end{figure}

Adding the relabelled model helps again (Figure~\ref{fig:mergelater}). The average of all five beats the four-way average on every set at both collars. It has \val{r/ami_sdm/merge_soup5_hyb/der}\% on AMI, the best MOSS-format result there, and is version 1 of the merged model we release. Giving the relabelled model half the weight reaches \val{r/gold58/merge_soup_d/der}\% on the hand-marked calls and gives back a little with the collar.

\subsection{A voted label}

\label{sec:resvote}

The two labels fail in different places. The original label has clean boundaries and misses short turns. The Nemotron label finds the short turns but sets its boundaries off by a constant, so it wins at collar 0 and loses with the collar. We add a third opinion: our own merged model, run on each channel alone. A channel holds one speaker, so this is a far easier question than the one the model is trained for. A frame is then speech where the energy detector fires and at least two of Silero, Nemotron-3-Diarization and our model agree.

The vote scores \val{lab/vote/der}\% on the hand-marked clips, and \val{lab/vote/c025}\% with the collar (Table~\ref{tab:labels}). That is better than the original label (\val{lab/used/der}\% and \val{lab/used/c025}\%) and the Nemotron label (\val{lab/nemo/der}\% and \val{lab/nemo/c025}\%) at both collars. Our model alone, per channel, has \val{lab/moss/der}\% and \val{lab/moss/c025}\%.

Section~\ref{sec:round2} labels every call with the vote and trains on it.

\subsection{A larger language model}

\label{sec:resllm}

Qwen3-1.7B shares the 0.6B model's tokenizer and has three times the parameters. We put it behind the distilled encoder with a new adaptor, \val{model/q17/params} parameters in all, and train it with the final recipe on the same batches as the 0.6B arm (Section~\ref{app:q17}).

\begin{figure}[H]
\centering
\includegraphics[width=0.85\linewidth]{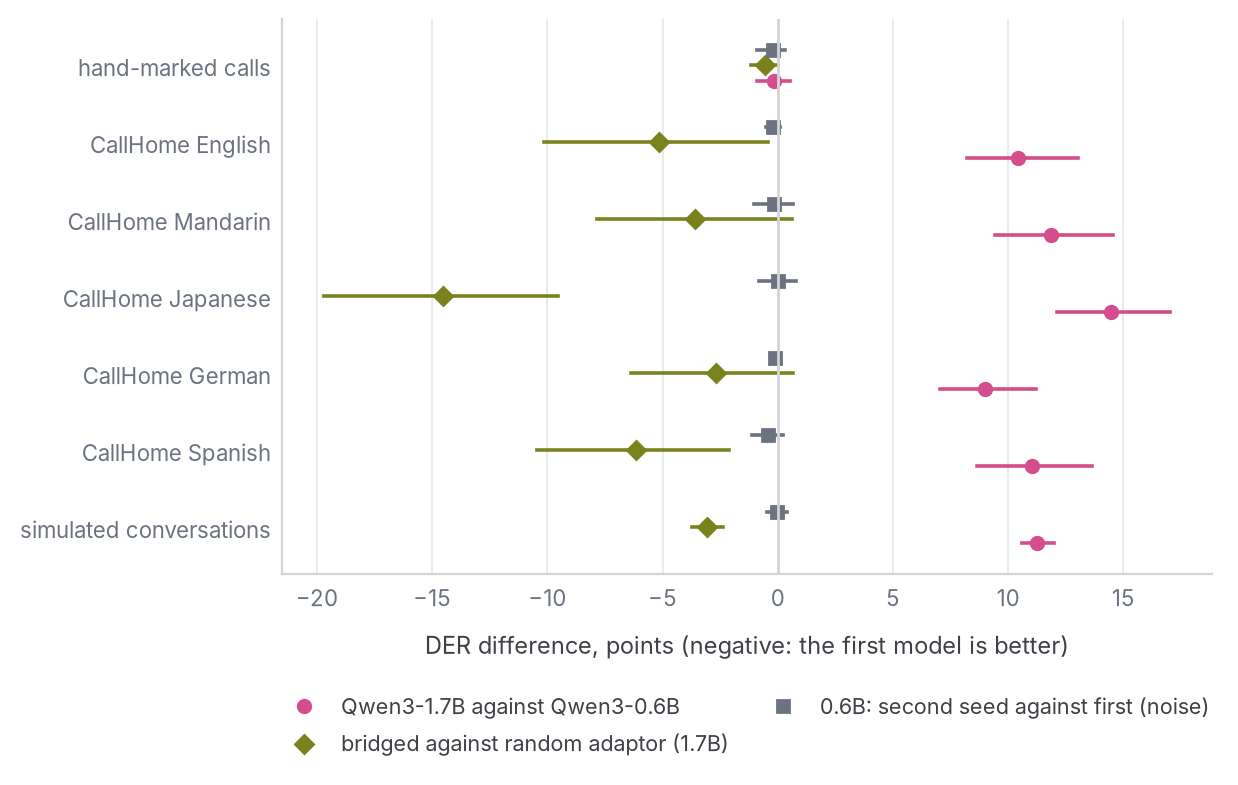}
\caption{The 1.7B language model against the 0.6B one, a bridged adaptor against a random one, and the 0.6B arm's second seed against its first: DER difference (collar 0) with its 95\% interval. The seed pair is the yardstick for noise between runs.}
\label{fig:qwen17}
\end{figure}

It is not better (Figure~\ref{fig:qwen17}). It is level on the hand-marked calls and worse elsewhere, by \val{q17/ch/lo} to \val{q17/ch/hi} points on CallHome. The 0.6B model starts with the released model's diarization training. The 1.7B model has to learn that from our steps alone, and each of its steps takes \val{q17/sps/q17_lora} s against \val{q17/sps/final_v3_lora} s.

\textbf{Noise between runs.}\label{sec:resseed} A second seed of the final recipe differs from the first by at most \val{seed/tel_max} points on the telephone sets, none of it significant. On AMI in one pass the seeds differ by \val{bs/ami_sdm/final_v3_lora_s1-final_v3_lora/c0/absdiff} points, because their decodes fail on different meetings. In windows they are \val{seed/ami_sdm_win/absdiff} points apart.

\textbf{Trimming turns to speech does not work.}\label{sec:restrim} Much of our false alarm on CallHome sits in short pauses. We tried cutting each predicted turn down to Silero's speech, over \val{trim/eng/grid-n} settings. Every setting adds more missed speech than it removes false alarm (Section~\ref{app:trim}). The convention has to change in the training labels.

\section{The final systems}

\label{sec:finalcmp}

\begin{figure}[H]
\centering
\includegraphics[width=0.85\linewidth]{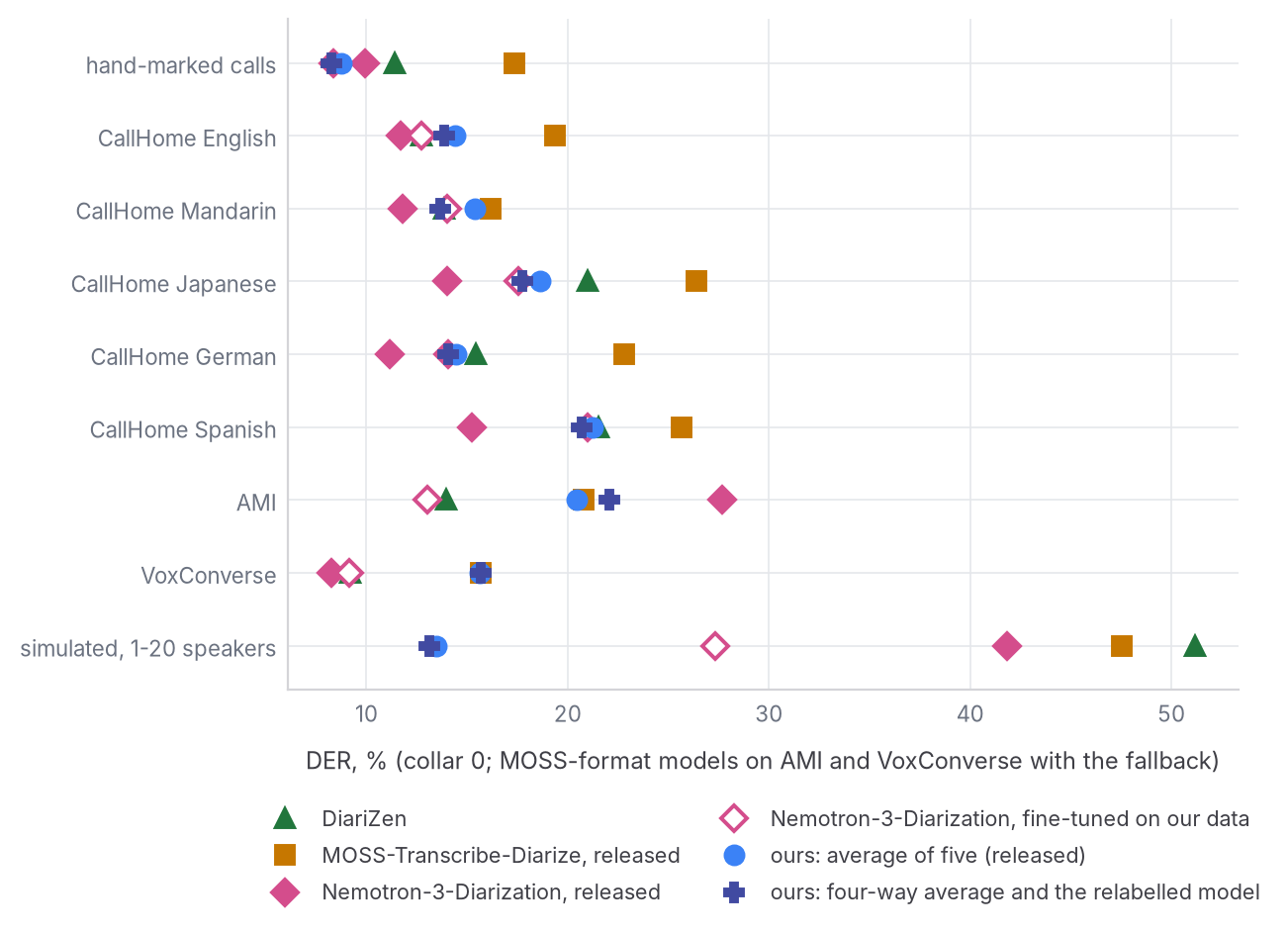}
\caption{The final systems on every test set (DER, collar 0). The MOSS-format models decode AMI and VoxConverse with the fallback to windows.}
\label{fig:finalcmp}
\end{figure}

Table~\ref{tab:finalcmp} and Figure~\ref{fig:finalcmp} set our merged models against every baseline and against Nemotron-3-Diarization fine-tuned on our data.

\begin{table}[H]
\centering
\caption{The final systems: our two best averages (Section~\ref{sec:resmerge}) against every baseline and Nemotron-3-Diarization fine-tuned on our data. DER (\%) at collar 0, and with a 0.25 s collar on the hand-marked calls; AMI and VoxConverse of the MOSS-format models with the fallback to windows, every other system as it runs; bold: the best of each column. $^{\dagger}$: trained on VoxConverse's test set and on the CALLHOME conversations of the 2000 NIST evaluation, so its VoxConverse result is not held out and its CallHome results may not be.}
\label{tab:finalcmp}
\footnotesize
\begin{adjustbox}{max width=\linewidth}
\begin{adjustbox}{max width=\linewidth}
\begin{tabular}{lrrrrrrrrrr}
\toprule
\schead \scth{system} & \scth{calls} & \scth{calls, 0.25\,s} & \scth{eng} & \scth{zho} & \scth{jpn} & \scth{deu} & \scth{spa} & \scth{AMI} & \scth{Vox.} & \scth{sim.} \\
\midrule
pyannote community-1 & 25.29 & 18.00 & 19.38 & 20.37 & 29.12 & 20.58 & 27.01 & 19.91 & 11.14 & 57.36 \\
3D-Speaker, CAM++ (Alibaba) & 34.64 & 21.14 & 25.48 & 25.17 & 30.75 & 22.62 & 28.87 & 22.52 & 12.40 & 53.94 \\
DiariZen (WavLM-large, pruned) & 11.38 & 7.44 & 12.74 & 13.86 & 21.01 & 15.42 & 21.54 & 13.98 & 9.19 & 51.19 \\
DiariZen v2 (WavLM-large, pruned) & 12.30 & 8.22 & 12.90 & 14.08 & 21.23 & 15.69 & 21.84 & 13.91 & 9.16 & -- \\
VibeVoice-ASR 7B (Microsoft) & 27.87 & 13.47 & 42.69 & 32.85 & 33.08 & 23.81 & 28.84 & 35.09 & 14.80 & 63.12 \\
Nemotron-3.5-Transcribe 30B (NVIDIA) & 10.23 & 5.94 & \textbf{11.62} & 11.90 & \textbf{13.97} & 11.31 & 15.54 & 27.73 & 8.63 & -- \\
MOSS-Transcribe-Diarize 0.9B, released & 17.35 & 8.48 & 19.38 & 16.15 & 26.38 & 22.81 & 25.68 & 20.81 & 15.67 & 47.56 \\
Nemotron-3-Diarization, released (NVIDIA)$^{\dagger}$ & 9.91 & 5.60 & 11.69 & \textbf{11.80} & 13.99 & \textbf{11.16} & \textbf{15.24} & 27.66 & 8.23 & 41.84 \\
eDIAR (Nemotron-3 slots, e-means)$^{\dagger}$ & 12.58 & 7.71 & 13.30 & 13.84 & 14.92 & 13.12 & 16.85 & 27.15 & \textbf{6.63} & -- \\
Nemotron-3-Diarization, fine-tuned on our data$^{\dagger}$ & 8.38 & 4.58 & 12.74 & 14.03 & 17.54 & 14.06 & 21.01 & \textbf{13.05} & 9.16 & 27.34 \\
\midrule
ours: the average of five (released) & 8.74 & \textbf{3.70} & 14.42 & 15.40 & 18.61 & 14.47 & 21.24 & 20.46 & 15.65 & 13.45 \\
ours: the four-way average and the relabelled model & \textbf{8.24} & 4.00 & 13.85 & 13.64 & 17.77 & 14.07 & 20.71 & 22.07 & 15.67 & \textbf{13.15} \\
\bottomrule
\end{tabular}
\end{adjustbox}
\end{adjustbox}
\end{table}

On the hand-marked calls, the target of this work, our merged models beat every baseline at both collars. Against the released Nemotron-3-Diarization the interval runs from \val{bs/gold58/merge_soup_d-nemotron3/c0/lo} to \val{bs/gold58/merge_soup_d-nemotron3/c0/hi} points. Against the same model fine-tuned on our data they are level (\val{bs/gold58/merge_soup_d-nemotron3_ft/c0/lo} to \val{bs/gold58/merge_soup_d-nemotron3_ft/c0/hi}). On the simulated conversations they have half its error, following voices that eight output channels cannot name. The Nemotron models lead CallHome, VoxConverse and AMI.

\section{A second round}

\label{sec:round2}

Six weeks later we ran the comparison again. Three things changed: the newer baselines of Section~\ref{sec:setup}, the voted label on every call, and half of CallHome in training.

\textbf{The voted label on every call.} Our merged model decoded both channels of \val{vote/calls} calls, cut at pauses into \val{vote/pieces} pieces of at most 30 s. The vote keeps \val{vote/speech} hours of speech where the original label kept \val{vote/speech-old}. More of it is double-talk, \val{vote/overlap}\% against \val{vote/overlap-old}\%. The simulator's call legs are cut again from the voted labels, and its conversations rendered again.

\textbf{Half of CallHome.} Our CallHome gap is a matter of convention (Section~\ref{sec:rescallhome}), and no post-processing closed it. So we let the model hear the convention. Each language is split in two by a hash of the recording's name. The adaptation half, \val{ch2/a/n} recordings and \val{ch2/a/h} hours, joins training. The test half, \val{ch2/b/n} recordings and \val{ch2/b/h} hours, stays out, and every system is scored on it again.

\begin{figure}[H]
\centering
\includegraphics[width=0.85\linewidth]{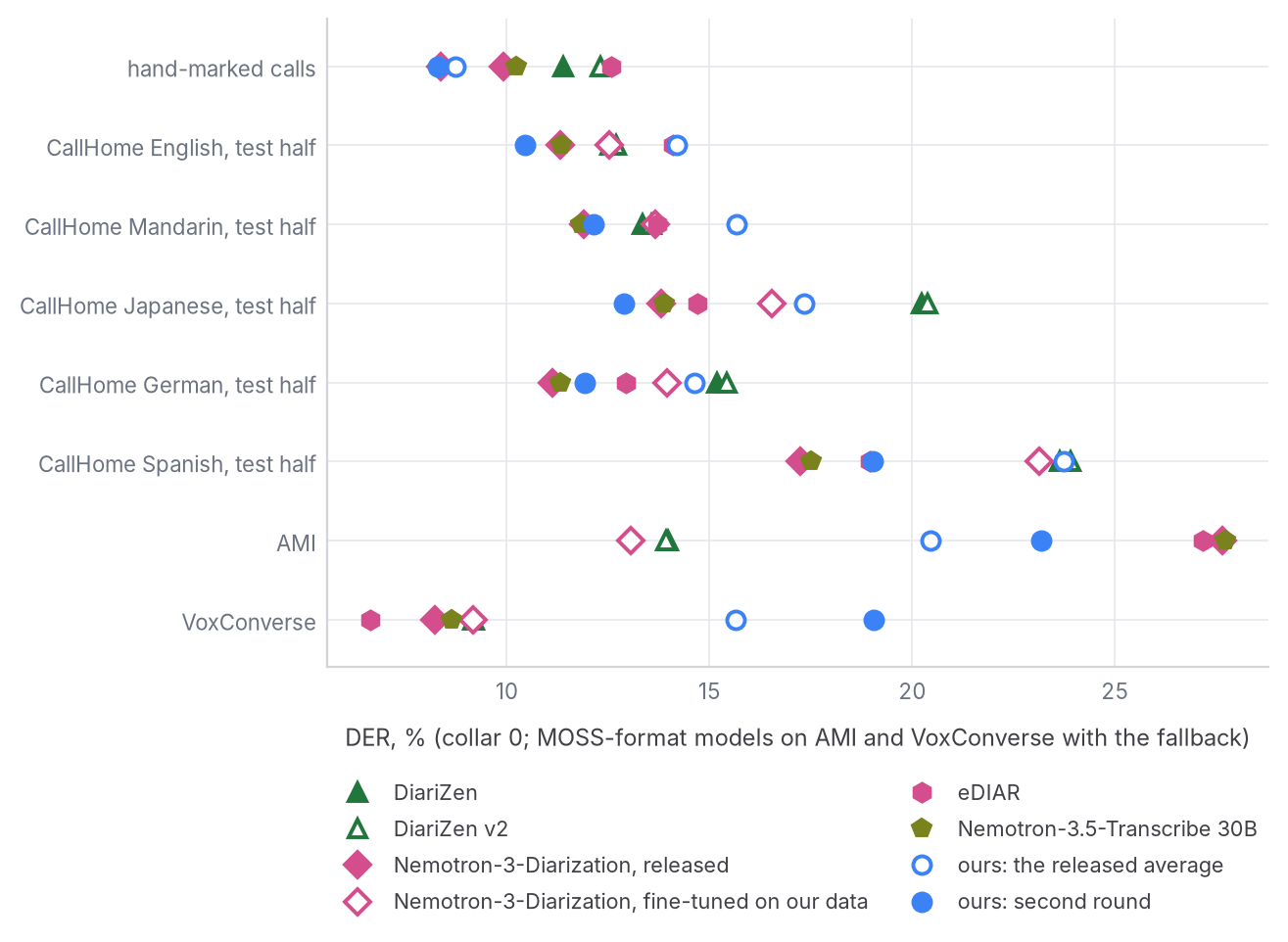}
\caption{The second round on real speech, DER at collar 0. CallHome is the held-out half of each language. Ours is the model trained 12{,}000 steps on the voted labels and CallHome's other half.}
\label{fig:round2}
\end{figure}

\textbf{Two models.} Both continue the released average at half the main run's learning rates (Table~\ref{tab:runs}). The first trains 4{,}000 steps on the voted calls, the new simulated conversations, the two-party pairs and the shared-channel pool. The second adds the adaptation half as 12\% of its audio. It runs 12{,}000 steps in three legs of 4{,}000, each a warm restart, and is scored after each. Table~\ref{tab:round2} and Figure~\ref{fig:round2} give the results.

\begin{table}[H]
\centering
\caption{The second round. DER (\%) at collar 0, and with a 0.25 s collar on the hand-marked calls. CallHome is the test half of each language, which no model of ours has heard. The simulated set is the second rendering. AMI and VoxConverse of the MOSS-format models use the fallback to windows where it was run. Bold: the best of each column. $^{\dagger}$: trained on VoxConverse's test set and on CALLHOME conversations, so those columns are not held out for it.}
\label{tab:round2}
\footnotesize
\begin{adjustbox}{max width=\linewidth}
\begin{tabular}{lrrrrrrrrrr}
\toprule
\schead \scth{system} & \scth{calls} & \scth{calls, 0.25\,s} & \scth{eng} & \scth{zho} & \scth{jpn} & \scth{deu} & \scth{spa} & \scth{AMI} & \scth{Vox.} & \scth{sim.} \\
\midrule
pyannote community-1 & 25.29 & 18.00 & 19.93 & 19.66 & 29.29 & 20.53 & 28.51 & 19.91 & 11.14 & 59.94 \\
DiariZen & 11.38 & 7.44 & 12.54 & 13.34 & 20.22 & 15.17 & 23.63 & 13.98 & 9.19 & 53.21 \\
DiariZen v2 & 12.30 & 8.22 & 12.69 & 13.57 & 20.36 & 15.43 & 23.90 & 13.91 & 9.16 & 54.13 \\
Nemotron-3.5-Transcribe 30B & 10.23 & 5.94 & 11.35 & 11.83 & 13.88 & 11.32 & 17.49 & 27.73 & 8.63 & 43.00 \\
MOSS-Transcribe-Diarize 0.9B, released & 17.35 & 8.48 & 18.10 & 15.90 & 25.61 & 23.15 & 28.92 & 20.81 & 15.67 & 51.22 \\
Nemotron-3-Diarization$^{\dagger}$ & 9.91 & 5.60 & 11.33 & 11.91 & 13.81 & \textbf{11.13} & \textbf{17.23} & 27.66 & 8.23 & 44.20 \\
eDIAR$^{\dagger}$ & 12.58 & 7.71 & 14.10 & 13.72 & 14.70 & 12.92 & 18.96 & 27.15 & \textbf{6.63} & 45.54 \\
Nemotron-3-Diarization, fine-tuned on our data$^{\dagger}$ & 8.38 & 4.58 & 12.54 & 13.66 & 16.53 & 13.94 & 23.14 & \textbf{13.05} & 9.16 & 27.47 \\
\midrule
ours: the released average of five & 8.74 & 3.70 & 14.20 & 15.66 & 17.34 & 14.63 & 23.73 & 20.46 & 15.65 & 14.16 \\
ours: voted labels, 4{,}000 steps & \textbf{8.09} & 3.36 & 12.83 & 13.97 & 16.57 & 14.41 & 22.96 & 21.53 & 16.59 & 13.90 \\
ours: and half of CallHome, 4{,}000 steps & 8.14 & 3.31 & 10.84 & 12.66 & 13.86 & 12.73 & 20.82 & 20.28 & 17.30 & 14.75 \\
ours: and half of CallHome, 8{,}000 steps & 8.32 & 3.31 & 10.47 & 12.40 & 13.54 & 11.67 & 19.91 & 22.72 & 17.16 & 14.01 \\
ours: and half of CallHome, 12{,}000 steps & 8.29 & 3.42 & \textbf{10.46} & 12.14 & \textbf{12.90} & 11.93 & 19.02 & 23.17 & 19.04 & \textbf{13.61} \\
\midrule
4{,}000 steps, the transcriber's prompt & 8.23 & 3.37 & 10.75 & 12.58 & 13.73 & 12.12 & 20.83 & 24.05 & 16.99 & -- \\
4{,}000 steps, a second seed & 8.15 & 3.30 & 10.70 & 12.73 & 14.03 & 12.32 & 21.02 & 21.61 & 17.97 & 14.35 \\
average: the two seeds & 8.20 & 3.29 & 10.93 & 12.69 & 14.86 & 12.09 & 20.67 & 22.22 & 17.26 & 14.13 \\
average: with and without CallHome & 8.13 & 3.29 & 11.52 & 12.69 & 14.63 & 13.03 & 22.04 & 20.56 & 16.42 & 13.88 \\
average: with the release & 8.37 & 3.53 & 11.52 & 13.06 & 15.32 & 12.79 & 21.81 & 22.16 & 16.57 & 14.10 \\
average: those three & 8.27 & 3.41 & 11.90 & 12.73 & 15.50 & 13.26 & 22.16 & 19.61 & 16.20 & 13.82 \\
average: along the 12{,}000 steps' first 8{,}000 & 8.15 & \textbf{3.25} & 10.48 & 12.74 & 13.34 & 12.12 & 20.02 & 22.86 & 18.41 & 13.87 \\
average: 8{,}000 steps and voted labels & 8.22 & 3.33 & 11.51 & \textbf{11.68} & 14.37 & 12.82 & 21.37 & 20.33 & 16.34 & 13.65 \\
\bottomrule
\end{tabular}
\end{adjustbox}
\end{table}

\textbf{The voted label helps the calls.} The first model has \val{r/gold58/vote_ft/der}\% on the hand-marked calls, against \val{r/gold58/merge_soup5/der}\% for the average it starts from. The interval of the difference is \val{bs/gold58/vote_ft-merge_soup5/c0/lo} to \val{bs/gold58/vote_ft-merge_soup5/c0/hi} points. It misses less speech, \val{r/gold58/vote_ft/der_miss}\% against \val{r/gold58/merge_soup5/der_miss}\%. On CallHome's test halves it gains \val{r2/ft/gain-lo} to \val{r2/ft/gain-hi} points.

\textbf{Half of CallHome closes most of the gap.} After 4{,}000 steps the second model gains \val{r2/conv/gain-lo} to \val{r2/conv/gain-hi} points on the test half of every language, and every interval excludes zero. The hand-marked calls do not pay for it: \val{r/gold58/vote_conv/der}\%.

\textbf{More steps close more.} The next 4{,}000 steps add \val{r2/x2/gain-lo} to \val{r2/x2/gain-hi} points on every test half. The last 4{,}000 add up to \val{r2/x3/gain-hi} on four languages, and German slips from \val{r/callhome_deu_b/vote_conv_x2/der}\% to \val{r/callhome_deu_b/vote_conv_x3/der}\%. After 12{,}000 steps the model is \val{r2/best/gain-lo} to \val{r2/best/gain-hi} points below the release on CallHome, and still ahead of it on the hand-marked calls, \val{r2/best/gold/der}\% (\val{bs/gold58/vote_conv_x3-merge_soup5/c0/lo} to \val{bs/gold58/vote_conv_x3-merge_soup5/c0/hi}). The simulated conversations improve too, to \val{r/synth2/vote_conv_x3/der}\% from the release's \val{r/synth2/merge_soup5/der}\%.

\textbf{Against the baselines.} At collar 0 this model is ahead of DiariZen on all five test halves. Against Nemotron-3-Diarization it is ahead on English, \val{r/callhome_eng_b/vote_conv_x3/der}\% against \val{r/callhome_eng_b/nemotron3/der}\% (\val{bs/callhome_eng_b/vote_conv_x3-nemotron3/c0/lo} to \val{bs/callhome_eng_b/vote_conv_x3-nemotron3/c0/hi}). Mandarin, Japanese and German are level: each interval contains zero. Spanish stays behind by \val{bs/callhome_spa_b/vote_conv_x3-nemotron3/c0/absdiff} points. With the collar Nemotron-3-Diarization keeps Mandarin, German and Spanish. It trained on CALLHOME conversations that may include these halves.

\textbf{A second seed agrees.} The 4{,}000-step recipe with another seed is within \val{r2/seed/maxdiff} points of the first on the calls and on every test half. No interval excludes zero.

\textbf{The prompt does not carry the convention.} We also tried to make the convention a choice. Rows from hand-segmented corpora carried one more sentence in the prompt, asking for a new segment after each pause, and the calls kept the usual prompt. Decoded with either prompt the model is within \val{r2/prompt/c0/maxdiff} points of itself on the calls and on every test half. It takes the convention from the audio. A CallHome call sounds like CallHome, and the model segments it that way.

\textbf{Averaging adds nothing here.} Table~\ref{tab:round2} has six averages: two seeds, the two models, either with the release, and checkpoints along the long run. None beats the 12{,}000-step model on more than one CallHome language. Section~\ref{sec:resmerge} averaged models that had trained apart. These share a start and most of their data, so they have little to trade.

\textbf{What it costs.} VoxConverse. With the fallback to windows the release has \val{r/voxconverse/merge_soup5_hyb/der}\% and the 12{,}000-step model \val{r/voxconverse/vote_conv_x3_hyb/der}\%. In one pass it has \val{r/voxconverse/vote_conv_x3/der}\%, because three long decodes fail: one runs to the token budget and two come back empty. The release has none. Decoded in windows throughout, the two are \val{r/voxconverse/merge_soup5_win/der}\% and \val{r/voxconverse/vote_conv_x3_win/der}\%. AMI moves inside its interval. The model is a telephone model more than the release was. We release it as version 2 of the merged model. The average stays available as revision \texttt{v1}, and is the better one for broadcasts.

\section{Long recordings}

\label{sec:round3}

Version 2 decodes a call well but loses track of speakers in long recordings. In one pass it has \val{r/ami_sdm/vote_conv_x3/der}\% on AMI, and most of the gap to the baselines is speaker confusion. No training window had run past ten minutes, so a speaker who came back after twenty minutes was something the model had never seen. The third round trains on long windows. Table~\ref{tab:round3} gives every run.

\begin{table}[H]
\centering
\caption{The third round. DER (\%) at collar 0. CallHome is the test half of each language. AMI and VoxConverse in one pass, but version 2 in ten-minute windows, as its card recommends. The last two rows check version 3's speakers after decoding (Section~\ref{sec:refine}). Bold: the best of each column. $^{\dagger}$: trained on VoxConverse's test set and on CALLHOME conversations.}
\label{tab:round3}
\footnotesize
\begin{adjustbox}{max width=\linewidth}
\begin{tabular}{lrrrrrrrrr}
\toprule
\schead \scth{system} & \scth{calls} & \scth{eng} & \scth{zho} & \scth{jpn} & \scth{deu} & \scth{spa} & \scth{AMI} & \scth{Vox.} & \scth{sim.} \\
\midrule
DiariZen & 11.38 & 12.54 & 13.34 & 20.22 & 15.17 & 23.63 & 13.98 & 9.19 & 53.21 \\
DiariZen v2 & 12.30 & 12.69 & 13.57 & 20.36 & 15.43 & 23.90 & 13.91 & 9.16 & 54.13 \\
Nemotron-3-Diarization$^{\dagger}$ & 9.91 & 11.33 & 11.91 & 13.81 & \textbf{11.13} & \textbf{17.23} & 27.66 & \textbf{8.23} & 44.20 \\
Nemotron-3-Diarization, fine-tuned on our data$^{\dagger}$ & 8.38 & 12.54 & 13.66 & 16.53 & 13.94 & 23.14 & \textbf{13.05} & 9.16 & 27.47 \\
Streaming Sortformer v2.1 & 18.23 & 14.39 & 15.34 & 15.90 & 13.69 & 21.39 & 32.53 & 19.11 & 57.92 \\
3D-Speaker & 34.64 & 25.94 & 24.71 & 31.41 & 22.55 & 30.61 & 22.52 & 12.40 & 56.53 \\
\midrule
ours: version 2 (second round), long recordings in windows & 8.29 & 10.46 & 12.14 & 12.90 & 11.93 & 19.02 & 23.66 & 16.78 & 13.61 \\
version 2, 4{,}000 steps more, windows of at most 10 min (control) & 8.42 & 10.66 & 12.30 & 13.35 & 12.08 & 18.81 & 26.55 & 18.03 & 13.70 \\
version 2, 4{,}000 steps more, windows of 10 to 40 min & 8.36 & 10.76 & 12.24 & 13.35 & 11.70 & 18.98 & 22.42 & 16.55 & 13.64 \\
and the shared-channel pool at two other speeds & 8.26 & \textbf{10.30} & 12.02 & 13.09 & 12.11 & 18.45 & 19.00 & 16.38 & 13.68 \\
and AliMeeting and AISHELL-4 & \textbf{8.23} & 10.37 & 12.26 & \textbf{12.79} & 11.70 & 19.20 & 19.00 & 15.89 & 13.54 \\
and the long simulation & 8.40 & 10.49 & 13.06 & 12.95 & 11.90 & 19.09 & 23.43 & 15.42 & 13.57 \\
and the long simulation, one microphone a recording & 8.27 & 10.39 & 12.08 & 13.19 & 11.56 & 19.29 & 20.72 & 15.00 & 13.33 \\
ours: version 3, the average of the 10--40 min, speeds and AliMeeting runs & 8.25 & 10.32 & 12.15 & 13.17 & 11.81 & 18.34 & 18.88 & 15.09 & 13.22 \\
\midrule
version 3, speakers split & 8.25 & 10.36 & \textbf{11.78} & 13.43 & 11.89 & 18.09 & 18.68 & 11.23 & 13.19 \\
version 3, speakers split, moved and merged & 8.25 & 10.46 & 11.92 & 13.78 & 11.26 & 18.17 & 15.61 & 8.70 & \textbf{13.00} \\
\midrule
version 3, 8{,}000 steps more, meetings 46\% of the mix & 8.32 & 10.87 & 11.94 & 12.93 & 12.14 & 18.63 & 18.76 & 15.50 & 13.91 \\
its average with version 3 & 8.31 & 10.60 & 12.40 & 13.08 & 12.39 & 18.46 & 18.34 & 15.15 & 13.28 \\
its average with version 3, speakers checked & 8.31 & 10.79 & 11.98 & 13.23 & 11.88 & 18.38 & 15.55 & 8.85 & 13.11 \\
\bottomrule
\end{tabular}
\end{adjustbox}
\end{table}

\textbf{Long windows.} We cut the shared-channel pool (AMI, ICSI, NOTSOFAR-1, DiPCo and VoxConverse's development set) into windows of 10 to 40 minutes. They fit in memory only with gradient checkpointing, which had silently never taken effect before. Four thousand steps from version 2 bring AMI in one pass to \val{r/ami_sdm/long_ft/der}\%. A control with the same steps and windows of at most ten minutes has \val{r/ami_sdm/long_ctl/der}\%. The calls stay at their level.

\textbf{More voices.} The confusion that remains does not generalise. On AMI meetings it trained on, the model confuses \val{r/probe_ami_wide/long_ft/der_conf}\% of the speech, against \val{r/ami_sdm/long_ft/der_conf}\% on the test meetings. So we gave it more voices. Playing the pool slower and faster brings AMI to \val{r/ami_sdm/long_sp/der}\%. AliMeeting \citep{yu2022m2met} and AISHELL-4 \citep{fu2021aishell4} add Mandarin meetings, and AMI stays at \val{r/ami_sdm/long_zh/der}\%.

\textbf{A long simulation teaches a shortcut.} No source has long recordings with many voices who leave and come back, so we simulated them: 10 to 30 minutes, 5 to 15 voices. In the first version every voice had its own level and colour. The model learned to tell voices apart by channel again, and AMI rose to \val{r/ami_sdm/long_sim/der}\%. With one microphone and one family of voices per recording, AMI is \val{r/ami_sdm/long_sim2/der}\%. No average with this run beat the average without it.

\textbf{Version 3} is the average of the long-window, speed and AliMeeting runs. In one pass it has \val{r/ami_sdm/long_soup3/der}\% on AMI and \val{r/voxconverse/long_soup3/der}\% on VoxConverse. Against version 2, also in one pass, VoxConverse is \val{bs/voxconverse/long_soup3-vote_conv_x3/c0/absdiff} points lower (\val{bs/voxconverse/long_soup3-vote_conv_x3/c0/lo} to \val{bs/voxconverse/long_soup3-vote_conv_x3/c0/hi}). The calls stay at \val{r/gold58/long_soup3/der}\% and CallHome's test halves average \val{r3/long_soup3/ch}\%. We release it as version 3 of the merged model. It still has \val{bs/voxconverse/long_soup3-diarizen/c0/absdiff} points more error than DiariZen on VoxConverse, and \val{bs/ami_sdm/long_soup3-diarizen/c0/absdiff} more on AMI.

\section{Checking the speakers}

\label{sec:refine}

On VoxConverse most of version 3's error is speaker confusion, \val{r/voxconverse/long_soup3/der_conf}\% against DiariZen's \val{r/voxconverse/diarizen/der_conf}\%. With eight or more voices the model puts two people under one speaker. DiariZen checks its speakers with speaker embeddings, and our model never does. So we add that check after decoding, with no training. It has three steps, on WeSpeaker ResNet34 embeddings of 1.5 to 3 s pieces of each speaker's solo speech.

\begin{enumerate}
\item \textbf{Split} a speaker whose pieces cluster into two voices of at least 10 s each.
\item \textbf{Move} a turn to another speaker when its pieces sound closer to that speaker by a margin.
\item \textbf{Merge} two speakers whose voices are close, if they hardly ever talk at once.
\end{enumerate}

\textbf{Chosen without the test sets.} We scored \val{rf/configs} settings of the three thresholds. The choice used AMI's development meetings, which no model of ours trained on, and the CallHome English half that version 3 did train on, to check that calls are not harmed. VoxConverse's development set is in our training data. So VoxConverse was split in two by a hash of the name, and each half was scored with the settings chosen on the other. Both halves chose \val{rf/cv/same} settings: split at a cosine distance of 0.6, move by a margin of 0.1, merge under 0.3.

\textbf{Broadcasts level with DiariZen.} VoxConverse falls from \val{r/voxconverse/long_soup3/der}\% to \val{r/voxconverse/long_soup3_refine/der}\%, the cross-validated number. DiariZen has \val{r/voxconverse/diarizen/der}\% and the fine-tuned Nemotron-3-Diarization \val{r/voxconverse/nemotron3_ft/der}\%. Against DiariZen the difference runs from \val{bs/voxconverse/long_soup3_refine-diarizen/c0/lo} to \val{bs/voxconverse/long_soup3_refine-diarizen/c0/hi} points: level. The released Nemotron-3-Diarization has \val{r/voxconverse/nemotron3/der}\%, but it trained on this test set, so neither its number nor our fine-tune's is held out. Speaker confusion falls from \val{r/voxconverse/long_soup3/der_conf}\% to \val{r/voxconverse/long_soup3_refine/der_conf}\%.

\begin{figure}[H]
\centering
\includegraphics[width=0.85\linewidth]{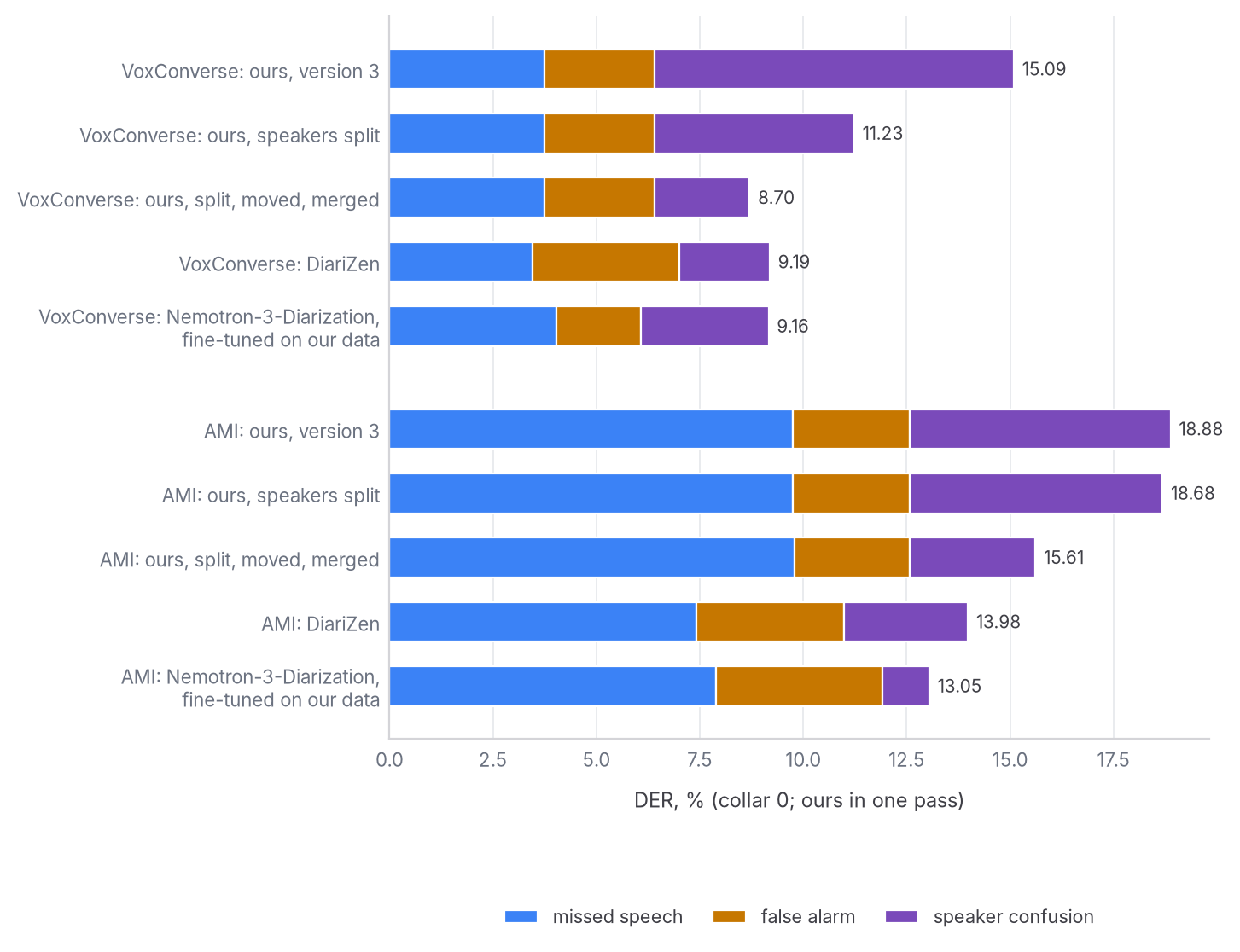}
\caption{Version 3 on VoxConverse and AMI in one pass, with its speakers checked after decoding, against DiariZen and our fine-tune of Nemotron-3-Diarization, whose starting weights trained on VoxConverse's test set. DER at collar 0, by missed speech, false alarm and speaker confusion.}
\label{fig:refine}
\end{figure}

\textbf{Meetings gain too.} AMI falls from \val{r/ami_sdm/long_soup3/der}\% to \val{r/ami_sdm/long_soup3_refine/der}\% (\val{bs/ami_sdm/long_soup3_refine-long_soup3/c0/lo} to \val{bs/ami_sdm/long_soup3_refine-long_soup3/c0/hi}), and its confusion, \val{r/ami_sdm/long_soup3_refine/der_conf}\%, is DiariZen's \val{r/ami_sdm/diarizen/der_conf}\%. AMI was never used to choose. It is still \val{bs/ami_sdm/long_soup3_refine-diarizen/c0/absdiff} points behind DiariZen, all of it missed speech. Figure~\ref{fig:refine} shows where the error goes on both.

\textbf{Calls stay as they were.} A two-party call has nothing to split: the hand-marked calls stay at \val{r/gold58/long_soup3_refine/der}\%, and CallHome's test halves average \val{r3/long_soup3_refine/ch}\% against \val{r3/long_soup3/ch}\%.

\textbf{Whole calls need a guard.} The hand-marked clips are 30~s long. On 150 whole development calls the check raised the error from \val{r/calls_dev/long_soup3/der}\% to \val{r/calls_dev/long_soup3_refine_noguard/der}\%: in two calls the merge made one speaker of both. The check now never merges a recording's last two speakers, which brings the development calls to \val{r/calls_dev/long_soup3_refine/der}\%. The merged model's test results do not change. A one-speaker broadcast decoded as two now stays two, which costs our other models up to three tenths of a point on VoxConverse. Every checked result in this paper is with the guard.

\textbf{Split and merge need each other.} Merging alone brings VoxConverse only to \val{rf/voxconverse/merge3/der}\%, and splitting alone at 0.6 to \val{rf/voxconverse/split6/der}\% while AMI rises to \val{rf/ami_sdm/split6/der}\%. Together they give \val{rf/voxconverse/splitmerge/der}\% and \val{rf/ami_sdm/splitmerge/der}\%. The split cuts too finely, and the merge joins the pieces that are one voice, so the speakers are clustered again from both sides. Moving turns adds the rest. Both checks are options of \texttt{diarize.py}, off by default.

\textbf{Two more baselines.} NVIDIA's Streaming Sortformer v2.1, at its card's highest latency, has \val{r/gold58/sortformer21/der}\% on the hand-marked calls and \val{r3/sortformer21/ch}\% on CallHome's test halves. With the 0.25~s collar, though, it has the lowest CallHome error of any system in English, at \val{r/callhome_eng_b/sortformer21/der_c025}\% against our \val{r/callhome_eng_b/long_soup3/der_c025}\%. Its turn edges follow CallHome's transcript-based reference, and ours follow our own labels. 3D-Speaker trails every other clustering system on the calls.

\textbf{What did not help.} Most of what is left on every set is where turns start and end. If every edge moved to the nearest reference edge within 0.3 s, the hand-marked calls would fall from \val{r/gold58/long_soup3_refine/der}\% to \val{snap/gold58/oracle}\% and AMI to \val{snap/ami_sdm/oracle}\%. But our edges are not biased: on every set the median error against the nearest reference edge is close to zero, and the gain comes from a minority of edges that are far off. Snapping edges to Silero's speech boundaries makes every set but VoxConverse worse (calls \val{snap/gold58/vad}\%). Closing a speaker's pauses of up to a second helps AMI a little (\val{br/ami_sdm/g10}\%) and the calls not at all (\val{br/gold58/g10}\%). Adding overlap where pyannote's segmentation model hears two speakers and ours one is right less than half the time. A DOVER-Lap vote over seven of our models has \val{r/ami_sdm/dover7/der}\% on AMI, no better than version 3: they share a start and their mistakes. The missed speech on AMI is the model's own. It misses \val{r/probe_ami_wide/long_ft/der_miss}\% of the meetings it trained on, so more meetings of the same kind will not close it.

\textbf{More meetings did not help.} A last run trained version 3 for 8{,}000 more steps with meetings at 46\% of the mix. Alone it has \val{r/ami_sdm/long_fit/der}\% on AMI and \val{r3/long_fit/ch}\% on CallHome's test halves. Averaged with version 3 and with its speakers checked, it has \val{r/ami_sdm/long_fit_soup_refine/der}\% on AMI, \val{r/voxconverse/long_fit_soup_refine/der}\% on VoxConverse and \val{r/gold58/long_fit_soup_refine/der}\% on the calls: level with version 3 everywhere. Table~\ref{tab:round3} gives every set.

\section{Word-aligned meetings}

\label{sec:round4}

AMI has two references. The corpus's own segments run through a speaker's pauses. NVIDIA scores on a forced alignment of the words \citep{horiguchi2025repurpose}, in which a pause is silence. Every AMI number before this section uses the segments. Table~\ref{tab:round4} scores both.

\begin{table}[H]
\centering
\caption{Word-aligned meetings. DER (\%) at collar 0. CallHome: the mean of the five test halves. AMI in one pass against two references: the corpus's segments and the forced alignment of its words \citep{horiguchi2025repurpose}. Bold: the best of each column. $^{\dagger}$: starts from Nemotron-3-Diarization, which trained on VoxConverse's test set and on CALLHOME conversations. $^{\ddagger}$: not held out for any $\dagger$ row. AliM., AIS-4, RAMC: held-out test sets (Section~\ref{sec:heldout}). $^{\S}$: DiariZen trained on RAMC, so that number is not held out and is not a column's best.}
\label{tab:round4}
\footnotesize
\begin{adjustbox}{max width=\linewidth}
\begin{tabular}{lrrrrrrrrr}
\toprule
\schead \scth{system} & \scth{calls} & \scth{CallHome} & \scth{AMI seg.} & \scth{AMI words} & \scth{Vox.$^{\ddagger}$} & \scth{sim.} & \scth{AliM.} & \scth{AIS-4} & \scth{RAMC} \\
\midrule
Nemotron-3-Diarization, released$^{\dagger}$ & 9.91 & 13.08 & 27.66 & 11.56 & 8.23 & 44.20 & \textbf{10.49} & \textbf{10.97} & 21.13 \\
our fine-tune, version 1$^{\dagger}$ & 8.38 & 15.96 & \textbf{13.05} & 30.82 & 9.16 & 27.47 & 20.12 & 12.19 & 17.66 \\
word-aligned meetings$^{\dagger}$ & 8.02 & 17.26 & 26.70 & 11.48 & 8.94 & 26.86 & -- & -- & -- \\
more meetings, half of CallHome: version 2$^{\dagger}$ & 8.23 & 12.30 & 26.82 & 11.58 & 9.24 & 27.04 & 11.58 & 14.44 & 18.69 \\
version 2, speakers checked$^{\dagger}$ & 8.23 & 12.43 & 26.88 & 11.68 & 7.62 & -- & 11.72 & 13.50 & 18.58 \\
version 2 halfway back to the released weights$^{\dagger}$ & 8.46 & 12.25 & 26.71 & \textbf{10.90} & 8.46 & 30.54 & 10.62 & 11.60 & 19.98 \\
0.7 of version 2, 0.3 released: fine-tune v3$^{\dagger}$ & \textbf{7.93} & \textbf{12.20} & 27.37 & 11.92 & 8.47 & 28.20 & 10.84 & 13.33 & 19.77 \\
fine-tune v3, speakers checked$^{\dagger}$ & \textbf{7.93} & 12.51 & 27.20 & 11.72 & 7.26 & 28.21 & 11.17 & 11.84 & 19.22 \\
\midrule
merged model, version 3 & 8.25 & 13.16 & 18.88 & 34.47 & 15.09 & 13.22 & 20.84 & 22.81 & 18.10 \\
version 3, speakers checked & 8.25 & 13.12 & 15.61 & 30.88 & 8.70 & \textbf{13.00} & 20.50 & 17.51 & \textbf{16.88} \\
version 3 on word-aligned meetings, checked & 8.19 & 13.20 & 29.62 & 14.40 & 9.60 & 13.04 & -- & -- & -- \\
\midrule
DiariZen & 11.38 & 16.98 & 13.98 & 33.49 & 9.19 & 53.21 & 22.49 & 11.66 & 11.00$^{\S}$ \\
eDIAR$^{\dagger}$ & 12.58 & 14.88 & 27.15 & 12.89 & \textbf{6.63} & 45.54 & 14.18 & 12.57 & 20.23 \\
Streaming Sortformer v2.1 & 18.23 & 16.14 & 32.53 & 20.05 & 19.11 & 57.92 & 14.37 & 29.21 & 23.58 \\
pyannote community-1 & 25.29 & 23.58 & 19.91 & 35.99 & 11.14 & 59.94 & 30.41 & 11.69 & 20.85 \\
\bottomrule
\end{tabular}
\end{adjustbox}
\end{table}

\textbf{The reference decides the ranking.} On the segments DiariZen has \val{r/ami_sdm/diarizen/der}\% and the released Nemotron-3-Diarization \val{r/ami_sdm/nemotron3/der}\%. On the words the order flips: \val{r/ami_sdm_fa/diarizen/der}\% against \val{r/ami_sdm_fa/nemotron3/der}\%. DiariZen's error on the words is mostly false alarm (\val{r/ami_sdm_fa/diarizen/der_fa}\%): it marks the pauses as speech, as the segments do. So do our models. Version 3 with its speakers checked has \val{r/ami_sdm_fa/long_soup3_refine/der}\% on the words, \val{r/ami_sdm_fa/long_soup3_refine/der_fa}\% of it false alarm. Our first fine-tune of Nemotron-3-Diarization went from \val{r/ami_sdm_fa/nemotron3/der}\% to \val{r/ami_sdm_fa/nemotron3_ft/der}\% on the words, because it learnt the segments.

\textbf{Measuring the labels.} We measured every meeting corpus's labels against Silero: the share of labelled speech in which it hears nobody for 0.25~s or more. AMI's segments have \val{tt/public_ref/ami/silence}\%, AISHELL-4's \val{tt/public_zh/aishell4/silence}\% and DiPCo's \val{tt/public_ref/dipco/silence}\%. NOTSOFAR-1 (\val{tt/public_ref/notsofar/silence}\%), AliMeeting (\val{tt/public_zh/ali/silence}\%) and VoxConverse (\val{tt/public_ref/vox/silence}\%) are already tight.

\textbf{A word-aligned pool.} We rebuilt the shared-channel pool on word timings. AMI's and AliMeeting's training meetings take the forced alignment, and NOTSOFAR-1 its own word timings. One speaker's words less than 0.25~s apart are one turn, as on the calls. ICSI, AISHELL-4, DiPCo and Simsamu have no word alignment, so their turns are cut to where Silero hears speech. AMI's silence falls to \val{tt/tight2/ami/silence}\%, AISHELL-4's to \val{tt/tight2/aishell4/silence}\% and DiPCo's to \val{tt/tight2/dipco/silence}\%. The pool has \val{mh/tight2/hours} hours, and \val{mh/tight2_x3/hours} with copies at two other speeds.

\textbf{Nemotron, version 2.} We fine-tuned the released Nemotron-3-Diarization again for 6{,}000 steps. The mix: the voted calls (30\%), the simulated conversations (25\%), the synthetic two-party calls (12\%), the word-aligned pool (23\%) and CallHome's adaptation halves (10\%). It has \val{r/gold58/nemotron3_ft_tight2/der}\% on the hand-marked calls, against \val{r/gold58/nemotron3/der}\% for the released model (\val{bs/gold58/nemotron3_ft_tight2-nemotron3/c0/lo} to \val{bs/gold58/nemotron3_ft_tight2-nemotron3/c0/hi} points). It is lower on every CallHome test half, a mean of \val{r4/nemotron3_ft_tight2/ch}\% against \val{r4/nemotron3/ch}\%, and level on AMI's words. Without CallHome the same pool costs CallHome (\val{r4/nemotron3_ft_tight/ch}\%). It was released as version 2 of our fine-tune, and is blended into version 3 below.

\textbf{Broadcasts.} Version 2 has \val{r/voxconverse/nemotron3_ft_tight2/der}\% on VoxConverse, \val{r/voxconverse/nemotron3/der}\% for the released model. Eight output channels cannot hold a broadcast with more voices. The speaker check of Section~\ref{sec:refine}, with the merged model's thresholds unchanged, adds speakers after decoding and brings it to \val{r/voxconverse/nemotron3_ft_tight2_refine/der}\%. The calls stay at \val{r/gold58/nemotron3_ft_tight2_refine/der}\%. Only eDIAR is lower, at \val{r/voxconverse/ediar/der}\%. Neither number is held out: both systems start from weights that trained on VoxConverse's test set. A fresh install with a newer torch gives \val{r/voxconverse/nemotron3_ft_tight2_nemo_user_refine/der}\%, because its kernels move a few turn edges.

\textbf{The merged model on words.} Version 3 trained 4{,}000 more steps with the word-aligned pool in place of the old one. AMI's words fall from \val{r/ami_sdm_fa/long_soup3_refine/der}\% to \val{r/ami_sdm_fa/tight2_refine/der}\%, with speakers checked. VoxConverse rises from \val{r/voxconverse/long_soup3_refine/der}\% to \val{r/voxconverse/tight2_refine/der}\%, and CallHome is level. A blend, version 3 moved 0.3 of the way to that model, is the largest that keeps AMI's development segments in one pass. On the test meetings with speakers checked it has \val{r/ami_sdm_fa/tight2_wise03_refine/der}\% on the words and \val{r/ami_sdm/tight2_wise03_refine/der}\% on the segments, against \val{r/ami_sdm/long_soup3_refine/der}\% for version 3, and \val{r/voxconverse/tight2_wise03_refine/der}\% on VoxConverse. It moves the model between the two references and does not improve it. Version 3 stays the release.

\textbf{Blending back: version 3.} Averaging version 2's weights with the released ones \citep{wortsman2022robust} trades the two. We chose the mix on the development calls and AMI's development meetings: 0.7 of version 2 and 0.3 of the released model. It has \val{r/gold58/nemotron3_t2wise07/der}\% on the hand-marked calls, a CallHome mean of \val{r4/nemotron3_t2wise07/ch}\% and \val{r/voxconverse/nemotron3_t2wise07/der}\% on VoxConverse, \val{bs/voxconverse/nemotron3_t2wise07-nemotron3_ft_tight2/c0/absdiff} points below version 2 (\val{bs/voxconverse/nemotron3_t2wise07-nemotron3_ft_tight2/c0/lo} to \val{bs/voxconverse/nemotron3_t2wise07-nemotron3_ft_tight2/c0/hi}). With the speaker check, VoxConverse falls to \val{r/voxconverse/nemotron3_t2wise07_refine/der}\%, again not held out. Halfway back gives the lowest AMI on the words, \val{r/ami_sdm_fa/nemotron3_t2wise05/der}\%, but costs the calls (\val{r/gold58/nemotron3_t2wise05/der}\%). The 0.7 mix is significantly worse than version 2 on RAMC's held-out conversations (Section~\ref{sec:heldout}), on the simulated conversations (\val{bs/synth2/nemotron3_t2wise07-nemotron3_ft_tight2/c0/absdiff} points) and on AMI's segments (\val{bs/ami_sdm/nemotron3_t2wise07-nemotron3_ft_tight2/c0/absdiff}), and on neither the hand-marked calls nor any CallHome test half. We release it as version 3 of our fine-tune.

\section{Held-out test sets}
\label{sec:heldout}

VoxConverse cannot compare any system that starts from Nemotron-3-Diarization, and NVIDIA's training list covers most public meeting corpora. Three test sets are in neither its training nor ours. AISHELL-4's and AliMeeting's test meetings: Nemotron-3-Diarization and our models trained on their training meetings only. And the test partition of MagicData-RAMC \citep{yang2022ramc}, two-party Mandarin conversations recorded on phones. AISHELL-4 is scored on its own segments, AliMeeting on the forced alignment of its words, as NVIDIA scores it, and RAMC on its transcript's lines. The last three columns of Table~\ref{tab:round4} give every system.

\textbf{One baseline trained on RAMC.} DiariZen's model card lists RAMC among its training data, with AISHELL-4 and AliMeeting. Our score for it on RAMC's test partition, \val{r/ramc_test/diarizen/der}\%, is the one its card reports. So RAMC is held out for every system here but DiariZen.

\textbf{The released model leads the meetings.} On AliMeeting's words it has \val{r/alimeeting_test/nemotron3/der}\%, our version 2 \val{r/alimeeting_test/nemotron3_ft_tight2/der}\% and version 1 \val{r/alimeeting_test/nemotron3_ft/der}\%. Our merged model has \val{r/alimeeting_test/long_soup3_refine/der}\% with its speakers checked, and DiariZen \val{r/alimeeting_test/diarizen/der}\%. On AISHELL-4 the released model has \val{r/aishell4_test/nemotron3/der}\%, DiariZen \val{r/aishell4_test/diarizen/der}\% and version 2 \val{r/aishell4_test/nemotron3_ft_tight2/der}\%.

\textbf{The reference again.} On AISHELL-4 version 2 misses more speech than the released model, \val{r/aishell4_test/nemotron3_ft_tight2/der_miss}\% against \val{r/aishell4_test/nemotron3/der_miss}\%, and adds less false alarm. AISHELL-4's segments run through pauses, as AMI's do, and version 2 learnt to stop at them. On AliMeeting's words version 2 is \val{bs/alimeeting_test/nemotron3_ft_tight2-nemotron3/c0/lo} to \val{bs/alimeeting_test/nemotron3_ft_tight2-nemotron3/c0/hi} points behind, against \val{r/alimeeting_test/nemotron3_ft/der}\% for version 1. Training on word-aligned meetings is what made version 2 close the gap on the words, and what costs it on segments.

\textbf{Phone conversations.} On RAMC our merged model has \val{r/ramc_test/long_soup3_refine/der}\% with its speakers checked, version 2 of our fine-tune \val{r/ramc_test/nemotron3_ft_tight2/der}\% and the released Nemotron-3-Diarization \val{r/ramc_test/nemotron3/der}\%. Version 2 is below the released model by \val{bs/ramc_test/nemotron3_ft_tight2-nemotron3/c0/absdiff} points (\val{bs/ramc_test/nemotron3_ft_tight2-nemotron3/c0/lo} to \val{bs/ramc_test/nemotron3_ft_tight2-nemotron3/c0/hi}). DiariZen, trained on RAMC, has \val{r/ramc_test/diarizen/der}\%, and every system that did not train on it has \val{r/ramc_test/long_soup3_refine/der}\% or more.

\textbf{A transcript's convention.} The distance to DiariZen is not who is speaking. Speaker confusion is \val{r/ramc_test/long_soup3_refine/der_conf}\% for our merged model, \val{r/ramc_test/nemotron3_t2wise07/der_conf}\% for our fine-tune and \val{r/ramc_test/diarizen/der_conf}\% for DiariZen. RAMC's reference is its transcript. Its lines never overlap: \val{cd/ramc_test/ref/overlap_pct_of_speaker_time}\% of its speaker-time is overlap, against \val{cd/gold58/ref/overlap_pct_of_speaker_time}\% on our hand-marked calls. A line runs through its speaker's pauses: the reference has \val{cd/ramc_test/ref/turns_per_min} turns a minute, and our merged model writes \val{cd/ramc_test/long_soup3_refine/turns_per_min}. Where the reference has one speaker, our merged model marks a second for \val{cd/ramc_test/long_soup3_refine/fa_second}\% of the reference time, and DiariZen for \val{cd/ramc_test/diarizen/fa_second}\%.

\textbf{Rewriting the output.} We rewrote each system's turns as such a transcript, without the audio and without changing a turn's speaker. One speaker at a time: the longer turn keeps an overlap. A speaker's pause is closed when nobody else speaks in it. The settings were chosen per system on RAMC's development partition, and closed pauses of 0.3 to 0.5~s. On the test partition our merged model falls from \val{r/ramc_test/long_soup3_refine/der}\% to \val{r/ramc_test/long_soup3_refine_flat/der}\%, \val{bs/ramc_test/long_soup3_refine_flat-diarizen/c0/absdiff} points from DiariZen (\val{bs/ramc_test/long_soup3_refine_flat-diarizen/c0/lo} to \val{bs/ramc_test/long_soup3_refine_flat-diarizen/c0/hi}). Our fine-tune falls from \val{r/ramc_test/nemotron3_t2wise07/der}\% to \val{r/ramc_test/nemotron3_t2wise07_flat/der}\%, and the released Nemotron-3-Diarization from \val{r/ramc_test/nemotron3/der}\% to \val{r/ramc_test/nemotron3_flat/der}\%. DiariZen does not move (\val{r/ramc_test/diarizen_flat/der}\%): it already writes that convention. Most of the gap is the reference's convention, which a system learns by training on the corpus. What is left, \val{bs/ramc_test/long_soup3_refine_flat-diarizen/c0/absdiff} points for our merged model and \val{bs/ramc_test/nemotron3_t2wise07_flat-diarizen/c0/absdiff} for our fine-tune, is the most these data can hold against our models on two-party conversation they have not heard. The rewrite is a measurement and not a decoding option: on calls with real overlap it would remove speech.

\textbf{Version 3.} We chose the blend of Section~\ref{sec:round4} on development data before scoring these sets. It narrows the gap on both meeting sets: \val{r/alimeeting_test/nemotron3_t2wise07/der}\% on AliMeeting (\val{bs/alimeeting_test/nemotron3_t2wise07-nemotron3_ft_tight2/c0/absdiff} points below version 2, \val{bs/alimeeting_test/nemotron3_t2wise07-nemotron3_ft_tight2/c0/lo} to \val{bs/alimeeting_test/nemotron3_t2wise07-nemotron3_ft_tight2/c0/hi}) and \val{r/aishell4_test/nemotron3_t2wise07/der}\% on AISHELL-4, where the speaker check brings it to \val{r/aishell4_test/nemotron3_t2wise07_refine/der}\%. The released model still leads both meeting sets. On RAMC version 3 has \val{r/ramc_test/nemotron3_t2wise07/der}\%, \val{bs/ramc_test/nemotron3_t2wise07-nemotron3_ft_tight2/c0/absdiff} points above version 2 (\val{bs/ramc_test/nemotron3_t2wise07-nemotron3_ft_tight2/c0/lo} to \val{bs/ramc_test/nemotron3_t2wise07-nemotron3_ft_tight2/c0/hi}): it stops at more pauses, as the released model does. Rewritten as a transcript the two are level, \val{r/ramc_test/nemotron3_t2wise07_flat/der}\% and \val{r/ramc_test/nemotron3_ft_tight2_flat/der}\%.

\section{Merging models}
\label{sec:vote}

Do different models err in different places? We let several of them vote. Each system's speakers are mapped to those of our fine-tune by the longest overlap in time, and a speaker talks where at least half of the systems say so. Two votes were chosen from 295 on development sets and then scored once on the test sets (Table~\ref{tab:vote}).

\begin{table}[H]
\centering
\caption{Merging the turns of several models. DER (\%) at collar 0. The two chosen votes were fixed on development sets. The last row picks, with the reference, the best of A to D and one more fine-tune of ours, trained on podcasts, for every recording: a ceiling, not a system. Malay.\ meet.: 40 three-minute clips of public Malaysian recordings, annotated in-house with an audio model, which repeats itself at 8.75\% DER. A is decoded here with a later version of its software than in Table~\ref{tab:round4}. Bold: the best of each column, the last row aside. $^{\S}$: DiariZen trained on RAMC.}
\label{tab:vote}
\footnotesize
\begin{adjustbox}{max width=\linewidth}
\begin{tabular}{lrrrrrrrrr}
\toprule
\schead \scth{system} & \scth{calls} & \scth{CallHome} & \scth{Malay. meet.} & \scth{AMI seg.} & \scth{Vox.} & \scth{sim.} & \scth{AliM.} & \scth{AIS-4} & \scth{RAMC} \\
\midrule
A: our Nemotron fine-tune, version 3 & 7.92 & 12.19 & \textbf{25.89} & 27.52 & 8.60 & 28.14 & 10.82 & 12.60 & 20.08 \\
B: its version 2 & 8.23 & 12.30 & 28.40 & 26.82 & 9.24 & 27.04 & 11.58 & 14.44 & 18.69 \\
C: Nemotron-3-Diarization, released & 9.91 & 13.08 & 26.24 & 27.66 & \textbf{8.23} & 44.20 & \textbf{10.49} & \textbf{10.97} & 21.13 \\
D: our merged model, speakers checked & 8.25 & 13.12 & 34.53 & 15.61 & 8.70 & \textbf{13.00} & 20.50 & 17.51 & \textbf{16.88} \\
E: DiariZen & 11.38 & 16.98 & 28.30 & 13.98 & 9.19 & 53.21 & 22.49 & 11.66 & 11.00$^{\S}$ \\
\midrule
vote A, B, C & 7.89 & 12.11 & 26.04 & 26.93 & 8.45 & 29.37 & 10.82 & 12.11 & 19.40 \\
vote A, B, D (chosen) & 7.97 & \textbf{12.00} & 26.82 & 26.44 & 8.46 & 26.22 & 11.20 & 12.80 & 18.36 \\
vote A, B, D, E (chosen) & 7.79 & \textbf{12.00} & 28.27 & \textbf{13.83} & 8.31 & 26.36 & 16.04 & 11.55 & 14.89$^{\S}$ \\
vote A, D, E & \textbf{7.72} & 12.31 & 26.52 & 13.97 & 8.84 & 28.07 & 16.28 & 12.21 & 14.10$^{\S}$ \\
\midrule
the best system per recording, by the reference & 7.07 & 11.35 & 24.29 & 15.61 & 5.58 & 12.70 & 10.29 & 10.12 & 15.91 \\
\bottomrule
\end{tabular}
\end{adjustbox}
\end{table}

\textbf{A vote helps where we need it least.} The vote of our three models lowers DER on CallHome (\val{vote/v3/ch}\% to \val{vote/own3/ch}\%), on RAMC (\val{vote/v3/ramc_test}\% to \val{vote/own3/ramc_test}\%) and on the simulated conversations. It leaves the hand-marked calls where they were (\val{vote/v3/gold58}\% and \val{vote/own3/gold58}\%), and it is worse on Malaysian meetings, \val{vote/own3/meet_gold}\% against \val{vote/v3/meet_gold}\%. Adding DiariZen makes the meetings worse still, \val{vote/own3dz/meet_gold}\%. We adopt neither: each needs three or four decodes of every recording.

\textbf{The ceiling is low.} Choosing the best single system for every recording, with the reference in hand, takes the calls from \val{vote/v3/gold58}\% to \val{vote/oracle_own/gold58}\% and the Malaysian meetings from \val{vote/v3/meet_gold}\% to \val{vote/oracle_own/meet_gold}\%. The models are wrong in the same places. On VoxConverse and the simulated conversations the ceiling is far lower, because one model suits a recording much better than another: there, choosing the model by the kind of recording gives more than a vote.

\section{Malaysian podcasts and version 4}
\label{sec:podcast}

Our fine-tune had heard Malaysian calls but no Malaysian meetings. A fifth round adds public Malaysian podcasts and talks, in Malay, English and Mandarin, in two forms. The first is pseudo-labelled by diarizers: 556 hours of 90-second windows in which our fine-tune and DiariZen find the same number of speakers and differ by less than 10\%. The second is 80 clips, four hours, annotated in-house with an audio model. The development and test meetings were annotated the same way. No channel of the development or test meetings is in either. Table~\ref{tab:podcast} gives the results.

\begin{table}[H]
\centering
\caption{Malaysian podcasts in the fine-tune of Nemotron-3-Diarization. DER (\%) at collar 0. The first two columns are Malaysian meetings: 40 clips each for development and test, annotated in-house with the audio model that also annotated the 80 training clips. CallHome: the mean of the five test halves. Version 3 is decoded with the same software as the other rows, a later one than in Table~\ref{tab:round4}. VoxConverse is not held out for any row. Bold: the best of each column.}
\label{tab:podcast}
\scriptsize
\setlength{\tabcolsep}{4pt}
\begin{adjustbox}{max width=\linewidth}
\begin{tabular}{lrrrrrrrrrr}
\toprule
\schead \scth{system} & \scth{dev.} & \scth{test} & \scth{calls} & \scth{CallHome} & \scth{AMI words} & \scth{Vox.} & \scth{sim.} & \scth{AliM.} & \scth{AIS-4} & \scth{RAMC} \\
\midrule
fine-tune v3 & 20.97 & 25.89 & 7.92 & 12.19 & 12.11 & 8.60 & \textbf{28.14} & 10.82 & \textbf{12.60} & 20.08 \\
\midrule
new mix, no podcasts & 20.65 & 26.44 & 7.94 & 12.19 & 11.75 & \textbf{8.39} & 28.67 & 10.62 & 13.95 & 20.91 \\
\ + 556 pseudo-labelled hours, clips at 2\% & 19.60 & 25.25 & 8.04 & \textbf{12.16} & 11.73 & 8.78 & 29.11 & 10.66 & 13.60 & 21.13 \\
\ + 80 annotated clips, at 5\% & 18.70 & 24.15 & \textbf{7.89} & 12.17 & 11.40 & 8.98 & 28.76 & \textbf{10.56} & 13.17 & 21.24 \\
\midrule
fine-tune v4 & \textbf{18.44} & \textbf{23.90} & 8.58 & 12.17 & \textbf{11.19} & 9.07 & 28.40 & 10.95 & 12.83 & \textbf{19.71} \\
\bottomrule
\end{tabular}
\end{adjustbox}
\end{table}

\textbf{Four annotated hours beat 556 pseudo-labelled hours.} The three middle rows share one recipe and differ in the podcasts. The clips lower DER on the test meetings from \val{r/meet_gold/nemotron3_nopodwise07/der}\% to \val{r/meet_gold/nemotron3_ear80wise07/der}\% (\val{bs/meet_gold/nemotron3_ear80wise07-nemotron3_nopodwise07/c0/diff} points, \val{bs/meet_gold/nemotron3_ear80wise07-nemotron3_nopodwise07/c0/lo} to \val{bs/meet_gold/nemotron3_ear80wise07-nemotron3_nopodwise07/c0/hi}). Pseudo-labels, with the same clips at a smaller share, reach \val{r/meet_gold/nemotron3_ps10wise07/der}\%. A diarizer passes on its own mistakes, and the windows where two systems agree are the easy ones.

\textbf{More clips should help further.} Table~\ref{tab:clips} trains with 20, 40 and 80 clips. Each doubling takes about 0.7 points off the development meetings, and the curve has not flattened. From 20 to 80 clips the gain is significant (\val{bs/meet_gold2/nemotron3_v2ear05wise07-nemotron3_v2clip20wise07/c0/diff} points, \val{bs/meet_gold2/nemotron3_v2ear05wise07-nemotron3_v2clip20wise07/c0/lo} to \val{bs/meet_gold2/nemotron3_v2ear05wise07-nemotron3_v2clip20wise07/c0/hi}); the last doubling alone is not (\val{bs/meet_gold2/nemotron3_v2ear05wise07-nemotron3_v2clip40wise07/c0/diff} points, \val{bs/meet_gold2/nemotron3_v2ear05wise07-nemotron3_v2clip40wise07/c0/lo} to \val{bs/meet_gold2/nemotron3_v2ear05wise07-nemotron3_v2clip40wise07/c0/hi}). False alarm has its gain by 40 clips. The last 40 mostly lower speaker confusion. Each point is one run with one draw of clips.

\begin{table}[H]
\centering
\caption{More annotated clips. Version 2's mix with 20, 40 or all 80 clips at the same 5\% share, blended with the released weights as version 3 is. The 40 development clips of Malaysian meetings, \% at collar 0. The last column is the difference in DER from version 3, with its 95\% interval.}
\label{tab:clips}
\footnotesize
\begin{adjustbox}{max width=\linewidth}
\begin{tabular}{lrrrrr}
\toprule
\schead \scth{clips} & \scth{DER} & \scth{missed} & \scth{false alarm} & \scth{confusion} & \scth{minus v3} \\
\midrule
0 (version 3) & 20.97 & 7.12 & 9.04 & 4.80 &  \\
20 & 20.25 & 7.55 & 7.82 & 4.88 & $-$0.72 ($-$1.93 to 0.50) \\
40 & 19.54 & 7.72 & 7.43 & 4.40 & $-$1.42 ($-$2.50 to $-$0.55) \\
80 & 18.83 & 7.43 & 7.73 & 3.67 & $-$2.14 ($-$4.30 to $-$0.49) \\
\bottomrule
\end{tabular}
\end{adjustbox}
\end{table}

\textbf{A better labeller helps, but adds little to the clips.} We labelled the podcasts again with a model trained on the clips. In training, the new labels beat the old ones on the development meetings (\val{bs/meet_gold2/nemotron3_v2earpodwise07-nemotron3_v2earoldwise07/c0/diff} points, \val{bs/meet_gold2/nemotron3_v2earpodwise07-nemotron3_v2earoldwise07/c0/lo} to \val{bs/meet_gold2/nemotron3_v2earpodwise07-nemotron3_v2earoldwise07/c0/hi}). Against the clips alone they gain nothing we can measure: \val{r/meet_gold2/nemotron3_v2earpodwise07/der}\% and \val{r/meet_gold2/nemotron3_v2ear05wise07/der}\%.

\textbf{Version 4} averages the weights of two models. One is version 3 plus the difference between the runs with and without the clips. The other trains on version 2's mix with the clips and the new podcast labels, and is blended with the released weights as version 3 was. We chose it among ten candidates on development sets. An earlier model trained on the clips had by then been scored on the test sets. On the test meetings version 4 has \val{r/meet_gold/nemotron3_earsoup2p/der}\% against \val{r/meet_gold/nemotron3_t2wise07_ctxbase/der}\% for version 3 (\val{bs/meet_gold/nemotron3_earsoup2p-nemotron3_t2wise07_ctxbase/c0/diff} points, \val{bs/meet_gold/nemotron3_earsoup2p-nemotron3_t2wise07_ctxbase/c0/lo} to \val{bs/meet_gold/nemotron3_earsoup2p-nemotron3_t2wise07_ctxbase/c0/hi}). The calls, CallHome, RAMC and the simulated conversations show no significant difference. The hand-marked calls' \val{bs/gold58/nemotron3_earsoup2p-nemotron3_t2wise07_ctxbase/c0/absdiff} points come from one clip of 58, where eight more seconds go to the wrong speaker. VoxConverse is worse by \val{bs/voxconverse/nemotron3_earsoup2p-nemotron3_t2wise07_ctxbase/c0/absdiff} points (\val{bs/voxconverse/nemotron3_earsoup2p-nemotron3_t2wise07_ctxbase/c0/lo} to \val{bs/voxconverse/nemotron3_earsoup2p-nemotron3_t2wise07_ctxbase/c0/hi}), and AliMeeting by \val{bs/alimeeting_test/nemotron3_earsoup2p-nemotron3_t2wise07_ctxbase/c0/absdiff}.

\textbf{Part of the gain may be the annotation.} The training clips and the test meetings were annotated with the same audio model. Most of the gain is false alarm, which falls from \val{r/meet_gold/nemotron3_t2wise07_ctxbase/der_fa}\% to \val{r/meet_gold/nemotron3_earsoup2p/der_fa}\% while missed speech rises from \val{r/meet_gold/nemotron3_t2wise07_ctxbase/der_miss}\% to \val{r/meet_gold/nemotron3_earsoup2p/der_miss}\%; speaker confusion moves from \val{r/meet_gold/nemotron3_t2wise07_ctxbase/der_conf}\% to \val{r/meet_gold/nemotron3_earsoup2p/der_conf}\%. Some of it can be that model's idea of where speech stops. Test meetings marked by a person would tell the two apart.

\FloatBarrier
\section{Channel labels}

\label{app:labels}

\textbf{The energy detector.} Each channel is band-passed to 80 to 3{,}800 Hz and its energy measured in 25 ms frames every 10 ms. The noise floor is the 10th percentile of the frame energies and the range is the 95th percentile minus the floor. A frame opens a segment above 0.40 of the range and holds it open above 0.30. A frame where the other channel is active and more than 10 dB louder is leakage and is removed. Gaps under 0.25 s are bridged, segments under 0.2 s dropped and each segment padded by 20 ms.

\begin{figure}[H]
\centering
\includegraphics[width=0.8\linewidth]{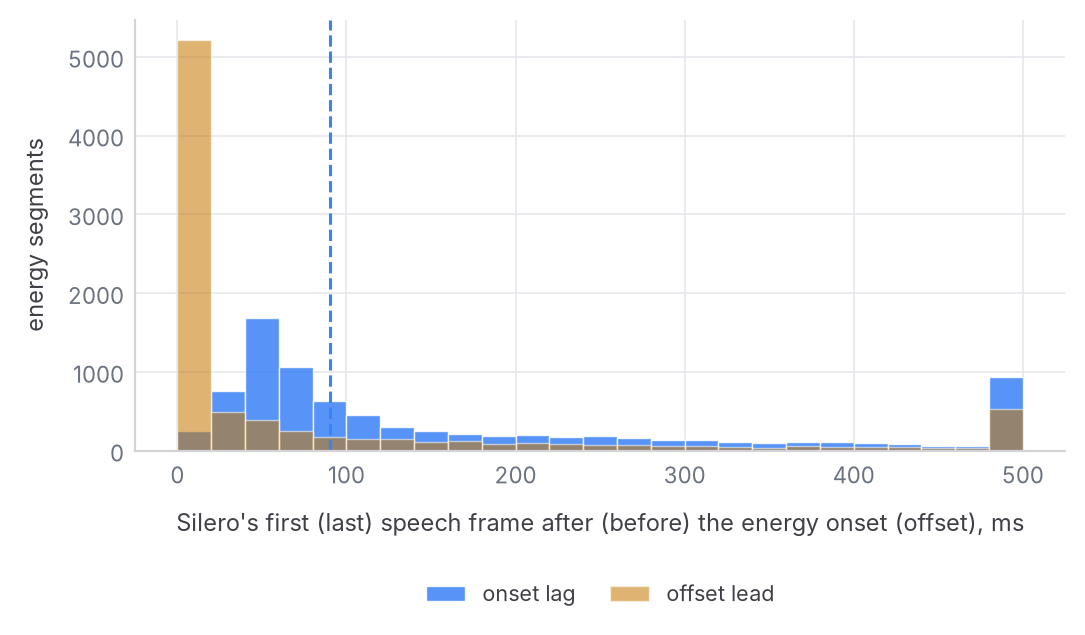}
\caption{Silero's timing against the energy detector on unlabelled training calls: how long after an energy onset its first speech frame comes (blue), and how long before an energy offset its last one (red). The dashed line is the median onset lag.}
\label{fig:silerolag}
\end{figure}

\textbf{The neural detector.} Silero VAD runs per channel at 8 kHz on 32 ms chunks, and a chunk is speech at a probability of at least 0.3. Figure~\ref{fig:silerolag} shows its timing against the energy detector. Its last frame agrees with the energy offset, a median of \val{lab/silero/off-ms} ms. A second sample of \val{lab/silero2/calls} calls puts the onset lag at \val{lab/silero2/lag-ms} ms.

\begin{figure}[H]
\centering
\includegraphics[width=0.8\linewidth]{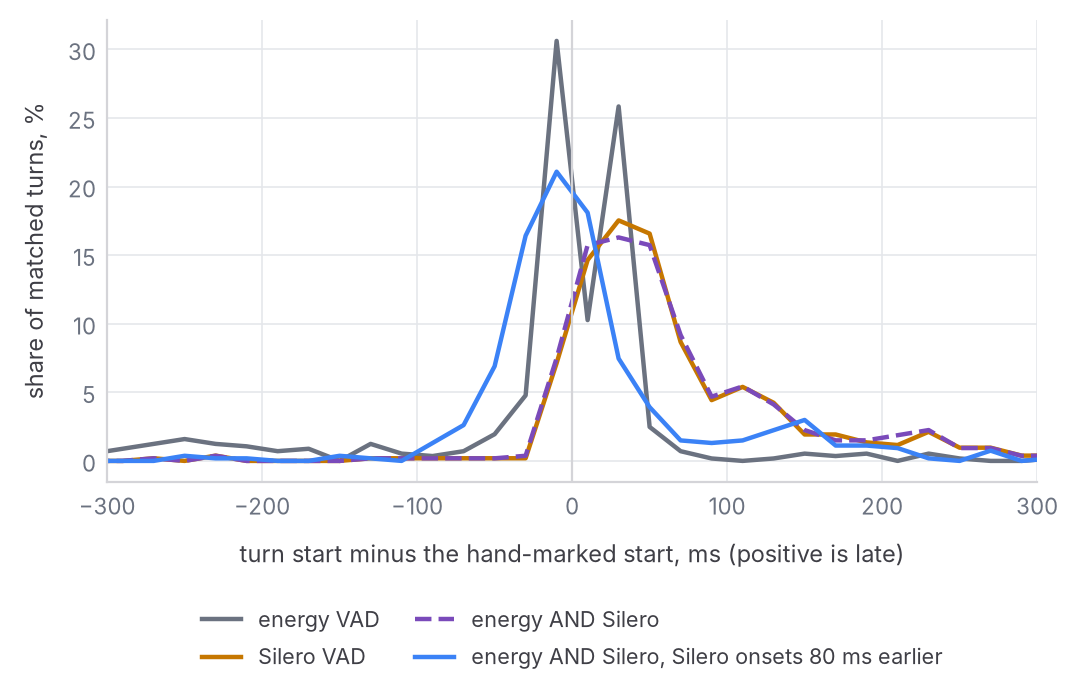}
\caption{Where label turns start against the hand-marked start, for turns matched one to one (IoU $\geq 0.3$). Silero and the plain intersection start a median 50 ms late. Moving Silero's onsets 80 ms earlier centres the intersection on the marks.}
\label{fig:labelstart}
\end{figure}

Figure~\ref{fig:labelstart} shows the effect on turn starts. With the correction the label's edges are within 10 ms of the hand marks at the median.

\textbf{Windows.} Window lengths are drawn from 15 to 30 s, 30 to 90 s, 90 to 240 s and 240 to 600 s with probabilities 0.30, 0.30, 0.25 and 0.15. Each cut moves to the nearest pause of both parties of at least 0.3 s.

\section{The simulator}

\label{app:sim}

Table~\ref{tab:simparams} lists every parameter.

\begin{table}[H]
\centering
\caption{The simulator and a clean voice's telephone line, parameter by parameter. $U(a, b)$: uniform; $p$: the probability that a stage runs. A line is either untouched, or band-limited only, or goes through the acoustics (when drawn), one of the two chains and the stages after them, in the order listed.}
\label{tab:simparams}
\footnotesize
\begin{tabularx}{\linewidth}{>{\raggedright\arraybackslash}p{9mm}>{\raggedright\arraybackslash}p{37mm}>{\raggedright\arraybackslash}X}
\toprule
\schead \scth{stage} & \scth{parameter} & \scth{value} \\
\midrule
plan & voices $N$ & 1: 5\%, 2: 35\%, 3: 15\%, 4: 10\%, 5--8: 20\%, 9--12: 10\%, 13--16: 5\% (uniform within a range) \\
 & where they come from & per conversation, each leg real with probability 0, 0.5 or 1, equally likely \\
 & length $L$ & $\max(U(20, 180)\,\mathrm{s},\ 7\,\mathrm{s} \times N)$; test: $\max(30\,\mathrm{s},\ 7\,\mathrm{s} \times N)$ \\
 & speaker weights $w$ & $\mathrm{Dirichlet}(1, \dots, 1)$ \\
 & a voice's turns & its leg's segments of 0.15 to 20 s, consecutive, from a random one \\
 & next voice & $\propto w$ among those that did not speak last; an unheard one once the floor passes $0.5\,L\,(k+1)/N$, $k$ voices heard \\
 & gap before a turn & $\mathcal{N}(0.25\,\mathrm{s}, 0.55\,\mathrm{s})$ after the end of the floor \\
 & overlap & at most 80\% of the shorter turn; a voice never overlaps itself (50 ms apart) \\
 & edges & 50 ms raised-cosine fades \\
 & silence & $U(0.2, 1.0)$ s before the first turn, $U(0.3, 1.5)$ s after the last \\
\midrule
line & untouched & 5\% \\
 & band limit and a real line's measured response only & 10\% \\
 & caller-side acoustics & $p = 0.5$: at most two of room response, background noise, echo, gain control, mains hum; then a handset response, $p = 0.5$ \\
 & telephone chain (80\% of the rest) & high-pass 200 to 350 Hz; ceiling 2.8 to 4.2 kHz at an 8, 11.025, 12 or 16 kHz bottleneck; GSM 60\%, $\mu$-law 25\%, none 15\%; MP3 at 16 to 40 kbit/s; white line noise at 8 to 28 dB SNR, $p = 0.85$; packet loss, $p = 0.3$ \\
 & generic chain (the other 20\%) & reverberation (RT60 0.1 to 0.7 s), $p = 0.3$; noise at $-$5 to 20 dB SNR, $p = 0.5$; band limit by resampling to 4 to 12 kHz, $p = 0.5$; clipping, $p = 0.5$; MP3, $p = 0.5$; packet loss, $p = 0.3$ \\
 & after either chain & second codec $p = 0.5$; packet-loss concealment $p = 0.4$; comfort noise $p = 0.3$; a real line's measured response, last, $p = 0.5$ \\
 & severity & noise level, ceiling and high-pass corner from quantiles of real call legs; uniform ranges with $p = 0.15$ \\
 & alignment & cross-correlation at 0.3 to 3 kHz over lags of $-$20 to $+$300 ms; redrawn below a peak of 0.3, three times, then the measured response alone \\
\midrule
mix & line level & speech RMS at $-20 \pm 6$ dB (uniform) of full scale \\
 & voices sharing a line & 0 to 8 dB apart, one degradation over their sum \\
 & noise bed & call-centre noise 25 to 50 dB below the median line (babble 35 to 50), band-limited to 0.3 to 3.4 kHz with $p = 0.7$; hiss 40 to 60 dB below (clean twin: 60 dB) \\
 & output & 16 kHz mono, peak at $0.9\,U(0.3, 1.0)$ of full scale, 16-bit FLAC \\
\bottomrule
\end{tabularx}
\end{table}

\textbf{Turn by turn.} The planner places one turn at a time.

\begin{enumerate}
\item Each voice's queue is its leg's segments of 0.15 to 20 s in their original order, starting from a random segment and wrapping around.
\item The timeline opens with 0.2 to 1 s of silence. The end of the floor, $e$, is the latest end of any turn placed so far.
\item The next voice is drawn by its weight among the voices with turns left, leaving out the one that spoke last. With $k$ voices heard so far, an unheard voice is taken instead once $e$ passes $0.5\,L\,(k+1)/N$, so every voice enters by the middle of the conversation.
\item The turn starts at $\max(e + g,\ e_v + 0.05\,\mathrm{s})$, where $g \sim \mathcal{N}(0.25\,\mathrm{s}, (0.55\,\mathrm{s})^2)$ and $e_v$ is the end of the voice's own previous turn. A negative $g$ is an overlap, clipped at 80\% of the shorter of the two turns.
\item The segment is cut from its leg, faded over 50 ms at both ends and added to the voice's own track. Its label is the source segment's span, moved to that start.
\item The planner stops once $e$ passes the length $L$ or every queue is empty.
\end{enumerate}

\begin{figure}[H]
\centering
\includegraphics[width=0.8\linewidth]{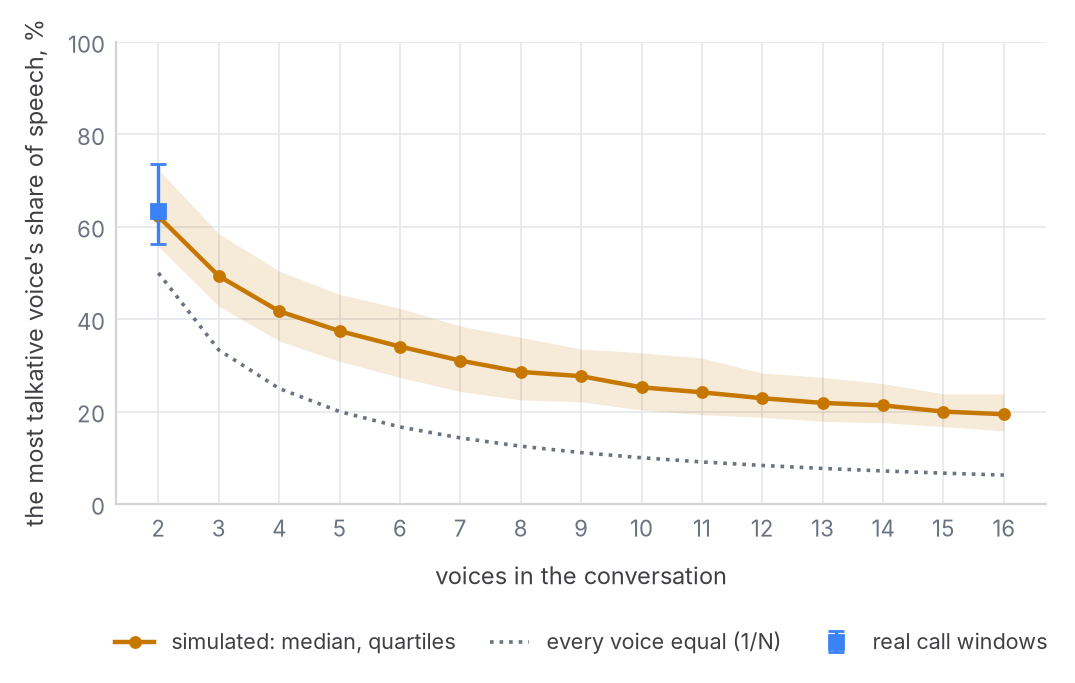}
\caption{The most talkative voice's share of a conversation's speech, by the number of voices: simulated conversations (median and quartiles), an equal share, and the real call windows.}
\label{fig:simdominance}
\end{figure}

\textbf{Who talks most.} Each voice gets a weight from a flat Dirichlet distribution, so a few voices dominate (Figure~\ref{fig:simdominance}). With two voices the more talkative holds a median \val{simfig/dom/sim/2}\% of the speech, against \val{simfig/dom/real/2}\% in the real call windows. With sixteen the most talkative still holds \val{simfig/dom/sim/16}\%.

\begin{figure}[H]
\centering
\includegraphics[width=0.8\linewidth]{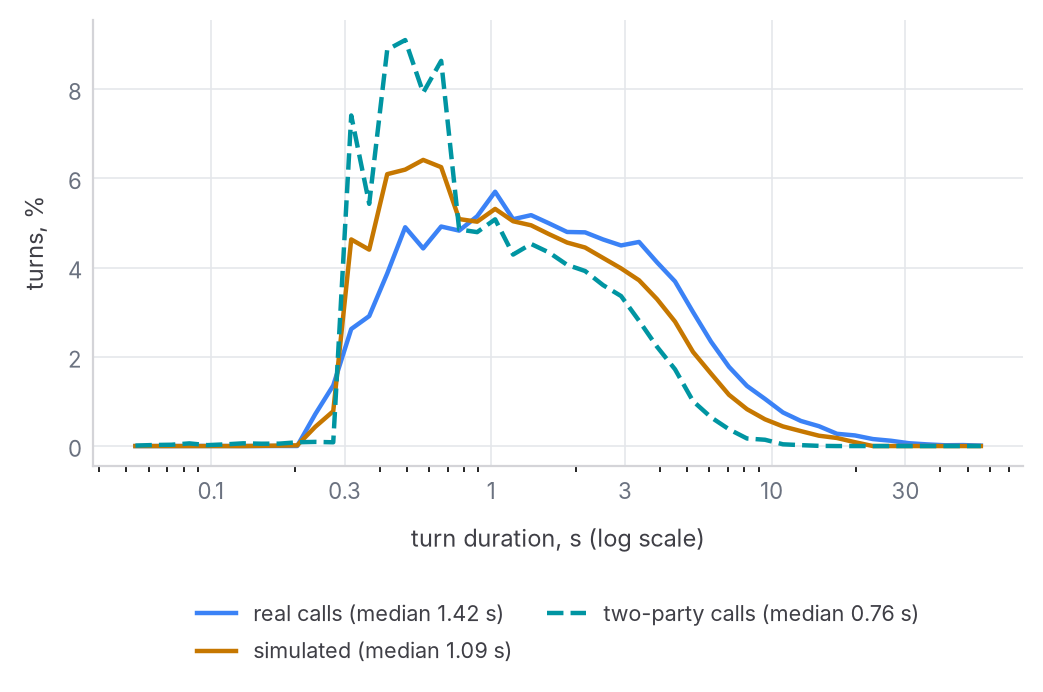}
\caption{Turn durations (log scale) in the real call windows, the simulated conversations and the synthetic two-party calls.}
\label{fig:simturndur}
\end{figure}

\textbf{Turn lengths and overlap.} The turns are real segments, so their lengths follow their sources (Figure~\ref{fig:simturndur}): a median of \val{simfig/dur/sim/median} s, against \val{simfig/dur/real/median} s in the real call windows. Overlap is a median \val{simfig/ov/sim/2}\% of the speech with two voices, against \val{simfig/ov/real/2}\% real, and \val{simfig/ov/sim/16}\% with sixteen.

\textbf{The line.} Five per cent of lines stay clean and a tenth get only a band limit and a real line's measured response. Half of the others first pass a caller-side stage: room response, background noise, echo, gain control or mains hum, then a handset microphone. Four in five then go through a telephone chain: a high-pass at 200 to 350 Hz, a band ceiling between 2.8 and 4.2 kHz, GSM or $\mu$-law coding, MP3 at 16 to 40 kbit/s, line noise and packet loss. The rest go through a generic chain of reverberation, noise, band-limiting, clipping and coding. Noise level, band ceiling and high-pass corner are drawn from tables fitted to real call legs. Cross-talk and babble are off: they add unlabelled talkers.

\begin{figure}[H]
\centering
\includegraphics[width=0.8\linewidth]{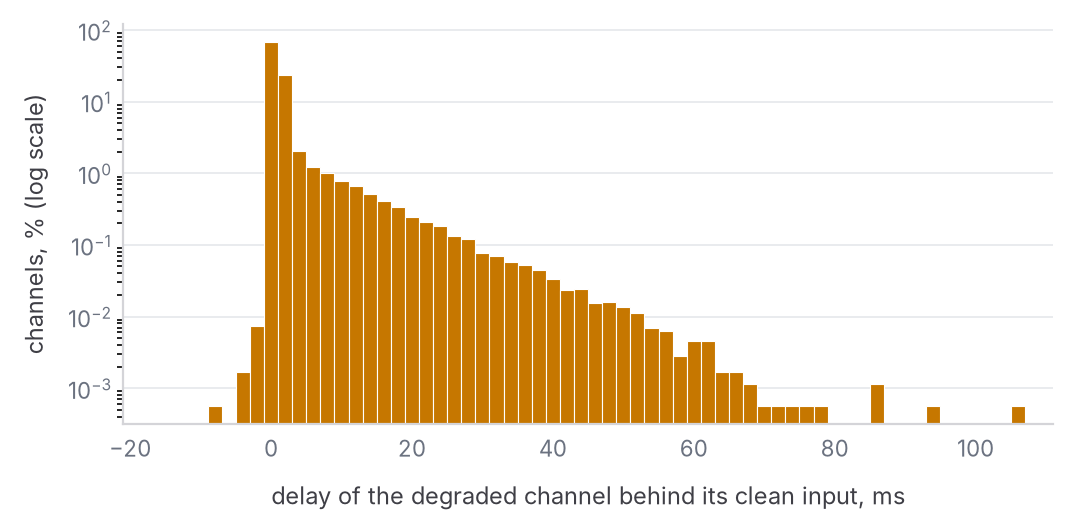}
\caption{How far each degraded channel trails its clean input, in 2 ms bins (log scale). The alignment removes this delay before mixing.}
\label{fig:simlag}
\end{figure}

\textbf{Delay.} \val{simfig/lag/zero-pct}\% of degraded channels come out aligned to the sample, \val{fig/lag/late-pct}\% more than 5 ms late, and the latest \val{fig/lag/max} ms (Figure~\ref{fig:simlag}). Each track is aligned back by cross-correlation in the 300 to 3{,}000 Hz band. A draw whose correlation peak is under 0.3 is redrawn.

\begin{figure}[H]
\centering
\includegraphics[width=0.8\linewidth]{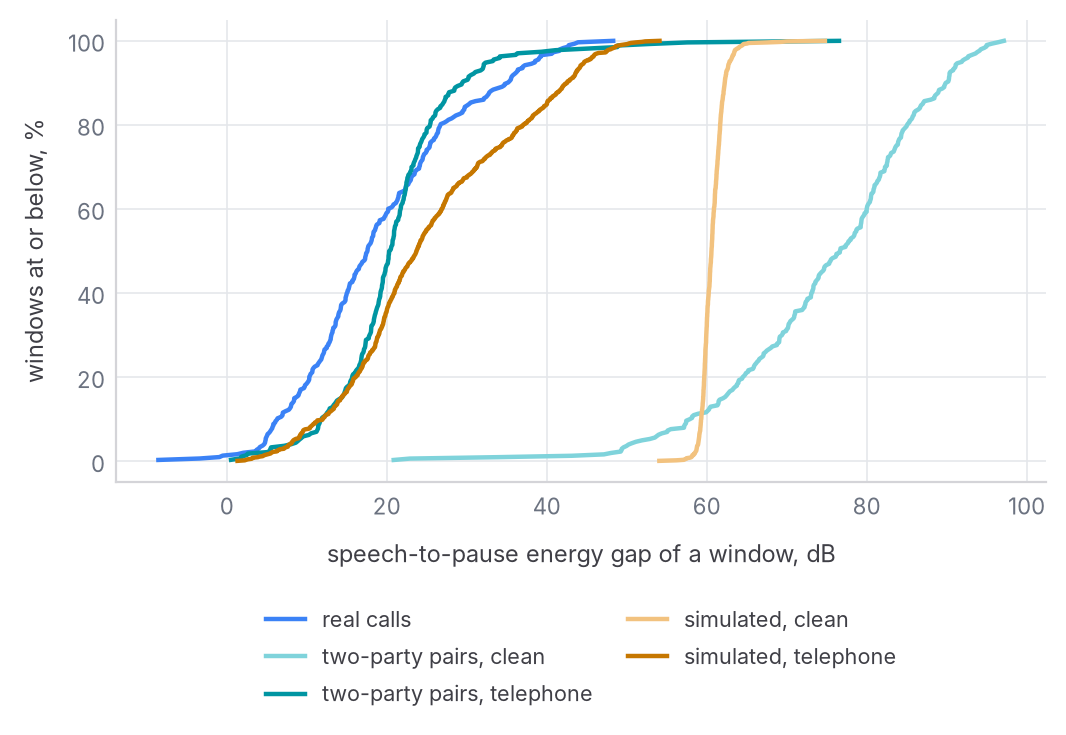}
\caption{Speech-to-pause energy gap per window: the energy inside labelled turns over the energy outside them.}
\label{fig:gaps}
\end{figure}

\begin{figure}[H]
\centering
\includegraphics[width=0.8\linewidth]{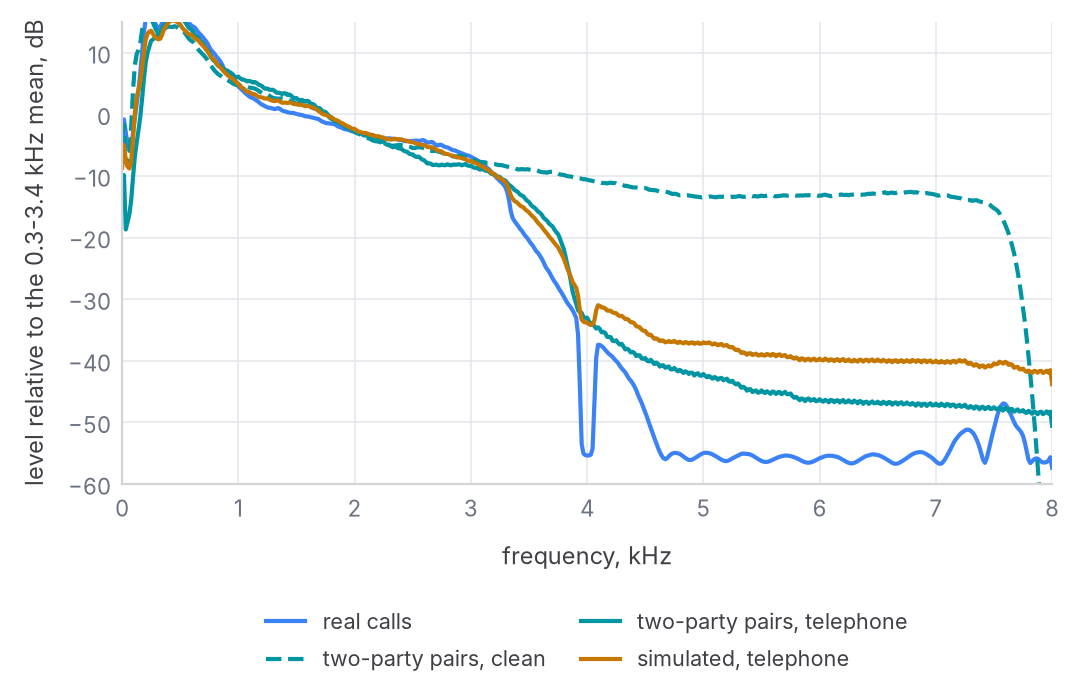}
\caption{Long-term average spectrum of speech, each normalised to its 0.3 to 3.4 kHz mean.}
\label{fig:ltas}
\end{figure}

\textbf{Level and noise.} Each line's speech sits at $-20 \pm 6$ dB of full scale. The noise bed is call-centre noise in the telephone band, 25 to 50 dB below the speech, plus hiss 40 to 60 dB below. Figure~\ref{fig:gaps} compares the speech-to-pause gap with the real calls, and Figure~\ref{fig:ltas} the spectrum. Below 3.4 kHz the simulated speech follows the real calls within a few decibels.

\begin{figure}[H]
\centering
\includegraphics[width=0.85\linewidth]{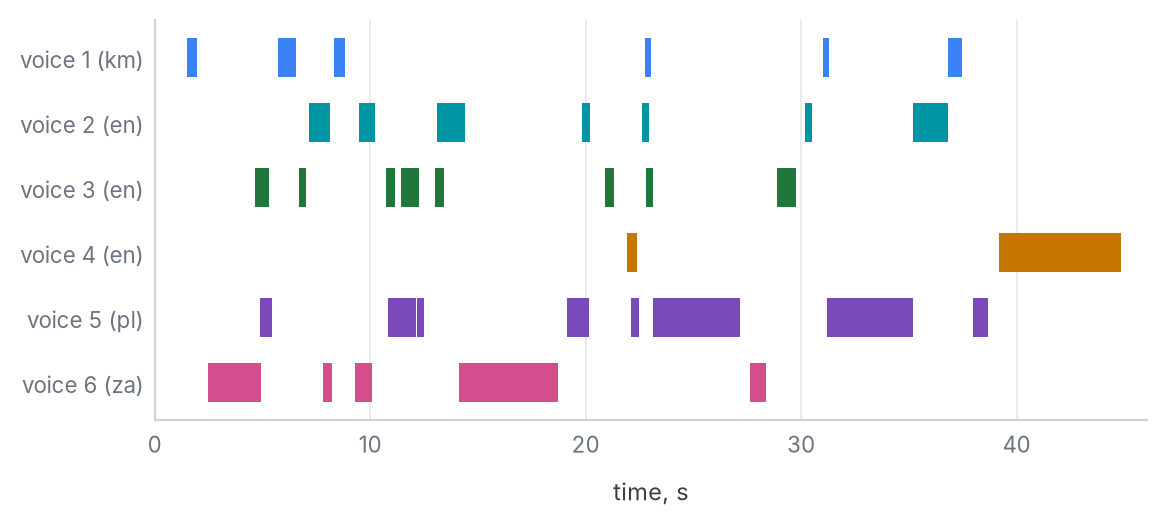}
\caption{One held-out simulated conversation of six voices. Each bar is a turn, and each turn's span is its label.}
\label{fig:timeline}
\end{figure}

\begin{figure}[H]
\centering
\includegraphics[width=0.85\linewidth]{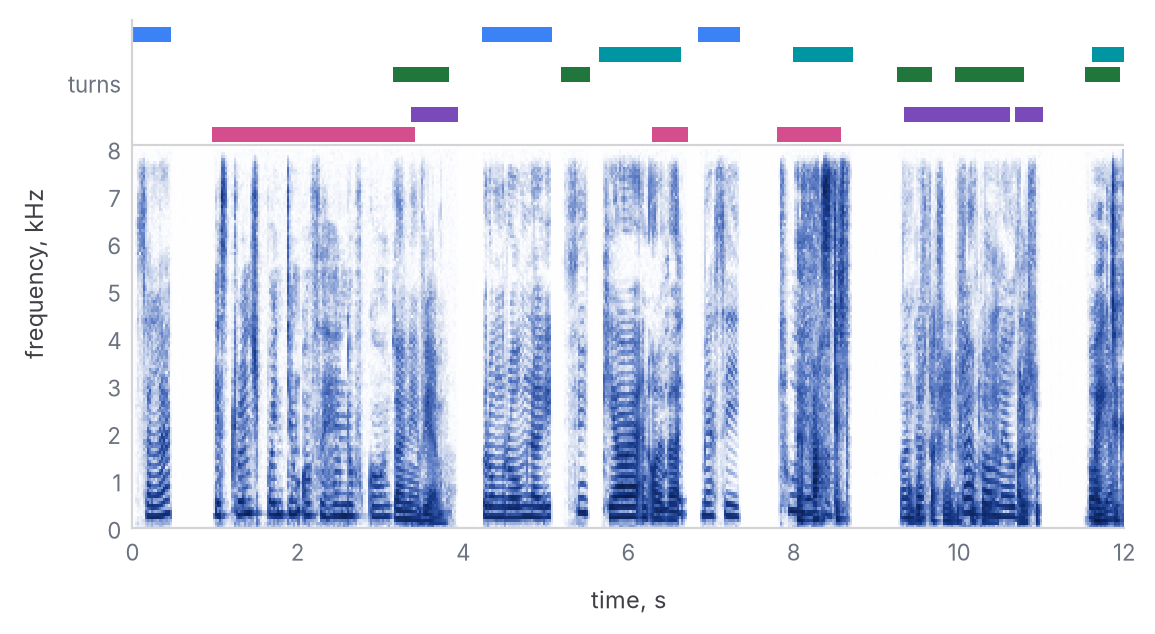}
\caption{Twelve seconds of that conversation without telephone lines: spectrogram, 0 to 8 kHz, with the turns above it.}
\label{fig:simspecclean}
\end{figure}

\begin{figure}[H]
\centering
\includegraphics[width=0.85\linewidth]{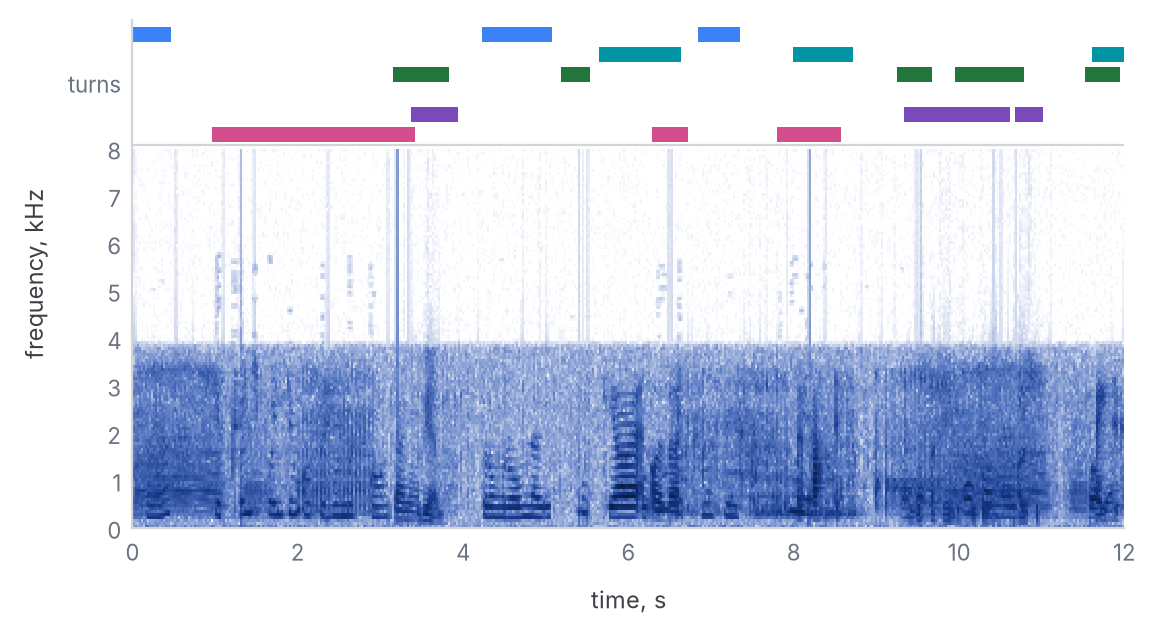}
\caption{The same twelve seconds through the voices' own telephone lines, with the noise bed: what the model hears.}
\label{fig:simspectel}
\end{figure}

\textbf{One conversation.} Figure~\ref{fig:timeline} is the plan of one held-out conversation of six voices. Figures~\ref{fig:simspecclean} and~\ref{fig:simspectel} show twelve seconds of it, clean and through its lines.

\textbf{Shared lines.} For the remedy of Section~\ref{sec:reschannel} a later render deals a conversation's clean voices onto fewer lines than voices, at 0 to 8 dB from each other, and degrades each line once over the sum of its voices. \val{sh/shared-pct}\% of its \val{sh/convs} conversations have a shared line.

\section{More results}

\label{app:more}

\begin{figure}[H]
\centering
\includegraphics[width=0.8\linewidth]{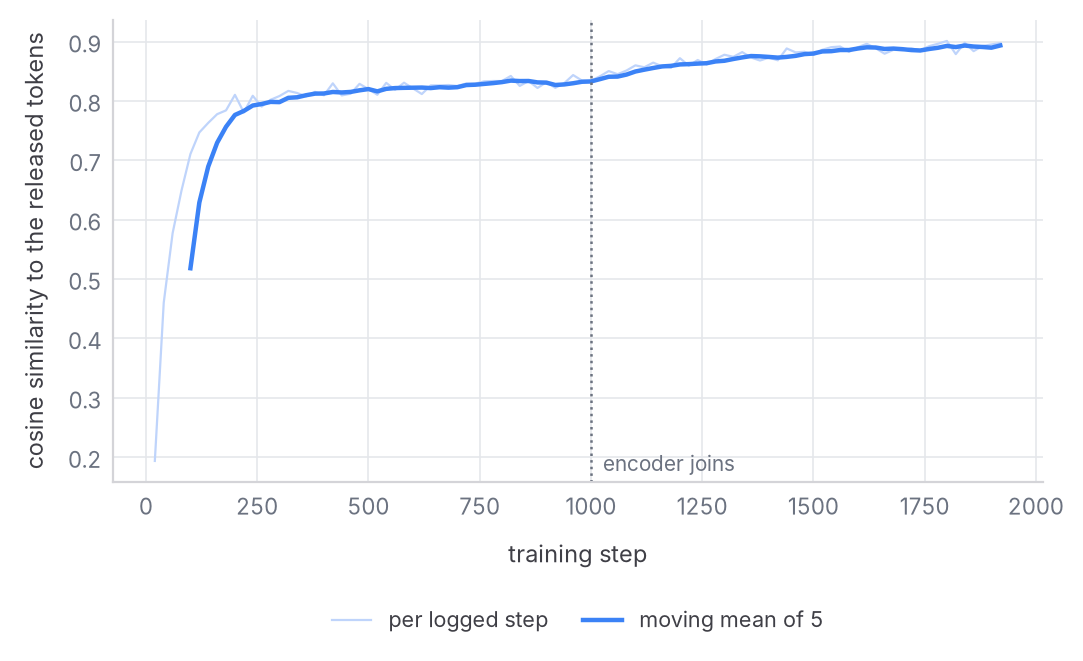}
\caption{Encoder distillation: cosine similarity between the student's audio tokens and the released model's. The dotted line marks where the encoder starts training.}
\label{fig:distill}
\end{figure}

\textbf{Distillation.} The cosine between the student's audio tokens and the released model's climbs to 0.83 while the adaptor trains alone and to 0.9 once the encoder joins (Figure~\ref{fig:distill}).

\textbf{Telephone and clean.} Table~\ref{tab:robust} has the numbers behind Figure~\ref{fig:robust}.

\begin{table}[H]
\centering
\caption{The held-out simulated conversations rendered twice: every clean voice through its own telephone line, and the same plans, voices and gains with no line at all (real call legs stay as recorded in both). DER at collar 0, all 800 conversations.}
\label{tab:robust}
\footnotesize
\begin{adjustbox}{max width=\linewidth}
\begin{tabular}{lrrr}
\toprule
\schead \scth{system} & \scth{clean} & \scth{telephone} & \scth{cost} \\
\midrule
pyannote community-1 & 51.55 & 57.36 & $+5.81$ \\
3D-Speaker, CAM++ (Alibaba) & 52.88 & 53.94 & $+1.06$ \\
DiariZen (WavLM-large, pruned) & 44.37 & 51.19 & $+6.81$ \\
Nemotron-3-Diarization (NVIDIA) & 38.55 & 41.84 & $+3.29$ \\
MOSS-Transcribe-Diarize 0.9B, released & 38.14 & 47.56 & $+9.42$ \\
ours (large-v3) & 13.68 & 12.67 & $-1.01$ \\
ours (large-v3), + shared lines & 12.39 & 12.40 & $+0.01$ \\
ours (large-v3), + AMI/VoxConverse train & 12.53 & 12.89 & $+0.36$ \\
ours (large-v3), relabelled calls & 13.18 & 13.26 & $+0.08$ \\
ours (large-v3), merged, version 1 & 12.68 & 13.45 & $+0.77$ \\
ours (large-v3), merged, relabelled at half & 12.63 & 13.15 & $+0.52$ \\
Nemotron-3-Diarization, fine-tuned on our data & 27.52 & 27.34 & $-0.18$ \\
\bottomrule
\end{tabular}
\end{adjustbox}
\end{table}

\begin{figure}[H]
\centering
\includegraphics[width=0.85\linewidth]{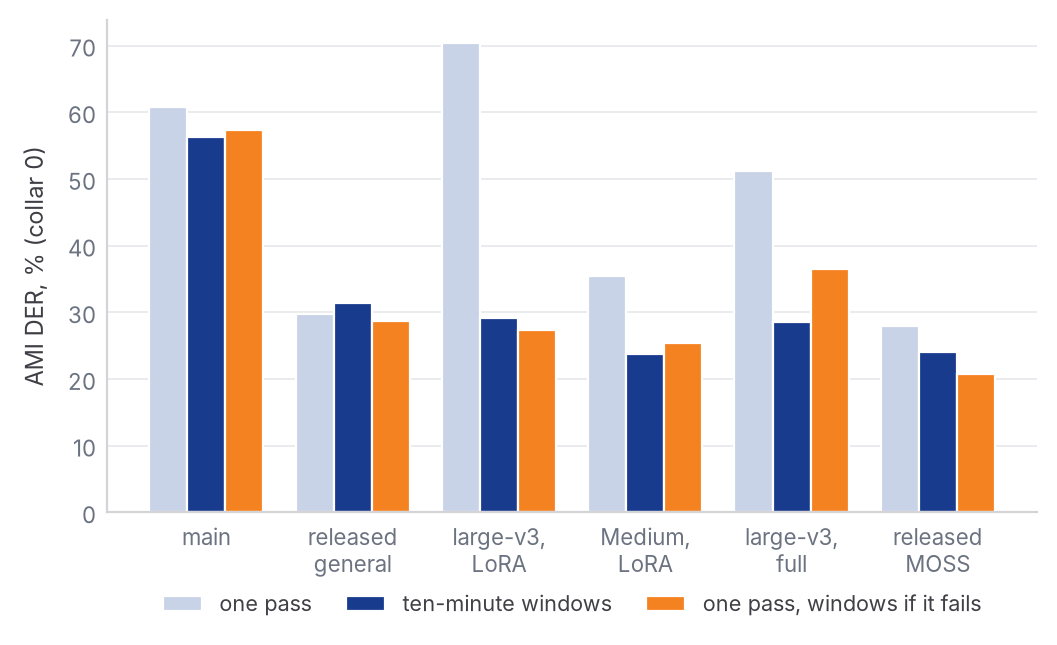}
\caption{AMI's meetings decoded in one pass, in ten-minute windows with speakers linked across them, and in one pass with a fallback to windows where it fails.}
\label{fig:windowed}
\end{figure}

\textbf{Windows.} Figure~\ref{fig:windowed} shows AMI decoded three ways.

\begin{figure}[H]
\centering
\includegraphics[width=0.85\linewidth]{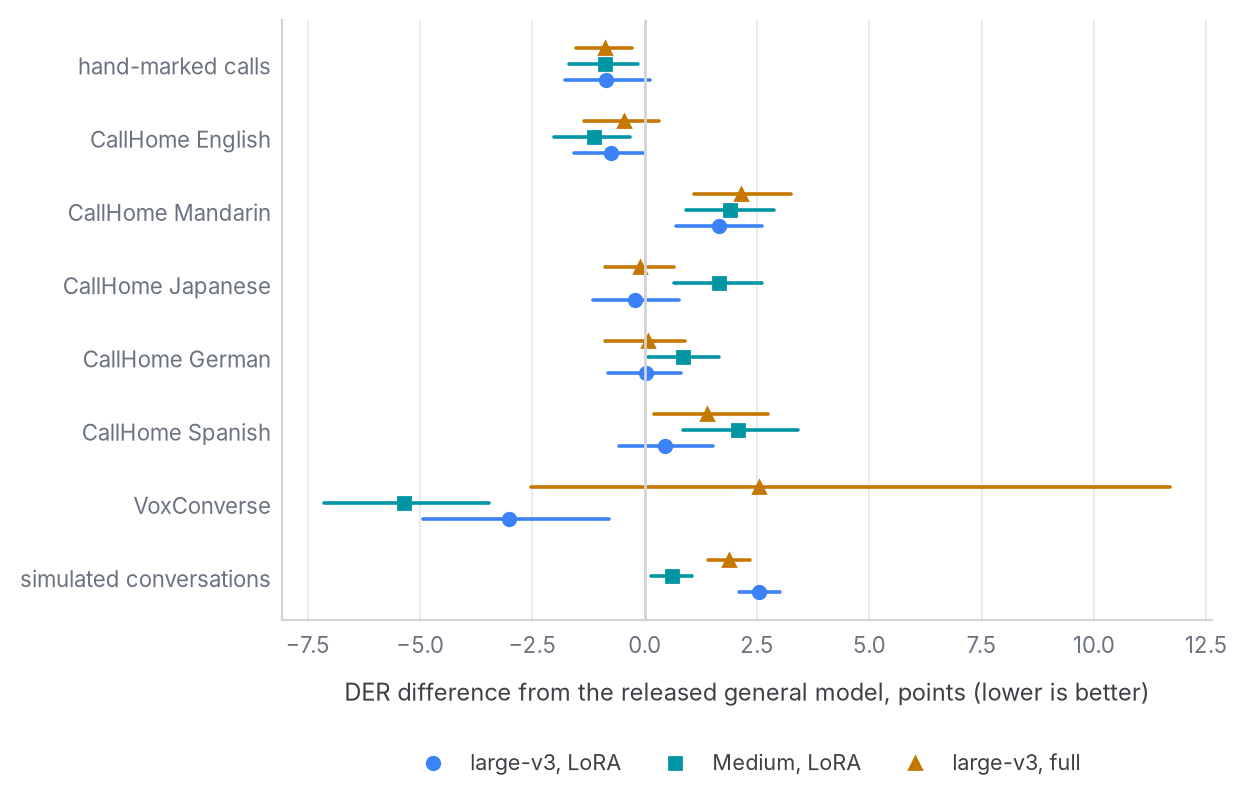}
\caption{The final recipe's arms against the general model: DER difference (collar 0) with its 95\% interval.}
\label{fig:final}
\end{figure}

\begin{figure}[H]
\centering
\includegraphics[width=0.85\linewidth]{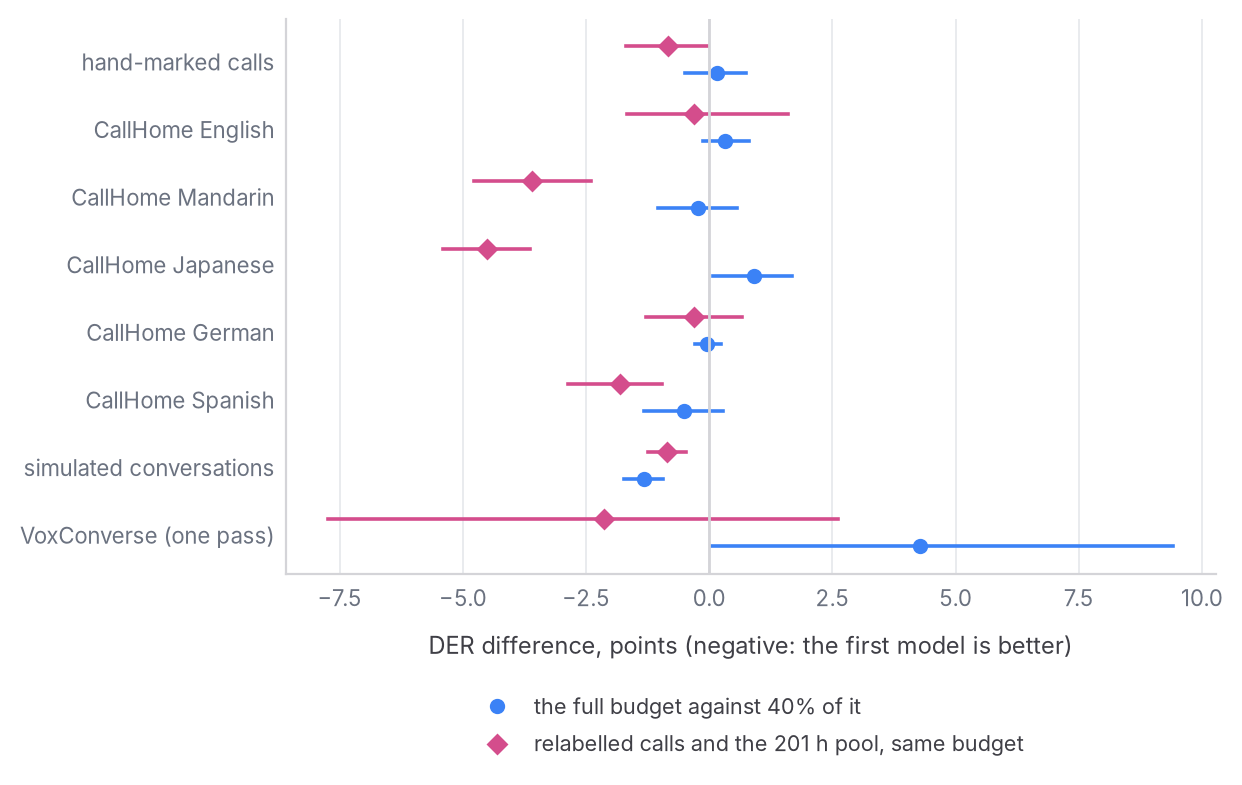}
\caption{The full budget against the final recipe's 40\%, and the relabelled calls against the full budget: DER difference (collar 0) with its 95\% interval.}
\label{fig:full}
\end{figure}

\textbf{The final recipe and the full budget.} Figures~\ref{fig:final} and~\ref{fig:full} show Tables~\ref{tab:final} and~\ref{tab:full} as differences.

\begin{figure}[H]
\centering
\includegraphics[width=0.85\linewidth]{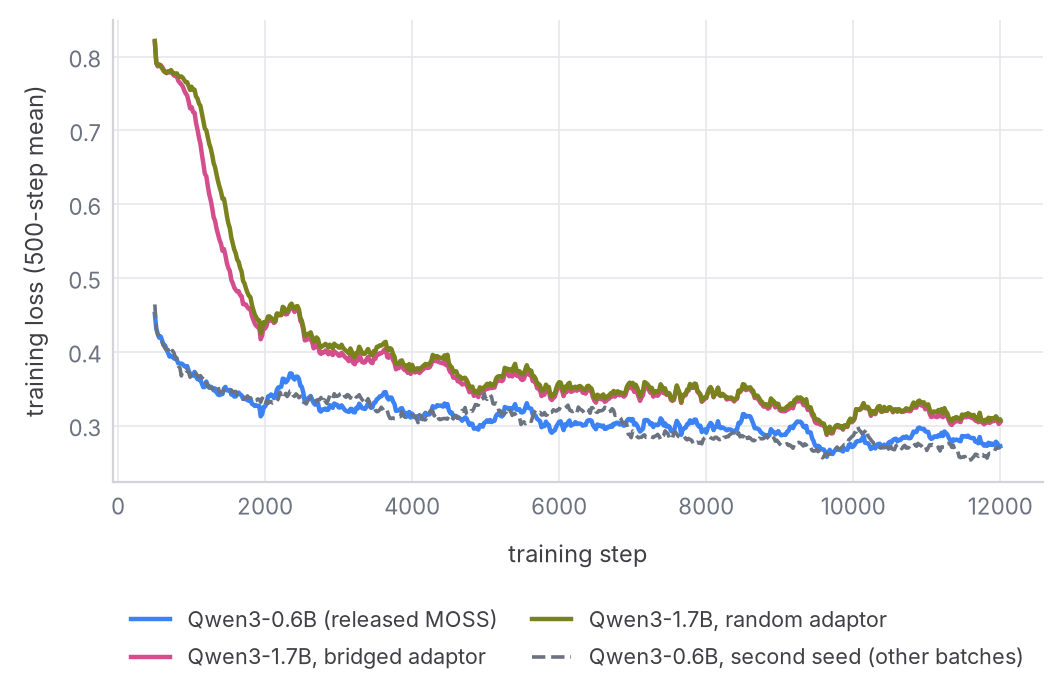}
\caption{Training loss, averaged over 500 steps, of the 0.6B and 1.7B language models on the same batches, and of the 0.6B arm's second seed on other batches.}
\label{fig:q17loss}
\end{figure}

\textbf{The larger language model.}\label{app:q17} The new adaptor maps to Qwen3-1.7B's 2{,}048-wide embeddings. To give it a start we fit an affine map from the 0.6B model's input embeddings to the 1.7B model's over their shared vocabulary, and train the adaptor alone for 1{,}500 steps to put each audio token where the map sends it. A second copy keeps a random adaptor (Table~\ref{tab:qwen17}). On the same batches the 1.7B model starts at \val{q17/loss/first-ratio} times the 0.6B model's loss and ends \val{q17/loss/last-excess}\% above it (Figure~\ref{fig:q17loss}).

\begin{table}[H]
\centering
\caption{The language model scaled from Qwen3-0.6B to Qwen3-1.7B: the large-v3 encoder trained in full, LoRA on the language model, the final recipe's data and budget. A second seed of the 0.6B arm measures run-to-run noise. DER at collar 0; AMI and VoxConverse with the fallback to windows; $^{*}$: the paired bootstrap interval of the difference from the first 0.6B row excludes zero; \emph{budget}: CallHome recordings, of 644, whose one pass hit its token budget.}
\label{tab:qwen17}
\footnotesize
\begin{adjustbox}{max width=\linewidth}
\begin{tabular}{lrrrrrrrrrr}
\toprule
\schead \scth{model} & \scth{calls} & \scth{eng} & \scth{zho} & \scth{jpn} & \scth{deu} & \scth{spa} & \scth{AMI} & \scth{Vox.} & \scth{sim.} & \scth{budget} \\
\midrule
Qwen3-0.6B (released MOSS) & 9.70 & 15.29 & 18.30 & 20.93 & 15.18 & 22.53 & 27.41 & 17.24 & 15.44 & 0 \\
Qwen3-0.6B, second seed & 9.49 & 15.08 & 18.14 & 20.94 & 15.07 & 22.12 & 27.29 & 16.88 & 15.40 & 0 \\
Qwen3-1.7B, bridged adaptor & 9.53 & 25.74$^{*}$ & 30.15$^{*}$ & 35.38$^{*}$ & 24.19$^{*}$ & 33.54$^{*}$ & 59.14 & 41.55 & 26.70$^{*}$ & 18 \\
Qwen3-1.7B, random adaptor & 10.08 & 30.89$^{*}$ & 33.72$^{*}$ & 49.91$^{*}$ & 26.88$^{*}$ & 39.69$^{*}$ & 46.83 & 36.88 & 29.76$^{*}$ & 80 \\
\bottomrule
\end{tabular}
\end{adjustbox}
\end{table}

\begin{figure}[H]
\centering
\includegraphics[width=0.85\linewidth]{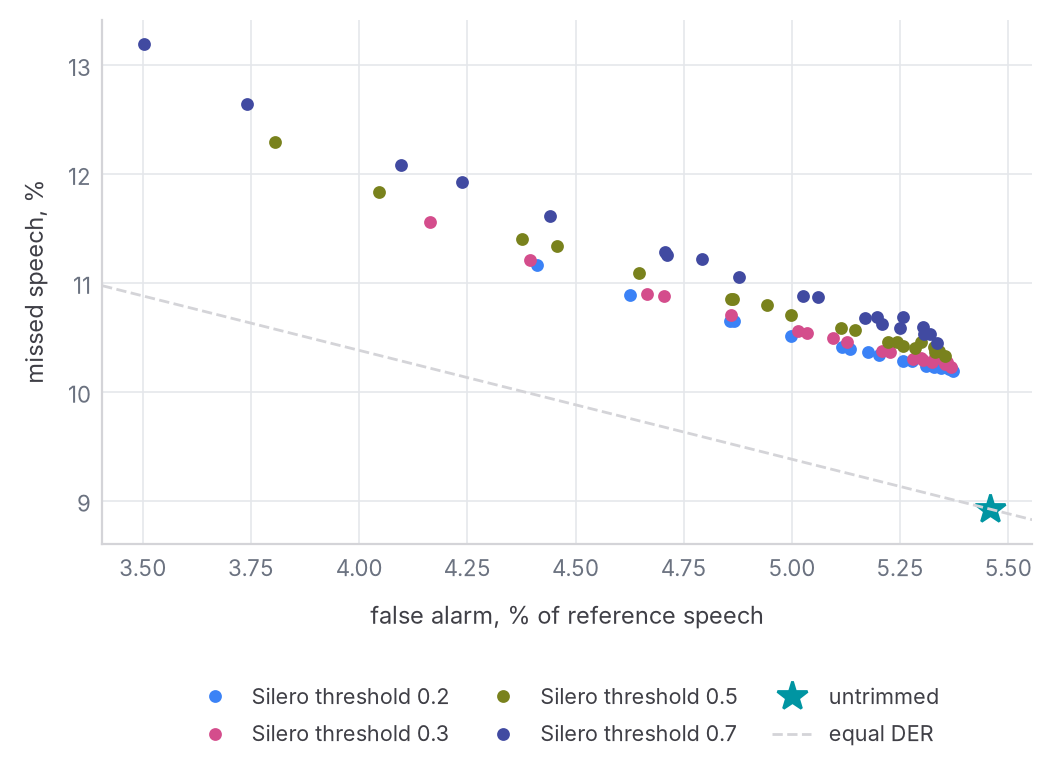}
\caption{Trimming the general model's turns to Silero's speech on CallHome English: missed speech against false alarm for every setting, the untrimmed output, and the line of equal DER through it. Every setting lies above the line.}
\label{fig:trim}
\end{figure}

\textbf{Trimming.}\label{app:trim} Figure~\ref{fig:trim} shows every trimming setting on CallHome English. Silero misses quiet telephone speech that CallHome marks. Even tuned on each test set itself, trimming improves none of the \val{trim/sets-n} sets.

\FloatBarrier
\section{Limitations}

\textbf{A small, private target test.} The 58 clips cannot be released, and they separate our models from the strongest baselines with a collar but not always at collar 0. The public results can be checked. Silero's threshold and the relabelling detector were chosen on these clips.

\textbf{Labels set the convention.} The model bridges short pauses and pads turns as its channel labels do. That costs false alarm against finer references such as CallHome's. The second round moves it by training on half of CallHome. That model is not zero-shot on CallHome: it has heard other recordings of the corpus, as Nemotron-3-Diarization may have. It also loses \val{r2/cost/vox} points on VoxConverse.

\textbf{Voices on one channel.} Real meeting and broadcast speech recovers most of the separation our fine-tuning removed, not all. It also makes AMI and VoxConverse in-domain for those models, as they are for DiariZen and Nemotron-3-Diarization.

\textbf{Baselines trained on our tests.} Nemotron-3-Diarization trained on VoxConverse's test set and on CALLHOME conversations that may include our test calls. Every version of our fine-tune starts from that training, and so does eDIAR: none of their VoxConverse numbers is held out.

\textbf{Two changes in one run.} The relabelled run changes the labels and the shared-channel pool together. The Nemotron control separates the labels. No run separates the pool.

\textbf{Capacity and length.} The speaker-count test comes from our own simulator. No simulated conversation held more than sixteen voices, and no training window ran past forty minutes.

\textbf{Missed speech on meetings.} Checking the speakers leaves AMI behind DiariZen on missed speech, which the model leaves out even on meetings it trained on. The check's thresholds were chosen on one meeting corpus and on halves of VoxConverse.

\textbf{Public held-out tests are Mandarin.} The three public held-out test sets are Mandarin meetings and conversations. The released Nemotron-3-Diarization leads the meetings. On the phone conversations DiariZen, which trained on that corpus, has \val{r/ramc_test/diarizen/der}\% against \val{r/ramc_test/long_soup3_refine/der}\% for our merged model, and against \val{r/ramc_test/long_soup3_refine_flat/der}\% once our output is rewritten in the corpus's convention. Our Malaysian meetings, the one held-out test in Malay and English, are annotated in-house with an audio model, the one that annotated version 4's training clips, and not by a person.

\textbf{Two meeting references.} Forced alignment misses words: Silero hears speech in \val{tt/tight2/ami/unlabelled}\% of AMI's audio that its word reference leaves out. Which of the two AMI references is right depends on what a diarizer is for.

\textbf{One seed for most runs.} A second seed moved DER by at most \val{seed/tel_max} points on the telephone sets. Smaller differences between other arms could be noise. One second-round run stopped at half its steps and went on from its checkpoint with a fresh optimizer.

\section{Conclusion}

A diarizer that writes its output as text can be adapted to telephone calls. With a distilled Whisper large-v3 encoder, measured channel labels and simulated conversations of up to sixteen voices, MOSS-Transcribe-Diarize goes from \val{r/gold58/moss_base/der}\% to \val{r/gold58/ours/der}\% DER on the hand-marked calls. Relabelled calls and averaged checkpoints take it to \val{r/gold58/merge_soup5/der}\%. A second round, with voted labels and half of CallHome, takes it to \val{r2/best/gold/der}\% and \val{r2/best/gain-lo} to \val{r2/best/gain-hi} points closer on CallHome. A third, with windows of up to forty minutes, and a check of the speakers after decoding take VoxConverse from \val{r/voxconverse/vote_conv_x3_win/der}\% to \val{r/voxconverse/long_soup3_refine/der}\%, level with DiariZen.

A fourth round labels meetings by their words, the convention NVIDIA scores AMI on, and takes our fine-tune of Nemotron-3-Diarization, blended back with the released weights, to \val{r/gold58/nemotron3_t2wise07/der}\% on the calls and below the released model on every CallHome language. With the speaker check it has \val{r/voxconverse/nemotron3_t2wise07_refine/der}\% on VoxConverse, which it is not held out from. A fifth round adds Malaysian podcasts: eighty clips annotated in-house take it from \val{r/meet_gold/nemotron3_t2wise07_ctxbase/der}\% to \val{r/meet_gold/nemotron3_earsoup2p/der}\% on Malaysian meetings, more than hundreds of pseudo-labelled hours did.

Four lessons reach beyond this model. Labels made from channels can be measured before training. Data in which every speaker has a channel teach a model to tell speakers apart by channel, so shared-channel speech has to be in the mix. A benchmark's reference is a convention, and a ranking can flip with it: score both before comparing. And data beat scale: a larger encoder, a larger language model and longer training each buy less, while the same data took Nemotron-3-Diarization from \val{r/gold58/nemotron3/der}\% to \val{r/gold58/nemotron3_ft/der}\%.

We release five models under the Apache License 2.0. \texttt{Who-Spoke-When-Over-the-Phone-} begins each name, and the suffix is below.

\begin{itemize}
\item \href{https://huggingface.co/Scicom-intl/Who-Spoke-When-Over-the-Phone-Whisper-Large-V3-Merged}{\texttt{Whisper-Large-V3-Merged}}: our default. Its version 3 is the third round's model. The second round's model, which has heard half of CallHome, is revision \texttt{v2}, and the five-way average \texttt{v1}.
\item \href{https://huggingface.co/Scicom-intl/Who-Spoke-When-Over-the-Phone-Nemotron-3-Diarization}{\texttt{Nemotron-3-Diarization}}: the fine-tune on our data. The weights it starts from came under the OpenMDW licence, and a copy is included. Version 4 is the fifth round's model, for Malaysian meetings, with \texttt{diarize\_nemo.py} for the speaker check. Version 3, the fourth round's, is revision \texttt{v3} and does better on broadcasts; versions 2 and 1 are \texttt{v2} and \texttt{v1}.
\item \href{https://huggingface.co/Scicom-intl/Who-Spoke-When-Over-the-Phone-Whisper-Large-V3}{\texttt{Whisper-Large-V3}}: the general model.
\item \href{https://huggingface.co/Scicom-intl/Who-Spoke-When-Over-the-Phone-Whisper-Large-V3-Telephone-Only}{\texttt{Whisper-Large-V3-Telephone-Only}}: the main model.
\item \href{https://huggingface.co/Scicom-intl/Who-Spoke-When-Over-the-Phone-Whisper-Large-V3-Distilled}{\texttt{Whisper-Large-V3-Distilled}}: the distilled encoder with the released language model, which still transcribes.
\end{itemize}

Each MOSS-format model comes with \texttt{diarize.py}, which decodes a recording of any length. The merged model's and the Nemotron fine-tune's add the check of their speakers (\texttt{--refine}).

\FloatBarrier
\section{Acknowledgement}

This work was carried out at Scicom (MSC) Berhad. The authors thank Scicom for the compute and for the call-centre work that made the problem concrete.

\bibliographystyle{plainnat}
\bibliography{neurips_2023}

\end{document}